%% file: src/iclr2027_conference.tex
\documentclass{article} 
\usepackage{iclr2027_conference,times}

\usepackage{mathrsfs}

\usepackage{xcolor}
\usepackage{wrapfig}
\usepackage[utf8]{inputenc} 
\usepackage[T1]{fontenc}    
\usepackage{hyperref}       
\usepackage{url}            
\usepackage{booktabs}       
\usepackage{amsfonts}       
\usepackage{nicefrac}       
\usepackage{microtype}      
\usepackage{xcolor}         

\usepackage[toc,page]{appendix}
\usepackage{titletoc}
\usepackage{etoc}

\usepackage{algorithm}
\usepackage{algpseudocode}

\usepackage{amsmath,amssymb,mathtools}
\usepackage{cleveref}
\usepackage{amsthm}

\theoremstyle{plain}
\newtheorem{theorem}{Theorem}
\newtheorem{lemma}{Lemma}

\newtheorem{corollary}{Corollary}

\theoremstyle{definition}
\newtheorem{assumption}{Assumption}
\newtheorem{definition}{Definition}

\theoremstyle{remark}

\crefname{theorem}{theorem}{theorems}
\Crefname{theorem}{Theorem}{Theorems}

\crefname{lemma}{lemma}{lemmas}
\Crefname{lemma}{Lemma}{Lemmas}

\crefname{proposition}{proposition}{propositions}
\Crefname{proposition}{Proposition}{Propositions}

\crefname{corollary}{corollary}{corollaries}
\Crefname{corollary}{Corollary}{Corollaries}

\crefname{assumption}{assumption}{assumptions}
\Crefname{assumption}{Assumption}{Assumptions}

\crefname{definition}{definition}{definitions}
\Crefname{definition}{Definition}{Definitions}

\crefname{remark}{remark}{remarks}
\Crefname{remark}{Remark}{Remarks}
\usepackage{hyperref}
\usepackage{url}
\usepackage{adjustbox}

\title{Safety Certificates for Systems with Memory:
Applications to Fractional-Order Dynamics}

\newcommand{\authorrow}[1]{%
    \makebox[\dimexpr\textwidth-2\tabcolsep\relax][c]{#1}%
}

\newcommand{\authormark}[1]{%
    \raisebox{0.7ex}{\normalfont\fontsize{6}{7}\selectfont #1}%
}

\newcommand{\markcomma}{\kern-0.08em,\kern-0.08em}
\newcommand{\authorsep}{\kern-0.25em,\hfil}

\author{%
\authorrow{%
\hbox to \textwidth{%
\fontsize{10pt}{11pt}\selectfont\bfseries
Xiaole\,Zhang\authormark{1\markcomma\textasteriskcentered}\authorsep
Ruey-An\,Shiu\authormark{2\markcomma\textasteriskcentered}\authorsep
Haoming\,Jing\authormark{2}\authorsep
Xiongye\,Xiao\authormark{3}\authorsep
Paul\,Bogdan\authormark{1}\authorsep
Yorie\,Nakahira\authormark{2\markcomma\textdagger}%
}%
}\\[3pt]
\authorrow{%
\adjustbox{max width=\textwidth}{%
\normalfont\small
$^{1}$University of Southern California \quad
$^{2}$Carnegie Mellon University \quad
$^{3}$University of Tennessee, Knoxville%
}%
}%
}

\iclrfinalcopy 
\begin{document}

\maketitle

\begingroup
\renewcommand{\thefootnote}{\fnsymbol{footnote}}
\footnotetext[1]{%
\adjustbox{max width=\dimexpr\linewidth-1.8em\relax}{%
Equal contribution
\textsuperscript{\textdagger}Corresponding to:
\texttt{ynakahir@andrew.cmu.edu}.%
}%
}
\endgroup

\begin{abstract}

Certifying the safety of stochastic systems with long-range memory is challenging because future risk can depend on the entire state history. Existing safety certificates commonly assume Markovian dynamics, and their safety and persistent-feasibility guarantees do not carry over when infinite histories are unavailable to an online safety certificate. In this paper, we study how to quantify risk and ensure safety when only limited history information is available to the online certificate. First, we propose a Bellman-like backward recursion that constructs lower bounds on the value and action-value functions, and hence on long-term risk, using only a finite-memory representation. Second, we derive constraints on control actions that guarantee long-term safety while ensuring persistent feasibility. By combining offline-computed lower bounds with these action constraints, we obtain an efficient online safety certificate whose certified action set remains nonempty at every decision step. Then, we apply the framework to stochastic fractional-order dynamical systems, whose long-range memory makes existing Markov-based risk evaluation and safety certification techniques inapplicable. 
Finally, we use numerical simulations to demonstrate the effectiveness of the proposed framework and compare with existing techniques.

\end{abstract}
\input{src/1_Introduction}

\input{src/2_Related_Work}
\input{src/3_Preliminaries_Problem_Formulation}
\input{src/4_Proposed_Method}
\input{src/5_Fractional_Order_Specialization}

\input{src/6_Numeric_Simulation}
\input{src/7_Conclusion}

\bibliography{iclr2027_conference}
\bibliographystyle{iclr2027_conference}

\input{src/Appendix}

\end{document}

%% file: src/1_Introduction.tex
\section{Introduction}


Many dynamical systems, including lithium-ion battery~\citep{MANIVANNAN2025117404}, viscoelastic structures~\citep{ALOTTA201828}, hydrology~\citep{doi:10.1061/TACEAT.0006518}, and network traffic~\citep{Leland1993OnTS}, exhibit long-range memory. In these systems, future safety can depend on the entire state history, so identical current states can entail different risks depending on their pasts. Retaining and processing the complete history, however, becomes increasingly demanding as the system evolves. Limited onboard memory and computational resources may therefore restrict an online safety certificate to a finite history window or a compact summary. \textit{How can we certify safety in real time in stochastic systems with long-range memory using limited information while accounting for the influence of discarded history?}

Existing safety certificates commonly
assume Markov dynamics
\citep{hsu2023safetyfilterunifiedview,wabersich2021predictivesafetyfilterlearningbased,
clark2020controlbarrierfunctionsstochastic,santoyo2019barrierfunctionapproachfinitetime}. These techniques usually exploit the Markovian nature to relate the current state and action to future safety. 
For systems with long-range memory, truncating the history generally does not preserve this property because the retained information may be insufficient to determine the successor distribution. Consequently, applying a Markov-based certificate directly to truncated dynamics does not preserve its guarantees for long-term safety and persistent feasibility for the original system. Our simulations further reveal that ignoring discarded history can substantially reduce the probability of remaining safe. These limitations motivate a certificate that accounts for discarded memory while remaining efficient online.

Motivated by this gap, we study safety certification for stochastic systems with long-range memory when the certificate has access to only a finite state history. First, we propose a Bellman-like backward recursion that computes lower bounds on the value and action-value functions while accounting for every full history compatible with the retained information. Building on these bounds, we derive online action constraints that guarantee the desired safety specification with persistent feasibility: every controller that selects only certified actions maintains risk within the prescribed tolerance, while the certified action set remains nonempty at every subsequent decision step.
We then specialize the framework to stochastic discrete-time fractional-order dynamical (FoD) systems, whose risk quantification and safety certification are computationally prohibitive with infinite state history~\citep{monje2010fractional,gomoyunov2019dynamicprogrammingprinciplehamiltonjacobibellman}.
To enable certification using limited history, we introduce a finite-memory surrogate and decompose its deviation from the true system into truncation error and stochastic deviation, as illustrated in Figure~\ref{fig:separa_strategy}.
We derive conditional bounds on both components and use them to construct the one-step lower-bound operators required for trajectory-safety certification. Finally, we demonstrate the effectiveness and merits of the proposed framework through numerical simulations.

\textbf{Contributions.}
In short, the main contributions of this paper are: (\textit{i}) We develop a safety certification framework for stochastic non-Markovian systems that uses finite certificate states and certified one-step lower bounds to account for all full histories consistent with the retained information. (\textit{ii}) We construct Bellman-like lower value and action-value functions and derive an online certified action set that guarantees the prescribed safety requirement while remaining nonempty at every decision step, thereby ensuring persistent feasibility. (\textit{iii}) We specialize the framework to stochastic FoD systems by introducing a finite-memory surrogate, decomposing its deviation from the true system into truncation error and stochastic deviation, and deriving probabilistic bounds on both components to construct a certificate for trajectory safety. Beyond long-range-memory systems, the proposed lower-bound recursion and safety-filter construction also apply to settings in which the exact transition law or risk is unavailable, providing a general approach for certification under model uncertainty.

%% file: src/2_Related_Work.tex
\section{Related Work}
Our work connects online stochastic safety certificates with safety
analysis for history-dependent systems, using fractional-order dynamics
as a concrete example.

\textbf{Online and stochastic safety certificates.}
For Markovian systems, control barrier functions and modular safety filters
modify nominal control inputs to enforce online constraints
\citep{ames2019control,hsu2023safetyfilterunifiedview,wabersich2021predictivesafetyfilterlearningbased}.
Stochastic barriers and probabilistic predictive certification provide
safety guarantees under uncertainty
\citep{clark2020controlbarrierfunctionsstochastic,santoyo2019barrierfunctionapproachfinitetime,cosner2023robust,wabersich2021probabilisticmodelpredictivesafety}.
Predictive barrier constructions also address feasibility and recovery of
the safety layer \citep{9779571}. Reachability and value-function approaches
connect risk evaluation to barrier-style action constraints
\citep{choi2021robustcontrolbarriervaluefunctions,tan2023valuefunctionscontrolbarrier}. Barrier functionals and methods for deterministic and stochastic delay systems address history dependence by constructing barrier certificates or functionals over the delayed state history~\citep{prajna2005safetyverification,kiss2023controlbarrierfunctionals,pan2024stochastictimedelay}.
Our framework extends this perspective to certifiers whose retained
statistic need not be Markovian, using conditional lower bounds to preserve
both safety and persistent feasibility.

\textbf{Safety for systems with memory.}
Barrier certificates based on state-history functionals enable safety
verification for time-delay systems \citep{prajna2005safetyverification},
and control barrier functionals support online safety filtering with
state-history feedback \citep{kiss2023controlbarrierfunctionals}.
Razumikhin and Krasovskii approaches combine safety with stabilization
for nonlinear delay systems \citep{ren2022safestabilization}, while
stochastic barrier-Krasovskii functionals address safe stabilization under
both noise and state delays \citep{pan2024stochastictimedelay}. We consider the additional restriction that the certifier retains only
a recursively updated history summary.
Our conditional one-step bounds remain valid for every full history
compatible with this summary, accounting for the influence of discarded
information.

\textbf{Fractional-order dynamics and control.} FoD systems capture long-range dependence
\citep{monje2010fractional,podlubny1994fractional,zhang2025endtoend,zhang2026learning}, which has been
documented in brain activity \citep{lundstrom2008fractional},
heart-rate variability
\citep{ivanov1999multifractality},
and large language models
\citep{alabdulmohsin2025a}. Existing control approaches include short-memory approximations
\citep{deng2007short}, history-dependent dynamic programming
\citep{gomoyunov2019dynamicprogrammingprinciplehamiltonjacobibellman},
and finite-dimensional approximations with error bounds for recursively
feasible model predictive control
\citep{sopasakis2016stabilisingmodelpredictivecontrol}.
Caputo barrier functions provide safety conditions for classes of
fractional-order systems \citep{zhu2025caputo}.
Our stochastic discrete-time FoD specialization combines a finite-memory
surrogate with conditional truncation bounds and stochastic deviation
bounds derived using the averaged moment generating function (AMGF) approach of
\citet{jafarpour2024probabilisticreachabilityanalysisstochastic}.

\textbf{Safety dynamic programming (DP).} DP has been widely used for probabilistic safety and reachability analysis~\citep{ABATE20082724,SUMMERS20101951}.
Most closely related to our work, \citet{11122345} unify stochastic barriers and finite abstractions as conservative DP approximations under Markov dynamics. We extend conservative backward recursion to history-dependent systems whose retained statistics need not be Markovian by constructing one-step lower bounds that hold uniformly over all compatible full histories.

%% file: src/3_Preliminaries_Problem_Formulation.tex
\section{Problem Formulation}
\label{sec:problem}
We formulate the problem for controlled stochastic systems that admit certified
conditional lower bounds, including systems with history-dependent dynamics.

\subsection{System, design requirement, and certificate}
\label{sec:general_safety_problem}
Consider a finite horizon $\mathcal T=\{0,\ldots,T\}$, a controlled process
$X_t\in\mathcal X$, and actions $U_t\in\mathcal U$, where $\mathcal X$ is a
measurable state space and $\mathcal U$ is finite and nonempty.
Let $Y_t$ denote the full history available before
choosing $U_t$, and set $\mathcal I_t=\sigma(Y_t)$. For fully observed
systems, $Y_t=(X_{0:t},U_{0:t-1})$ for $t\ge1$.
The general history-dependent dynamics take the form
\begin{equation}
\label{eq:general_history_dynamics}
X_{t+1}=F_t(Y_t,U_t,W_t),\qquad t=0,\ldots,T-1,
\end{equation}
where $F_t$ is a measurable state transition function and $W_t$ is a disturbance.
Its conditional distribution may depend on the history and current action.
We denote by $\mu_t(u\mid Y_t)$ the actual online control policy and by
$\mathbb P_\mu$ and $\mathbb E_\mu$ its induced probability and expectation, respectively.
This policy may depend on the full history and need not coincide with the reference policy $\pi$ used to compute the certificate. For each $t\in\mathcal T$, let $\mathcal Z_t$ be a measurable
certificate-state space, and let $\kappa_t$ be a measurable map from the
available histories at time $t$ into $\mathcal Z_t$. The statistic
$\Upsilon_t=\kappa_t(Y_t)\in\mathcal Z_t$ available to the certificate
is called the certificate state.

For the fixed horizon $T$, prescribe a measurable terminal history payoff
$\Theta_T(Y_T)\in[0,1]$. We require a measurable
$G:\mathcal Z_T\to[0,1]$ satisfying
$\Theta_T(h)=G(\kappa_T(h))$ for every compatible terminal history $h$.
The design requirement is to ensure
\begin{equation}
\label{eq:general_terminal_objective}
\mathbb E_\mu[G(\Upsilon_T)\mid \Upsilon_0]\ge\eta,\qquad \eta\in[0,1].
\end{equation}
Thus, $G$ is a single terminal map for the chosen horizon. Indicator-valued payoffs express event-probability requirements, including the following two examples.

\textbf{Trajectory safety.}
For trajectory safety, let $\phi:\mathcal X\to\mathbb R$ be measurable and
define the safe set $\mathcal C=\{x\in\mathcal X:\phi(x)\ge0\}$.
Include in $\Upsilon_t$ the absorbing safety flag, updated for every $t<T$:
\begin{equation}
\label{eq:general_safety_flag}
C_0=\mathbf1\{X_0\in\mathcal C\},\qquad
C_{t+1}=C_t\mathbf1\{X_{t+1}\in\mathcal C\}.
\end{equation}
Then, $G(\Upsilon_T)=C_T=\mathbf1\{X_k\in\mathcal C,\ 0\le k\le T\}$, so
\eqref{eq:general_terminal_objective} becomes the requirement
$\mathbb P_\mu(X_k\in\mathcal C\text{ for all }0\le k\le T\mid \Upsilon_0)\ge\eta$. Per-step constraints $\mathbb P_\mu(X_k\in\mathcal C)\ge\eta$ would instead allow the
violation probabilities of different steps to accumulate \citep{santoyo2019barrierfunctionapproachfinitetime}.

\textbf{Finite-time target reachability.}
For a measurable target $\mathcal D\subseteq\mathcal X$, replace the safety
flag by the absorbing hit flag, updated for every $t<T$:
\begin{equation*}
B_0=\mathbf1\{X_0\in\mathcal D\},\qquad
B_{t+1}=\max\{B_t,\mathbf1\{X_{t+1}\in\mathcal D\}\}.
\end{equation*}
Include $B_t$ in $\Upsilon_t$ and set $G(\Upsilon_T)=B_T$. Then
\eqref{eq:general_terminal_objective} requires
$\mathbb P_\mu(\exists k\in\{0,\ldots,T\}:X_k\in\mathcal D\mid \Upsilon_0)\ge\eta$.
This means reaching the target by time $T$, including at time zero. Keeping both flags and using $G(\Upsilon_T)=C_TB_T$ expresses reaching
the target by $T$ while remaining safe throughout the horizon.

\textbf{Certificate requirements.} We seek sets of certified actions
$\Gamma_t(\Upsilon_t)\subseteq\mathcal U$ such that every policy supported
on these sets satisfies~\eqref{eq:general_terminal_objective} whenever
the initial-value condition in \Cref{sec:general_backward_recursion} holds.
These sets must be \emph{persistently feasible}: they remain nonempty
at every decision time whenever all preceding actions were certified. The certificate evaluates the model using only $(t,\Upsilon_t,u)$,
while the nominal controller and performance cost may depend on the
full history. The certificate state must admit a known recursive update
$\Upsilon_{t+1}=\Phi_t(\Upsilon_t,U_t,O_{t+1})$,
where $O_{t+1}$ denotes the newly available observation.
For fully observed systems, we may take $O_{t+1}=X_{t+1}$.

\subsection{Certified lower bounds}
\label{sec:admissible_lower_bound}
The information retained in $\Upsilon_t$ may be insufficient to reconstruct the full
transition law. We therefore use lower bounds that hold uniformly over the
histories represented by the same statistic. For each $t<T$ and $\upsilon\in\mathcal Z_t$, let
$\mathcal A_t(\upsilon)\subseteq\mathcal U$ be a known nonempty candidate
set with measurable membership. Both the reference policy and the online
filter are restricted to these candidates, with
$\Gamma_t(\upsilon)\subseteq\mathcal A_t(\upsilon)$.
Compatible histories below are those attainable under policies supported
on these candidate sets.

\begin{assumption}[Certified one-step lower operator]
\label{asp:general_lower_operator}
The candidate operators $\mathcal L_t^u$ map measurable $[0,1]$-valued
functions to measurable $[0,1]$-valued functions on their candidate domains.
For every $t<T$, measurable ${f}:\mathcal Z_{t+1}\to[0,1]$, compatible history
$h$ with $\kappa_t(h)=\upsilon$, and $u\in\mathcal A_t(\upsilon)$,
\begin{equation}
\label{eq:general_lower_operator}
\mathbb E[{f}(\Upsilon_{t+1})\mid Y_t=h,U_t=u]\ge(\mathcal L_t^u {f})(\upsilon).
\end{equation}
\end{assumption}
The expectation uses the controlled transition law for action $u$,
including actions assigned zero probability by a particular policy.
Since the zero operator  $(\mathcal L_t^u {f})(\upsilon)\equiv 0$ satisfies
Assumption~\ref{asp:general_lower_operator}, valid lower bounds alone
do not ensure a useful certificate. The prescribed probability guarantee
additionally requires the initial-value condition in
Section~\ref{sec:general_backward_recursion}.

%% file: src/4_Proposed_Method.tex
\section{General certificate framework}
\label{sec:method}
\label{sec:general_backward_recursion}

Given the one-step lower operators in
Assumption~\ref{asp:general_lower_operator}, we construct certificate
functions by backward recursion and use them to constrain online actions. A concrete construction of these operators is provided in
Section~\ref{sec:general_operator_choices}.

\subsection{Offline certificate construction}

Fix a measurable reference policy $\pi_t(u\mid\upsilon)$ supported on
$\mathcal A_t(\upsilon)$. Initialize the terminal certificate and recurse
backward for $t=T-1,\ldots,0$:
\begin{align}
\underline V_T^\pi(\upsilon)
&=G(\upsilon),
\label{eq:general_terminal_value}\\
\underline Q_t^\pi(\upsilon,u)
&=(\mathcal L_t^u\underline V_{t+1}^\pi)(\upsilon),
\qquad u\in\mathcal A_t(\upsilon),
\label{eq:general_q_recursion}\\
\underline V_t^\pi(\upsilon)
&=\sum\nolimits_{u\in\mathcal A_t(\upsilon)}
\pi_t(u\mid\upsilon)\underline Q_t^\pi(\upsilon,u).
\label{eq:general_v_recursion}
\end{align}
Equation~\eqref{eq:general_terminal_value} initializes the terminal
certificate with the prescribed payoff $G$.
Equation~\eqref{eq:general_q_recursion} computes the lower action value
by applying the one-step lower operator to the next-step certificate.
Equation~\eqref{eq:general_v_recursion} computes the current lower value
by averaging the lower action values under the reference policy $\pi$.
The resulting bounds hold for every compatible full history.

\begin{algorithm}[htbp]
\caption{Offline backward computation of value lower bounds}
\label{alg:general_offline}
\small
\begin{algorithmic}[1]
\Require Horizon $T$; terminal map $G$; candidate sets $\mathcal A_t$;
reference policy $\pi$ supported on $\mathcal A_t$; lower operators $\mathcal L_t^u$
\Ensure Functions $\underline V_t^\pi$ and $\underline Q_t^\pi$
\State Initialize $\underline V_T^\pi(\upsilon)=G(\upsilon)$ for all $\upsilon\in\mathcal Z_T$
\For{$t=T-1,T-2,\ldots,0$}
  \State Compute \( \underline Q_t^\pi(\upsilon,u)\) for all $\upsilon\in\mathcal Z_t$ and $u\in\mathcal A_t(\upsilon)$
  \State Compute \( \underline V_t^\pi(\upsilon) \) for all $\upsilon\in\mathcal Z_t$
\EndFor
\State \Return $\{\underline V_t^\pi\}_{t=0}^T$ and $\{\underline Q_t^\pi\}_{t=0}^{T-1}$
\end{algorithmic}
\end{algorithm}

\begin{algorithm}[H]
\caption{Online certificate filter}
\label{alg:general_online}
\small
\begin{algorithmic}[1]
\Require {Initial statistic $\Upsilon_0$; functions}
$\underline V_t^\pi,\underline Q_t^\pi$; candidate sets $\mathcal A_t$; cost $J_t$; update $\Phi_t$
\Ensure Action sequence selected from $\Gamma_t(\Upsilon_t)$
\For{$t=0,1,\ldots,T-1$}
  \State Form $\Gamma_t(\Upsilon_t)$ using \eqref{eq:general_certified_actions}
  \State Choose $U_t\in\arg\min_{u\in\Gamma_t(\Upsilon_t)}J_t(Y_t,u)$
  \State Apply $U_t$ and obtain the next observations $O_{t+1}$
  \State $\Upsilon_{t+1}\gets\Phi_t(\Upsilon_t,U_t,O_{t+1})$
\EndFor
\end{algorithmic}
\end{algorithm}

\subsection{Online filtering and guarantees}

The online filter restricts action selection to
\begin{equation}
\label{eq:general_certified_actions}
\Gamma_t(\upsilon)
=
\left\{
u\in\mathcal A_t(\upsilon):
\underline Q_t^\pi(\upsilon,u)
\ge \underline V_t^\pi(\upsilon)
\right\}.
\end{equation}
The following theorem establishes persistent feasibility and the
terminal guarantee for every policy selecting actions from these sets.

\begin{theorem}[Terminal guarantee and persistent feasibility]
\label{thm:general_backward_certificate}
Under Assumption~\ref{asp:general_lower_operator}, let $\pi$ be supported on
$\mathcal A_t(\upsilon)$ and let the certificate functions be defined by
\eqref{eq:general_terminal_value}--\eqref{eq:general_v_recursion}.
Any online policy $\mu$ satisfying
$\sum_{u\in\Gamma_t(\Upsilon_t)}\mu_t(u\mid Y_t)=1$ for every $t<T$ obeys
\begin{equation}
\label{eq:general_safety_guarantee}
\mathbb E_\mu[G(\Upsilon_T)\mid \Upsilon_0]\ge\underline V_0^\pi(\Upsilon_0).
\end{equation}
Consequently, the {initial-value condition} $\underline V_0^\pi(\Upsilon_0)\ge\eta$ implies
\eqref{eq:general_terminal_objective}. Moreover, $\Gamma_t(\upsilon)$ is nonempty
at every $t<T$ and certificate state $\upsilon\in\mathcal Z_t$.
\end{theorem}

Nonemptiness follows because $\underline V_t^\pi(\upsilon)$ is a
convex combination of the candidate action values
$\underline Q_t^\pi(\upsilon,u)$.
Under certified actions, Assumption~\ref{asp:general_lower_operator}
makes $\{\underline V_t^\pi(\Upsilon_t)\}_{t=0}^T$ a submartingale
with respect to the full-history filtration, yielding the terminal
bound. The full proof is given in
Appendix~\ref{pf:general_backward_certificate}.

To select an action, let $J_t(Y_t,u)$ be a measurable, finite-valued
performance cost, such as deviation from a nominal action $N_t(Y_t)$.
The filter chooses
\begin{equation}
\label{eq:general_online_filter}
U_t\in
\arg\min_{u\in\Gamma_t(\Upsilon_t)}J_t(Y_t,u).
\end{equation}
Any measurable selection from these minimizers defines an online policy
covered by Theorem~\ref{thm:general_backward_certificate}.
The offline recursion and online filter are summarized in \Cref{alg:general_offline,alg:general_online}.

\subsection{Constructing lower bounds}
\label{sec:general_operator_choices}

The following constructions apply to candidate actions
$u\in\mathcal A_t(\upsilon)$.
Suppose a nonempty ambiguity set $\mathfrak P_t(\upsilon,u)$ of
probability measures on $\mathcal Z_{t+1}$ contains the controlled
successor law of $\Upsilon_{t+1}$ under action $u$ for every compatible
history $h$ with $\kappa_t(h)=\upsilon$. Then
\begin{equation*}
(\mathcal L_t^u {f})(\upsilon)
=
\inf_{P\in\mathfrak P_t(\upsilon,u)}
\int {f}(\upsilon')\,P(d\upsilon')
\end{equation*}
provides a lower bound on the conditional expectation.

Alternatively, a lower operator can be constructed from successor sets
with certified conditional coverage.
Let $D_t\subseteq[0,1)$ be a nonempty set of confidence parameters.
For each $\upsilon\in\mathcal Z_t$,
$u\in\mathcal A_t(\upsilon)$, and $\delta\in D_t$, suppose a nonempty
measurable set
$\mathcal R_t(\upsilon,u;\delta)\subseteq\mathcal Z_{t+1}$
satisfies
\[
\mathbb P\!\left(
\Upsilon_{t+1}\in\mathcal R_t(\upsilon,u;\delta)
\mid Y_t=h,U_t=u
\right)\ge1-\delta
\]
for every compatible history $h$ with $\kappa_t(h)=\upsilon$.
Define
\begin{equation}
\label{eq:general_set_operator}
(\mathcal L_t^u {f})(\upsilon)
=
\sup_{\delta\in D_t}
(1-\delta)
\inf_{\upsilon'\in\mathcal R_t(\upsilon,u;\delta)}
{f}(\upsilon').
\end{equation}
For each $\delta$, nonnegativity of ${f}$ gives
\(
\mathbb E[{f}(\Upsilon_{t+1})\mid Y_t=h,U_t=u]
\ge
(1-\delta)
\inf_{\upsilon'\in\mathcal R_t(\upsilon,u;\delta)}
{f}(\upsilon').
\)
Taking the supremum over $\delta$ establishes
\eqref{eq:general_lower_operator}.
Both constructions are $[0,1]$-valued when ${f}$ is.
We require the resulting maps to be measurable on their candidate
domains, as stipulated in
Assumption~\ref{asp:general_lower_operator}.

The successor-set construction extends to multiple confidence parameters
when the resulting set has conditional coverage at least
$1-\sum_i\delta_i$, with $\sum_i\delta_i<1$.
The operator then uses the factor $1-\sum_i\delta_i$ and takes the
supremum over admissible parameter vectors.
Section~\ref{sec:fod_specialization} constructs such successor sets for
stochastic FoD systems using bounds on memory truncation
and stochastic deviations.

\textbf{Verification and usefulness.}
The proposed constructions establish one-step lower bounds uniformly over all compatible full histories, including discarded information. Although verifying Assumption~\ref{asp:general_lower_operator} for an arbitrary operator is generally difficult, these constructions provide explicit sufficient conditions. They cover a broad range of common uncertainty descriptions, including uncertain parameters, bounded model and approximation errors~\citep{zhang2025learning,zhang2025stabilizing}, and conditional moment or concentration information. For FoD systems with bounded safe sets, the safety flag bounds past states and enables valid successor enclosures. A low initial certificate value may reflect genuine safety limitations imposed by the dynamics, disturbances, or available information (Appendix~\ref{app:memory_limit}), as well as conservatism in its computation. Tighter bounds alone cannot overcome the former. Certificate usefulness can nevertheless improve through a better reference policy and tighter valid enclosures, more accurate certified computations, and more informative history summaries (\Cref{tab:memory_window}). Confidence choices also balance coverage against enclosure size (\Cref{tab:noise_deviation_bounds}).

%% file: src/5_Fractional_Order_Specialization.tex
\section{Specialization to Fractional-Order Dynamical Systems}
\label{sec:fod_specialization}
{We specialize the general certificate framework to FoD systems. We first introduce the system and its finite-memory
approximation, and then specify the trajectory-safety requirement and certificate
state. Deviation bounds connect the approximation to the true system and
provide the one-step lower operator.}

\subsection{Fractional-order dynamical systems}
\label{sec:fod_special_case}
The Gr\"unwald--Letnikov difference operator~\citep{grunwald1867ueber,letnikov1868theory}
is a discrete counterpart of the  fractional-order continuous derivative:
\begin{equation}
\label{GL_operator}
\Delta^\alpha x_t := \sum\nolimits_{j=0}^{t} \psi(\alpha, j) x_{t-j},
\end{equation}
where \( x_t \in \mathbb{R}^n \), \( \alpha = [\alpha_1, \alpha_2, \ldots, \alpha_n]^\top \in (0,1)^n \) represents the fractional order, and \( \psi(\alpha, j) \in \mathbb{R}^{n \times n} \) is a diagonal matrix defined as
\(
\psi(\alpha, j) \coloneqq \operatorname{diag} \big( \psi(\alpha_1, j), \psi(\alpha_2, j), \dots, \psi(\alpha_n, j) \big)
\)
with
\(
\psi(\alpha_i, j) := \frac{\Gamma(j - \alpha_i)}{\Gamma(-\alpha_i) \Gamma(j + 1)}\) for \(i = 1, 2, \ldots, n.\)
Here, \( \Gamma(\cdot) \) denotes the gamma function.

We consider a stochastic discrete-time fractional-order dynamical system in the form of 
\begin{align}
\label{eq:fo_sys_def}
    \Delta^\alpha X_{t+1} = f(X_t) + g(X_t)U_t + W_t,
\end{align}
where $X_t\in\mathbb{R}^n$ denotes the state, $U_t\in\mathcal{U}\subseteq\mathbb{R}^m$ denotes the control input, and $W_t\in\mathbb{R}^n$ denotes an independent and identically distributed (i.i.d.) Gaussian noise sequence with zero mean and covariance $\Sigma_w$.
The functions $f: \mathbb{R}^n \to \mathbb{R}^n$ and $g: \mathbb{R}^n \to \mathbb{R}^{n\times m}$ specify the system dynamics. Using the Grünwald--Letnikov difference operator \eqref{GL_operator}, we can rewrite the FoD system \eqref{eq:fo_sys_def} as follows 
\begin{equation}
\label{eq:true_fods}
X_{t+1} = f(X_t) + g(X_t)U_t - \sum\nolimits_{j=1}^{t+1} \psi(\alpha, j) X_{t+1-j} + W_t.
\end{equation}
Equation~\eqref{eq:true_fods} instantiates
\eqref{eq:general_history_dynamics}: the update map $F_t$ contains the
fractional-memory sum and an additive Gaussian disturbance.
The noise $W_t$ is independent of the pre-action history and of the current
policy randomization. Write $U_{\max}=\max_{u\in\mathcal U}\|u\|$ for the
finite action set introduced above.
Let $S_t=[X_0^\top,X_1^\top,\ldots,X_t^\top]^\top$ denote the complete state
history up to time $t$.  We make the following assumption on the dynamics.

\begin{assumption}\label{asp:Lipschitz_continuity}
The functions \(f\) and \(g\) in \eqref{eq:fo_sys_def} are globally
Lipschitz with constants \(L_f,L_g>0\), respectively, and bounded at the origin.
\end{assumption}

\subsection{Finite-Memory Approximation}
Fix a memory length $M\ge1$. The full history $S_t$ grows with time, so
we retain only $M$ states for prediction. The $M$-step stochastic truncated model is
\begin{align}
\label{eq:stochas_truncated_FODS}
X^{(M)}_{t+1}  =f\left(X^{(M)}_t\right)
+ g\left(X^{(M)}_t\right)u_t
- \sum\nolimits_{j=1}^{M} \psi(\alpha,j) X^{(M)}_{t+1-j} 
+ W_t.
\end{align}
This stochastic truncated fractional-order dynamical system can be viewed as a noisy version of the following deterministic system
\begin{equation}
\label{eq:determin_truncated_FODS}
x^{(M)}_{t+1}
= f\!\left(x^{(M)}_t\right)
+ g\!\left(x^{(M)}_t\right)u_t
- \sum\nolimits_{j=1}^{M} \psi(\alpha,j)\, x^{(M)}_{t+1-j}.
\end{equation} 
The surrogate-state window introduced below is sufficient for the future evolution of the truncated stochastic model. States with negative indices are set to zero, consistently with the finite-start convolution. 

\textbf{Trajectory safety and certificate state.}
\label{sec:fod_certificate_state}
Trajectory safety is the problem studied for FoD systems in this paper.
Using the safe set and trajectory-safety objective of
Section~\ref{sec:general_safety_problem} with $\mathcal X=\mathbb R^n$,
the FoD requirement for $X_0\in\mathcal C$ is
\begin{align}
\label{eq:safety_objective_specific}
    \mathbb{P}_\mu(X_t\in\mathcal{C},\ \forall t\in\{1,2,\ldots,T\}\mid X_0)
    \geq \eta.
\end{align}
For the same memory length $M$, $\kappa_t$ extracts the last $M$ observed states (with zero padding)
and the recursively updated flag: $\Upsilon_t=(\bar S_t^{(M)},C_t)$, where
$\bar S_t^{(M)}=[X_t^\top,\ldots,X_{t-M+1}^\top]^\top$.
With $O_{t+1}=X_{t+1}$ and
$s=[(s^1)^\top,\ldots,(s^M)^\top]^\top$, the update is
\[
\Phi_t((s,c),u,x')=
\left(\big[(x')^\top,(s^1)^\top,\ldots,(s^{M-1})^\top\big]^\top,
c\mathbf1\{x'\in\mathcal C\}\right).
\]
It prepends the new observation, drops the oldest state, and updates the flag.

\textbf{Construction overview.}
The trajectory-safety flag is the
absorbing flag in \eqref{eq:general_safety_flag}, with $C_0=1$ for the
prescribed safe initial state.
We next bound the memory truncation and stochastic deviations separately,
then combine them into a conditional successor tube.
\Cref{sec:fod_certificate} substitutes that tube into the general backward recursion.

\subsection{Separation Strategy}
The trajectories of the stochastic FoD system \eqref{eq:true_fods} are generated by both deterministic inputs and stochastic disturbances. Due to the decaying influence of past states inherent to fractional-order dynamics, the contribution of remote history decreases over time. At a restart time $t_0<T$, we condition on
$X_{0:t_0}=x_{0:t_0}$ and initialize both truncated models with the
last $M$ observed states.
All three systems \eqref{eq:true_fods}--\eqref{eq:determin_truncated_FODS} use a common input sequence fixed at $t_0$,
and the true and truncated stochastic systems share the same future noise.
The deviation from the deterministic surrogate is bounded by the sum
of truncation error and stochastic deviation, as illustrated in
Figure~\ref{fig:separa_strategy}:
\begin{align*}
\label{eq:error_decomposition_cond}
\max_{t_0 \le t \le T} &\|X_t - x_t^{(M)}\|
\le
\underbrace{\max_{t_0 \le t \le T} \|X_t - X_t^{(M)}\|}_{\text{truncation error}} +
\underbrace{\max_{t_0 \le t \le T} \|X_t^{(M)} - x_t^{(M)}\|}_{\text{stochastic deviation}} .
\end{align*}

To bound the truncation error and stochastic deviation, define the
augmented state
\(
S_t^{(M)}
:=
\bigl[(X_t^{(M)})^\top,\ldots,
(X_{t-M+1}^{(M)})^\top\bigr]^\top
\in\mathbb R^{Mn},
\)
and let $s_t^{(M)}$ denote the corresponding augmentation of $x_t^{(M)}$.
The truncated stochastic system~\eqref{eq:stochas_truncated_FODS}
has the Markovian representation
\(
S_{t+1}^{(M)}=F_M(S_t^{(M)},u_t)+G_MW_t.
\)
Its deterministic counterpart satisfies
\(
s_{t+1}^{(M)}=F_M(s_t^{(M)},u_t).
\)
Here, $F_M:\mathbb R^{Mn}\times\mathbb R^m\to\mathbb R^{Mn}$
is defined by
\(
F_M(S,u)
=
\bigl[(S^0)^\top,(S^1)^\top,\ldots,(S^{M-1})^\top\bigr]^\top,
\)
where $S^j$ denotes the $j$-th block of $S$ for $j=1,\ldots,M$,
and
\(
S^0=f(S^1)+g(S^1)u-\sum_{j=1}^{M}\psi(\alpha,j)S^j.
\)
The noise enters through
$G_M=[I_n\;0\;\cdots\;0]^\top\in\mathbb R^{Mn\times n}$.
Projection onto the first block gives
$\|X_t^{(M)}-x_t^{(M)}\|
\le\|S_t^{(M)}-s_t^{(M)}\|$.
The block structure and Lipschitz continuity of $f$ and $g$
yield a Lipschitz bound for $F_M$ that controls the propagation
of both deviation terms; see \Cref{lem:Lipschitz_FM}
for the statement and Appendix~\ref{pf:Lipschitz_FM} for the proof.

\textbf{Probabilistic bound for truncation error}. We couple the true and truncated stochastic systems using the same noise,
so their deviation is driven only by the discarded memory tail.
The polynomial decay of the fractional coefficients, together with a
uniform bound on the true trajectory, yields the truncation error bound.

\begin{lemma}[Probabilistic truncation bound]
\label{lem:prob_truncation_bound}
Under \Cref{asp:Lipschitz_continuity}, fix $t_0\in\{0,\ldots,T\}$ with
$M\le t_0$ and condition on $X_{0:t_0}=x_{0:t_0}$.
Initialize the $M$-step stochastic truncated system
\eqref{eq:stochas_truncated_FODS} with the true last $M$ states
and drive it with the same future inputs and noises as the true
FoD system \eqref{eq:true_fods}. Then, for any $\delta_1\in(0,1)$,
\begin{equation}
\label{eq:hp_trunc_error}
\mathbb{P}\left(
\max_{t_0\le t\le T}
\|X_t-X_t^{(M)}\|
\le r_{\mathrm{tail}}
\bigl(T,M,\delta_1\bigr)
\,\middle|\,
X_{0:t_0}=x_{0:t_0}
\right)
\ge 1-\delta_1,
\end{equation}
where
$r_{\mathrm{tail}}
\bigl(T,M,\delta_1\bigr) \propto
M^{-\alpha_{\min}}
\sqrt{\log\frac{T-t_0}{\delta_1}}$, up to
system- and history-dependent factors.
\end{lemma}

The proof is given in Appendix~\ref{pf:bound_tail_gap_cond}. 
Next, we bound the stochastic deviation between the truncated stochastic system \eqref{eq:stochas_truncated_FODS} and the corresponding truncated deterministic system \eqref{eq:determin_truncated_FODS}, and show that it scales as
\(\mathcal{O}\!\bigl(\sqrt{\log(1/\delta)}\bigr)\)
under \Cref{asp:Lipschitz_continuity}.

\textbf{Probabilistic bound for stochastic deviation.} We use the AMGF to control the stochastic deviation \citep{jafarpour2024probabilisticreachabilityanalysisstochastic}. The resulting normalized AMGF process is a nonnegative supermartingale,
and Doob's maximal inequality yields a uniform bound over $[t,T]$.

\begin{lemma}[Probabilistic stochastic deviation bound]
\label{lem:prob_noise_bound}
Under Assumption~\ref{asp:Lipschitz_continuity}, fix
$t_0\in\{0,\ldots,T\}$ and condition on
$X_{0:t_0}=x_{0:t_0}$.
Let $\{X_t^{(M)}\}_{t=t_0}^{T}$ and
$\{x_t^{(M)}\}_{t=t_0}^{T}$ be the stochastic and deterministic
$M$-truncated trajectories driven by the same future input sequence
and initialized with the same augmented state at time $t_0$.
Then, for any $\delta_2\in(0,1)$,
\begin{equation}
\label{eq:uniform_noise_gap_conditional}
\mathbb{P}\left(
\max_{t_0\le t\le T}
\|X_t^{(M)}-x_t^{(M)}\|
\le
r_{\mathrm{noise}}(T,\delta_2)
\,\middle|\,
X_{0:t_0}=x_{0:t_0}
\right)
\ge 1-\delta_2,
\end{equation}
where $r_{\mathrm{noise}}(T,\delta_2) =
\mathcal{O}\!\left(
\Gamma_{t_0,T}
\sqrt{Mn+\log(\frac{1}{\delta_2})}
\right).$ Here $\Gamma_{t_0,T}$ captures the horizon-dependent propagation
of stochastic disturbances.
\end{lemma}

The proof is given in Appendix~\ref{pf:bound_noise_gap_cond}. 
Applying the union bound to \eqref{eq:hp_trunc_error} and \eqref{eq:uniform_noise_gap_conditional} yields a joint trajectory deviation bound, which we formalize in \Cref{thm:joint_bound}.

\begin{theorem}[Joint trajectory deviation bound]
\label{thm:joint_bound}
Under Assumption~\ref{asp:Lipschitz_continuity}, fix $t_0\in\{0,\ldots,T\}$ with $M\le t_0$
and condition on $X_{0:t_0}=x_{0:t_0}$.
Let $\{X_t\}_{t=t_0}^{T}$ be the true FoD trajectory and
$\{x_t^{(M)}\}_{t=t_0}^{T}$ its deterministic $M$-truncated
counterpart, driven by the same future input sequence.
Initialize the truncated models at $t_0$ with the true last $M$ states,
and couple the stochastic truncated model with the true system using
the same future noise.
Then, for any $\delta_1,\delta_2\in(0,1)$ with
$\delta_1+\delta_2<1$,
\[
\mathbb{P}\!\left(
\max_{t_0\le t\le T}
\|X_t-x_t^{(M)}\|
\le
r_{\mathrm{tail}}(T,M,\delta_1)
+
r_{\mathrm{noise}}(T,\delta_2)
\,\middle|\,
X_{0:t_0}=x_{0:t_0}
\right)
\ge
1-\delta_1-\delta_2 .
\]
\end{theorem}

\subsection{Safety Certificate for FoD Systems}
\label{sec:fod_certificate}
We use the conditional deviation bound in Theorem~\ref{thm:joint_bound}
to construct successor sets for the one-step lower operator and specialize the certificate framework of \Cref{sec:general_backward_recursion} to FoD systems.

\textbf{Certificate state and conditional initialization.}
We use the certificate state $\zeta_t=(\bar S_t^{(M)},C_t)$, where $\bar S_t^{(M)}$ is the observed true-state window, distinct from the surrogate window $S_t^{(M)}$. The certificate state evolves as $\zeta_{t+1}=\Phi_t(\zeta_t,U_t,X_{t+1})$, where $\Phi_t$ is defined in Section~\ref{sec:fod_certificate_state}. The terminal certificate is
\begin{equation}
\label{eq:dynamic_terminal_value}
\underline V_T^\pi(\zeta)=c,\qquad \zeta=(s,c).
\end{equation}

At time $t$, consider $\zeta=(s,1)$ and fix $u\in\mathcal A_t(\zeta)$. Initialize both truncated models
with the observed window at time $t$, and use this same action over $[t,t+1]$.
Let $\widehat x^{(M)}(t,s,u)$ denote the resulting deterministic successor.
For $t\ge M$, restart the joint bound over this one-step interval and define
\begin{equation*}
r(t,\zeta,u;\delta_1,\delta_2)
=r_{\mathrm{tail},t}(\zeta,u;\delta_1)
+r_{\mathrm{noise},t}(\zeta,u;\delta_2).
\end{equation*}
For use in a table indexed only by $\zeta$, the radii must be certified
upper envelopes of the corresponding one-step bounds over all full histories
compatible with $\zeta=(s,1)$. A history-dependent radius from
Theorem~\ref{thm:joint_bound} can be used by taking such an envelope. For $t<M$, no history is discarded, so
use $r_{\mathrm{tail},t}=0$ and the stochastic-deviation bound.

\textbf{Successor sets and backward computation.}
For $\zeta=(s,1)$ define
\begin{equation*}
\mathcal R_t(\zeta,u;\delta_1,\delta_2)
=\{{\Phi_t(\zeta,u,x')}:\|x'-\widehat x^{(M)}(t,s,u)\|
\le r(t,\zeta,u;\delta_1,\delta_2)\}.
\end{equation*}
For $\zeta=(s,0)$, set
$\mathcal R_t(\zeta,u;\delta_1,\delta_2)
=\{{\Phi_t(\zeta,u,x')}:x'\in\mathbb R^n\}$, which contains every possible
successor and preserves the zero flag. We require the supplied sets to satisfy,
for every compatible history and candidate action $u\in\mathcal A_t(\zeta)$,
\begin{equation}
\label{eq:dynamic_successor_containment}
\mathbb P(\zeta_{t+1}\in\mathcal R_t(\zeta,u;\delta_1,\delta_2)
\mid Y_t,U_t=u)\ge1-\delta_1-\delta_2.
\end{equation}
For a nonempty confidence-parameter set
$\Delta_t\subset\{(\delta_1,\delta_2):\delta_i\in(0,1),\delta_1+\delta_2<1\}$,
substitution into \eqref{eq:general_set_operator} gives, for $u\in\mathcal A_t(\zeta)$,
\begin{align}
\underline Q_t^\pi(\zeta,u)
&=\sup_{(\delta_1,\delta_2)\in\Delta_t}(1-\delta_1-\delta_2)
\inf_{\zeta'\in\mathcal R_t(\zeta,u;\delta_1,\delta_2)}
\underline V_{t+1}^\pi(\zeta'), \notag\\
\underline V_t^\pi(\zeta)
&=\mathbb E_{U\sim\pi_t(\cdot\mid\zeta)}[
\underline Q_t^\pi(\zeta,U)].\label{eq:dynamic_v_recursion}
\end{align}
For $c=0$, the absorbing flag gives $\underline Q_t^\pi=\underline V_t^\pi=0$.
The online policy selects $U_t\in\mathcal A_t(\zeta_t)$ satisfying
\begin{equation}
\label{eq:q_lb_safety_condition}
\underline Q_t^\pi(\zeta_t,U_t)\ge\underline V_t^\pi(\zeta_t).
\end{equation}
By Theorem~\ref{thm:general_backward_certificate} with $\Upsilon_t=\zeta_t$ and $G(\zeta_T)=C_T$, we have the following corollary:

\begin{corollary}[FoD safety and persistent feasibility]
\label{thm:dynamic_backward_certificate}
Suppose the supplied successor sets satisfy \eqref{eq:dynamic_successor_containment} on the nonempty candidate sets and $\pi$ is supported on these sets. If $\underline V_0^\pi(\zeta_0)\ge\eta$, every online policy $\mu$ selecting $U_t\in\mathcal A_t(\zeta_t)$ and satisfying \eqref{eq:q_lb_safety_condition} for every $t<T$ guarantees \eqref{eq:safety_objective_specific}. Moreover, the certified-action set is nonempty at
every subsequent certificate state.
\end{corollary}
\textbf{FoD implementation.}
\Cref{alg:offline_q_lb_precompute,alg:online_control_using_offline_q_lb} in \Cref{app:fod_algorithms} give the backward bound computation and online filter for $\zeta=(s,c)$. They specialize \Cref{alg:general_offline,alg:general_online} using the supplied successor sets and the update {$\Phi_t$}. A nominal controller based on the observed window is obtained by choosing $J_t(Y_t,u)=J(N(\bar S_t^{(M)}),u)$ in \eqref{eq:general_online_filter}.

%% file: src/6_Numeric_Simulation.tex
\section{Numeric Simulations}
\label{sec:exp}
We evaluated the proposed method through two sets of experiments on FoD systems with linear and nonlinear dynamics. Both systems have a five-dimensional state $X_t\in\mathbb{R}^5$ and a scalar control input $u_t\in\mathbb{R}$. For each experiment, we simulated $500$ trajectories over a horizon of $T=20$. We compare our framework with the myopically verifiable probabilistic
certificate method (MCLS)~\citep{11418707}, the Jensen-enhanced discrete-time control barrier function
controller (JED)~\citep{cosner2023robust}, and probabilistic safety barrier certificates (PrSBC)~\citep{NEURIPS2020_03793ef7}. These methods were originally developed for Markovian systems. For comparison with our method, which uses a memory window of $M=5$, we also evaluate baselines with the same window. All methods used the same nominal controller and disturbance realizations. The safe set is defined as $\mathcal{C}=\{x:\|x\|_{\infty}\leq x_{\max}\}$, where $x_{\max}>0$ is a prescribed state bound. In our experiments, we use a discretized certificate state that combines a summary of the retained history with a safety flag. \Cref{app:simulation} details the experimental setup and verifies
that the discretized construction satisfies the conditions of \Cref{thm:general_backward_certificate}.

\begin{figure}[htbp]
 \centering
 \includegraphics[width=\textwidth]{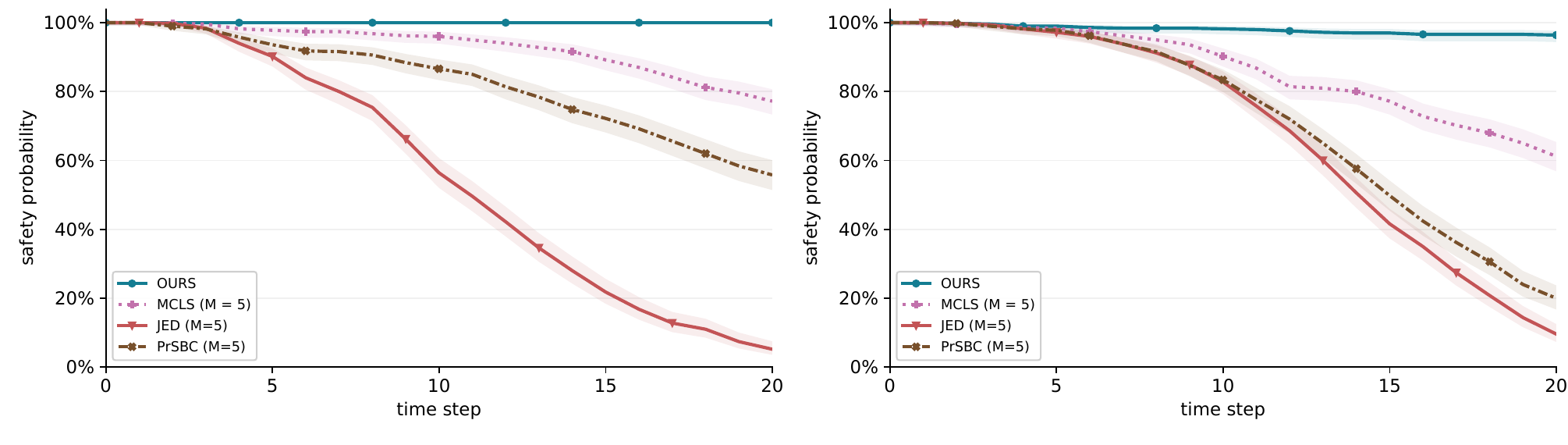}
 \vspace{-1.5em}
\caption{Safety probabilities for linear (left) and nonlinear (right) FoD systems. Shaded regions indicate $95\%$ confidence intervals.}
 \label{fig:fods_result_alpha_0_5}
\end{figure}

\textbf{Safety filtering for FoD systems.}
We evaluate our safety filter on linear and nonlinear FoD systems~\eqref{eq:linear_fods} and~\eqref{eq:nonlinear_fods}. The certified lower bound $\underline{V}_0^\pi(\zeta_0)$ on the probability of remaining safe throughout the horizon is $66.5\%$ for the linear system and $58.1\%$ for the nonlinear system. Both bounds satisfy the initial condition of \Cref{thm:dynamic_backward_certificate} for the threshold $\eta=0.55$. As shown in \Cref{fig:fods_result_alpha_0_5}, our filter keeps all $500$ trajectories safe in the linear system and $482$ of $500$ ($96.4\%$) in the nonlinear system. The corresponding empirical safety probabilities are $77.2\%$ and $61.2\%$ for MCLS, $5.2\%$ and $9.6\%$ for JED, and $55.8\%$ and $20.0\%$ for PrSBC. Thus our method and MCLS are the only two methods whose empirical safety probabilities exceed the threshold in both systems. JED falls below the threshold in both systems, while PrSBC falls below it in the nonlinear system. While our method requires greater control intervention than MCLS (\Cref{fig:fods_u_result}), it achieves higher empirical safety probabilities and substantially lower online computational costs in both systems. Our method achieves a median online decision time of approximately $0.050$~ms in both systems. For the linear and nonlinear systems, respectively, the corresponding median decision times are $0.720$ and $40.470$~ms for MCLS, $0.026$ and $0.028$~ms for JED, and $0.078$ and $0.156$~ms for PrSBC. Our method achieves approximately $14\times$ and over $800\times$ speedups over MCLS in the linear and nonlinear systems, respectively.

\begin{figure}[htbp]
 \centering
 \includegraphics[width=\textwidth]{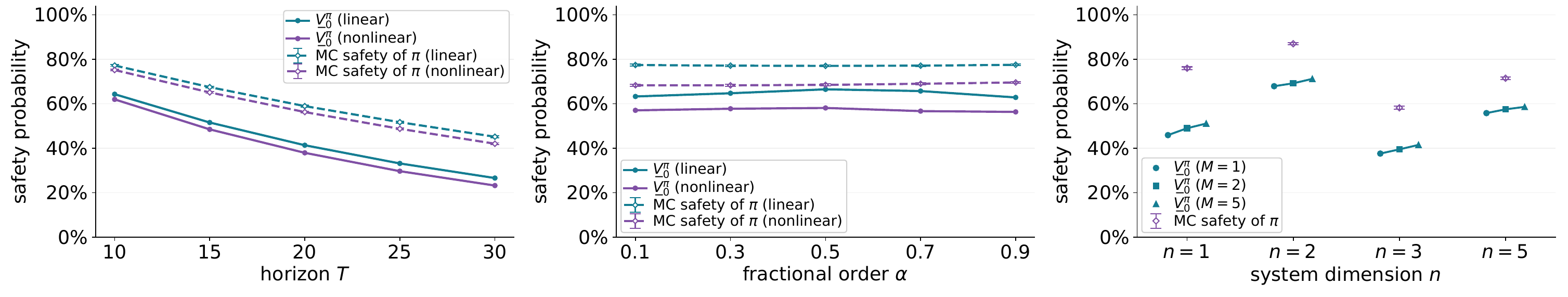}
  \vspace{-1.5em}
\caption{Certified lower bounds and MC estimates of the safety probability under policy \(\pi\). (Left) Varying the horizon \(T\) for linear and nonlinear systems. (Middle) Varying the fractional order \(\alpha\) for the same systems. (Right) Varying the system dimension \(n\), with certified bounds for \(M\in{1,2,5}\).}
 \label{fig:plot_fo_M_horizon}
\end{figure}

To further evaluate our method, we run experiments that vary the fractional order, time horizon, and memory length. We also measure the time and memory needed to build the certificate offline and the time needed to select an action online. We provide a detailed discussion in \Cref{sec:tightness and cost}.

\textbf{Empirical tightness of safety certificates.}
Under the conditions of \Cref{thm:general_backward_certificate}, $\underline V_0^\pi(\zeta_0)$ lower bounds the probability of remaining safe over the full horizon, both under the reference policy $\pi$ and under any online policy that selects certified actions at every step. \Cref{fig:plot_fo_M_horizon} compares this bound with a Monte Carlo (MC) estimate $\hat{P}^\pi$ obtained by directly executing the same reference policy on the full history dynamics. Across all experiments, $\hat P^\pi$ ranges from $0.42$ to $0.87$, and the ratio $\frac{\underline V_0^\pi(\zeta_0)} {\hat{P}^\pi}$ ranges from $0.55$ to $0.86$. Although the bound may be conservative, our method demonstrates practical usefulness across the reported experiments, achieving higher empirical safety probabilities than all baselines in \Cref{fig:vary_alpha,fig:vary_t,fig:vary_alpha_IMDP,fig:vary_horizon_IMDP}.

\emph{Varying fractional order.} For each system with $n=5$, we vary only the fractional order $\alpha$, keeping $T=20$, $M=5$, and the reference policy fixed. The lower bound changes by less than four percentage points in either system and is 81--86\% of the MC estimate across the five tested orders.

\emph{Varying horizon.} With $M=5$, increasing $T$ from 10 to 30 reduces the ratio from $0.83$ to $0.59$ for the linear system and from $0.82$ to $0.55$ for the nonlinear system. The absolute gap grows from about 13 to 19 percentage points in both systems. This trend is consistent with the accumulation of worst case successor minima and coverage factors $1-\delta_1-\delta_2$ over more one-step backups, together with the growth of the discarded memory envelope as more history is forgotten.

\emph{Varying memory length.} For each system ($n\in{1,2,3,5}$), we compare $M=1,2,5$ with the dynamics and reference policy fixed. Increasing $M$ from 1 to 5 raises the lower bound by 2.8--5.2 percentage points and reduces the gap to the MC estimate by 17--19\%. 

%% file: src/7_Conclusion.tex
\section{Conclusion}
\label{sec:conlusion}

We develop a safety certification framework for stochastic systems with long-range memory using limited history information. Our framework constructs lower bounds on the value and action-value functions through a backward recursion that accounts for all full histories consistent with each certificate state. These bounds yield online action constraints that ensure persistent feasibility and guarantee the prescribed safety requirement whenever the initial certificate condition holds. We specialize the framework to stochastic FoD systems by introducing a finite-memory surrogate and deriving probabilistic bounds on truncation errors and stochastic deviations. Numerical experiments on linear and nonlinear FoD systems demonstrate the effectiveness of our framework in improving empirical safety while maintaining low online computational costs.

\section*{AI Use Statement}
We used generative AI tools to improve the clarity and language of the
manuscript, assist in drafting and checking mathematical proofs, support
experimental code development, and identify relevant literature.
We take full responsibility for the accuracy and integrity of the final
manuscript, including its mathematical claims, proofs, code, and references.

%% file: src/Appendix.tex
\clearpage
\appendix
\renewcommand{\appendixname}{Appendix}
\renewcommand{\appendixtocname}{Appendix}
\renewcommand{\appendixpagename}{Appendix}
\section*{Content}
\addcontentsline{toc}{section}{Appendix}

\startcontents[appendix]
\etocsetnexttocdepth{subsection}
\printcontents[appendix]{l}{1}{\setcounter{tocdepth}{3}}

\section{Algorithms}
\label[appendix]{app:fod_algorithms}

The following algorithms implement the FoD certificate with the observed
window and absorbing safety flag as the certificate state.
\begin{algorithm}[H]
\caption{FoD backward computation of value lower bounds}
\label{alg:offline_q_lb_precompute}
\small
\begin{algorithmic}[1]
\raggedright
\Require \parbox[t]{.94\linewidth}{Horizon $T$; certificate-state domains
$\{\mathcal Z_t\}_{t=0}^{T}$ with $\zeta=(s,c)\in\mathbb R^{nM}\times\{0,1\}$;
candidate sets $\mathcal A_t(\zeta)\subseteq\mathcal U$;
reference policy $\pi$ supported on these sets; confidence-parameter sets  $\{\Delta_t\}_{t=0}^{T-1}$; successor sets
$\mathcal R_t(\zeta,u;\delta_1,\delta_2)$ .}
\Ensure Functions $\{\underline V_t^\pi\}_{t=0}^{T}$ and
$\{\underline Q_t^\pi\}_{t=0}^{T-1}$ representing the certificate functions.
\State $\underline V_T^\pi(\zeta)\gets c$ for every $\zeta=(s,c)\in\mathcal Z_T$
\For{$t=T-1,T-2,\ldots,0$}
  \ForAll{$\zeta\in\mathcal Z_t$ and $u\in\mathcal A_t(\zeta)$}
    \State $\displaystyle \underline Q_t^\pi(\zeta,u)\gets
    \sup_{(\delta_1,\delta_2)\in\Delta_t}(1-\delta_1-\delta_2)
    \inf_{\zeta'\in\mathcal R_t(\zeta,u;\delta_1,\delta_2)}
    \underline V_{t+1}^\pi(\zeta')$
  \EndFor
  \ForAll{$\zeta\in\mathcal Z_t$}
    \State $\underline V_t^\pi(\zeta)\gets
    \mathbb E_{U\sim\pi_t(\cdot\mid\zeta)}[\underline Q_t^\pi(\zeta,U)]$
  \EndFor
\EndFor
\end{algorithmic}
\end{algorithm}

\begin{algorithm}[H]
\caption{Online dynamically consistent safety filter}
\label{alg:online_control_using_offline_q_lb}
\small
\begin{algorithmic}[1]
\raggedright
\Require \parbox[t]{.94\linewidth}{Horizon $T$; candidate sets
$\mathcal A_t$; functions $\underline Q_t^\pi,\underline V_t^\pi$;
{nominal controller $N$; finite deviation cost $J$;}
initial state $X_0\in\mathcal C$.}
\Ensure Action sequence selected from $\Gamma_t(\zeta_t)$.
\State Initialize $\bar S_0^{(M)}$ with $X_0$ and zero padding, and set
$\zeta_0=(\bar S_0^{(M)},1)$
\For{$t=0,1,\ldots,T-1$}
  \State $\Gamma_t(\zeta_t)\gets
  \{u\in\mathcal A_t(\zeta_t):\underline Q_t^\pi(\zeta_t,u)\ge\underline V_t^\pi(\zeta_t)\}$
  \State Choose $u_t\in\arg\min_{u\in\Gamma_t(\zeta_t)}J(N(\bar S_t^{(M)}),u)$
  \State Apply $u_t$ to the true system and observe $X_{t+1}$
  \State $\zeta_{t+1}\gets{\Phi_t(\zeta_t,u_t,X_{t+1})}$
\EndFor
\end{algorithmic}
\end{algorithm}

\begin{wrapfigure}{r}{0.58\textwidth}
    \centering
    \includegraphics[width=0.48\textwidth]{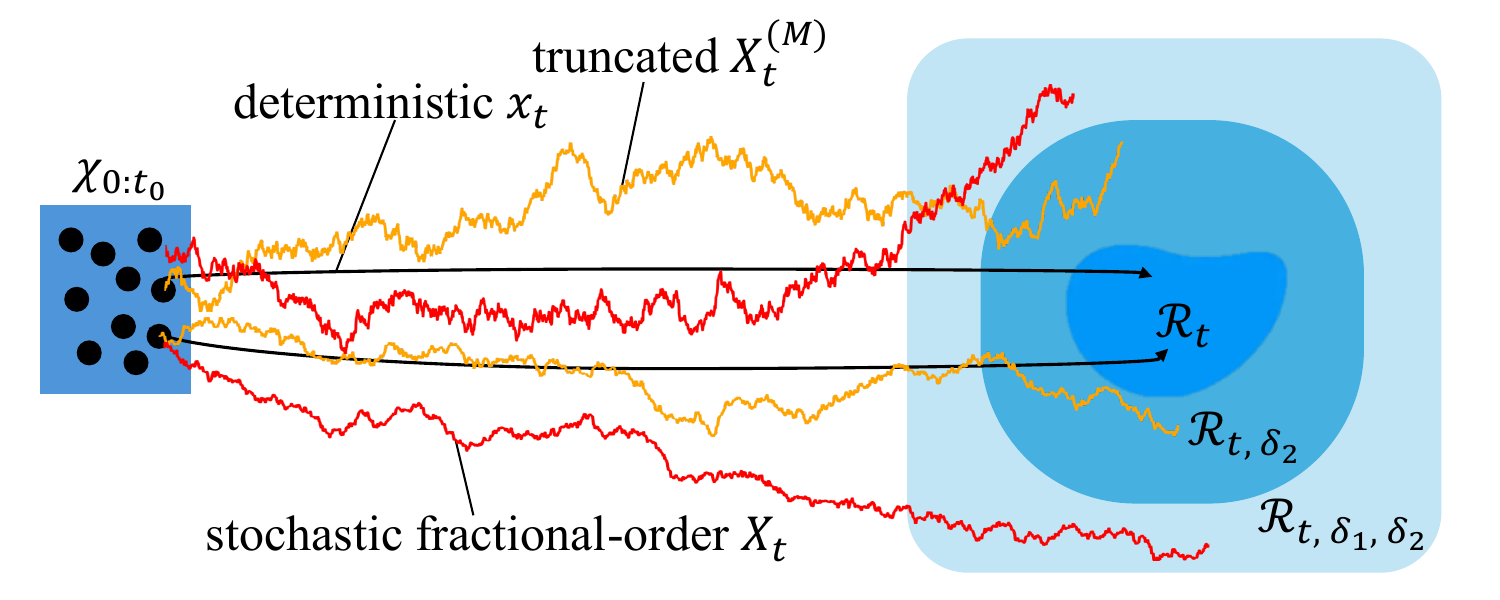}
    \caption{An illustration of separation strategy.}
    \label{fig:separa_strategy}
\end{wrapfigure}
\textbf{Limitations and future work.}
Uniform bounds over compatible histories can make the safety filter conservative.
Offline computation and storage also grow exponentially with the dimension of the discretized history summary. Future work will focus on reducing conservatism and improving scalability while preserving safety guarantees and persistent feasibility.

\section{Theorems and Proofs}
\label{sec:proof}

\subsection{Proof of \texorpdfstring{\Cref{thm:general_backward_certificate}}{thm1}}
\label{pf:general_backward_certificate}
\begin{proof}
First, $G$ is measurable and $[0,1]$-valued. If
$\underline V_{t+1}^\pi$ has these properties, so does each candidate
$\underline Q_t^\pi$ by Assumption~\ref{asp:general_lower_operator}. The finite
reference-policy average has the same properties. Backward induction therefore
justifies applying the assumption at every step.

The reference policy is supported on the finite nonempty candidate set, hence
\[
\underline V_t^\pi(\upsilon)
=\sum_{u\in\mathcal A_t(\upsilon)}\pi_t(u\mid \upsilon)\underline Q_t^\pi(\upsilon,u)
\le\max_{u\in\mathcal A_t(\upsilon)}\underline Q_t^\pi(\upsilon,u).
\]
A maximizing action belongs to $\Gamma_t(\upsilon)$, proving nonemptiness at every
time and certificate state. In particular this holds at subsequent states
reached by the online filter.

Now fix an actual online policy $\mu$ supported on $\Gamma_t(\Upsilon_t)$.
For a realized history $h$, let $\upsilon=\kappa_t(h)$ and
$\mathcal S_t^\mu(h)=\{u\in\mathcal U:\mu_t(u\mid h)>0\}$, we have $\mathcal S_t^\mu(h)\subseteq\Gamma_t(\upsilon)\subseteq\mathcal A_t(\upsilon)$.
For every $u\in \mathcal S_t^\mu(h)$, Assumption~\ref{asp:general_lower_operator},
\eqref{eq:general_q_recursion}, and \eqref{eq:general_certified_actions} give
\[
\mathbb E_\mu[\underline V_{t+1}^\pi(\Upsilon_{t+1})\mid Y_t=h,U_t=u]
\ge\underline Q_t^\pi(\upsilon,u)\ge\underline V_t^\pi(\upsilon).
\]
Averaging only over the actual policy's supported actions yields
\begin{align*}
\mathbb E_\mu[\underline V_{t+1}^\pi(\Upsilon_{t+1})\mid Y_t=h]
&=\sum_{u\in \mathcal S_t^\mu(h)}\mu_t(u\mid h)
\mathbb E_\mu[\underline V_{t+1}^\pi(\Upsilon_{t+1})\mid Y_t=h,U_t=u]\\
&\ge\sum_{u\in \mathcal S_t^\mu(h)}\mu_t(u\mid h)\underline Q_t^\pi(\upsilon,u)
\ge\underline V_t^\pi(\upsilon).
\end{align*}
Since $\mathcal I_t=\sigma(Y_t)$, the process
$\underline V_t^\pi(\Upsilon_t)$ is a bounded submartingale under $\mu$.
Moreover $\sigma(\Upsilon_0)\subseteq\mathcal I_t$, so the tower property gives
\begin{align*}
\mathbb E_\mu[\underline V_{t+1}^\pi(\Upsilon_{t+1})\mid \Upsilon_0]
&=\mathbb E_\mu[\mathbb E_\mu[
\underline V_{t+1}^\pi(\Upsilon_{t+1})\mid\mathcal I_t]\mid \Upsilon_0]\\
&\ge\mathbb E_\mu[\underline V_t^\pi(\Upsilon_t)\mid \Upsilon_0].
\end{align*}
Iterating from $t=0$ to $T-1$ and using
$\underline V_T^\pi=G$ gives \eqref{eq:general_safety_guarantee}.
\end{proof}

\subsection{Proof of Lemma~\ref{lem:Lipschitz_FM}}
\label{pf:Lipschitz_FM}
\begin{lemma}
\label{lem:Lipschitz_FM}
Under Assumption~\ref{asp:Lipschitz_continuity}, there exists $c_t$ such that for all $S,s$ along the trajectories, the following holds
\begin{equation*}
\|F_M(S,u_t) - F_M(s,u_t)\|
\le e^{c_t}\,\|S - s\|.
\end{equation*}
\end{lemma}
\begin{proof}
Write the augmented states in $n$-dimensional blocks:
\begin{equation*}
S=\begin{bmatrix}S(1)\\ S(2)\\ \vdots\\ S(M)\end{bmatrix},\qquad
s=\begin{bmatrix}s(1)\\ s(2)\\ \vdots\\ s(M)\end{bmatrix},\qquad
\Delta_j := S(j)-s(j)\in\mathbb{R}^n.
\end{equation*}
By the definition of $F_M$, we have
\begin{equation*}
F_M(S,u_t)-F_M(s,u_t)=
\begin{bmatrix}
\Delta_{\text{top}}\\
\Delta_1\\
\Delta_2\\
\vdots\\
\Delta_{M-1}
\end{bmatrix},
\end{equation*}
where
\begin{equation*}
\Delta_{\text{top}}
= \bigl(f(S(1))-f(s(1))\bigr)
+ \bigl(g(S(1))-g(s(1))\bigr)u_t
-\sum_{j=1}^{M}\psi(\alpha,j)\,\Delta_j.
\end{equation*}
By Assumption~\ref{asp:Lipschitz_continuity},
\[
\|f(S(1))-f(s(1))\|\le L_f\|\Delta_1\|,\qquad
\|g(S(1))-g(s(1))\|\le L_g\|\Delta_1\|.
\]
Therefore,
\begin{align*}
\|\Delta_{\text{top}}\|
&\le \|f(S(1))-f(s(1))\|
   +\|(g(S(1))-g(s(1)))u_t\|
   +\left\|\sum_{j=1}^{M}\psi(\alpha,j)\Delta_j\right\|\\
&\le L_f\|\Delta_1\| + L_g\|u_t\|\,\|\Delta_1\|
   + \sum_{j=1}^{M}\|\psi(\alpha,j)\|\,\|\Delta_j\|\\
&= \bigl(L_f + L_g\|u_t\| + |\psi(\alpha,1)|\bigr)\|\Delta_1\|
   +\sum_{j=2}^{M}\|\psi(\alpha,j)\|\,\|\Delta_j\|.
\end{align*}
Let
\begin{equation*}
w_1 := L_f + L_g\|u_t\| + \|\psi(\alpha,1)\|,\qquad
w_j := \|\psi(\alpha,j)\|\ \ (j=2,\dots,M).
\end{equation*}
By Cauchy--Schwarz,
\begin{equation*}
\|\Delta_{\text{top}}\|
\le \sqrt{\sum_{j=1}^{M} w_j^2}\;\sqrt{\sum_{j=1}^{M}\|\Delta_j\|^2}
= L_{\text{top}}(t)\,\|S-s\|,
\end{equation*}
where
\begin{equation*}
L_{\text{top}}(t):=\sqrt{\bigl(L_f + L_g\|u_t\| + \|\psi(\alpha,1)\|\bigr)^2
+\sum_{j=2}^{M}\|\psi(\alpha,j)\|^2 }.
\end{equation*}
Finally, using the block form of $F_M(S,u_t)-F_M(s,u_t)$,
\begin{align*}
\|F_M(S,u_t)-F_M(s,u_t)\|^2
= \|\Delta_{\text{top}}\|^2 + \sum_{j=1}^{M-1}\|\Delta_j\|^2
\le \bigl(L_{\text{top}}(t)^2+1\bigr)\|S-s\|^2.
\end{align*}
Taking square roots gives
\begin{equation*}
\|F_M(S,u_t)-F_M(s,u_t)\|
\le \sqrt{1+L_{\text{top}}(t)^2}\;\|S-s\|.
\end{equation*}
Define
\begin{equation*}
e^{c_t} := \sqrt{1+L_{\text{top}}(t)^2} \;
\to \; c_t=\tfrac12\log\bigl(1+L_{\text{top}}(t)^2\bigr),
\end{equation*}
which yields Lemma~\ref{lem:Lipschitz_FM}.
\end{proof}
\subsection{Proof of Lemma~\ref{lem:bound_state_conditional}}
\label{pf:bound_state_conditional}
\begin{lemma}
\label{lem:subguassian_bound}
Let $X \in \mathbb{R}^n$ be a sub-Gaussian random vector with variance proxy
$\sigma^2$. Then for any $\delta \in (0,1)$ and any $\varepsilon \in (0,1)$,
\begin{equation*}
\|X\|
\le
\sigma \sqrt{\varepsilon_1 n + \varepsilon_2 \log(1/\delta)}
\end{equation*}
holds with probability at least $1-\delta$, where
\begin{equation*}
\varepsilon_1
=
\frac{2\log(1+2/\varepsilon)}{(1-\varepsilon)^2},
\qquad
\varepsilon_2
=
\frac{2}{(1-\varepsilon)^2}.
\end{equation*}
\end{lemma}
\begin{lemma}
\label{lem:bound_state}
Under \Cref{asp:Lipschitz_continuity}, for any initial condition \(x_0\) and time horizon \(T\), the following holds with probability at least \(1-\delta\)
\begin{equation*}
\max_{0\le t\le T}\|X_t\|_2
\;\le\;
H_T^{\max}\,\|x_0\|_2
+
H_T^{\Sigma}\, b
+
H_T^{\Sigma}\,\sigma_w
\sqrt{\varepsilon_1\, n \;+\; \varepsilon_2\, \log\!\frac{T}{\delta}} .
\end{equation*}
Here \(b := b_f + U_{\max} b_g\), \(H_T^{\max} := \max_{0\le t\le T} H_t\), and \(H_T^{\Sigma} := \sum_{k=0}^{T-1} H_k\), where \(\{H_t\}_{t\ge 0}\) is defined recursively by
\[
H_0 = 1,
\qquad
H_{t+1} = \sum_{k=0}^{t} \beta_k\, H_{t-k},
\quad t \ge 0 .
\]
The coefficients \(\{\beta_k\}_{k\ge 0}\) are given by
\[
\beta_0 := a + \|\psi(\alpha,1)\|_2,
\qquad
\beta_k := \|\psi(\alpha,k+1)\|_2,\quad k\ge 1,
\]
with \(a := L_f + U_{\max} L_g\).
\end{lemma}
\begin{proof}
We first prove Lemma~\ref{lem:bound_state}. We want to find an explicit function $R(\delta)$ such that
\begin{equation*}
\mathbb{P}\!\left(
\max_{0 \le t \le T} \|X_t\|_2 \le R(\delta)
\right)
\ge 1 - \delta .
\end{equation*}
By Assumption~\ref{asp:Lipschitz_continuity}, the following holds for any $x$,
\begin{align*}
\|f(x)\|_2
&\le \|f(x) - f(0)\|_2 + \|f(0)\|_2
\le L_f \|x\|_2 + b_f, \\
\|g(x)\|_2
&\le \|g(x) - g(0)\|_2 + \|g(0)\|_2
\le L_g \|x\|_2 + b_g .
\end{align*}
Thus,
\begin{equation*}
\|g(X_t) u_t\|_2
\le \|g(X_t)\|_2 \, \|u_t\|_2
\le (L_g \|X_t\|_2 + b_g)\, U_{max} .
\end{equation*}
Let
\begin{equation*}
a := L_f + U_{max} L_g,
\qquad
b := b_f + U_{max} b_g .
\end{equation*}
Then
\begin{equation*}
\|f(X_t) + g(X_t) u_t\|_2
\le a \|X_t\|_2 + b .
\end{equation*}
Taking the $\ell_2$-norm and applying the triangle inequality to the stochastic fractional-order system \eqref{eq:true_fods}, we have
\begin{equation*}
\|X_{t+1}\|_2
\le
\|f(X_t) + g(X_t) u_t\|_2
+
\left\|
\sum_{j=1}^{t+1} \psi_j X_{t+1-j}
\right\|_2
+
\|W_t\|_2 ,
\end{equation*}
where $\psi_j := \psi(\alpha, j)$.
Let  $s_t := \|X_t\|_2$ and we have
\begin{equation*}
s_{t+1}
\le
a s_t + b
+
\sum_{j=1}^{t+1} \|\psi_j\|_2\, s_{t+1-j}
+
\|W_t\|_2 .
\end{equation*}
Separate the $j=1$ term:
\begin{equation*}
s_{t+1}
\le
\bigl(a + \|\psi_1\|_2\bigr) s_t
+
\sum_{j=2}^{t+1} \|\psi_j\|_2\, s_{t+1-j}
+
b
+
\|W_t\|_2 .
\end{equation*}
Define the nonnegative coefficients
\begin{equation*}
\beta_0 := a + \|\psi_1\|_2,
\qquad
\beta_k := \|\psi_{k+1}\|_2,
\quad k \ge 1 .
\end{equation*}
Then
\begin{equation}
\label{eq:induction_1_proof}
s_{t+1}
\le
\sum_{k=0}^{t} \beta_k\, s_{t-k}
+
b
+
\|W_t\|_2 .
\end{equation}
Define $H_t$ by
\begin{equation}
\label{eq:define_H}
H_0 = 1,
\qquad
H_{t+1} = \sum_{k=0}^{t} \beta_k\, H_{t-k},
\quad t \ge 0 .
\end{equation}
Because all $\beta_k \ge 0$, we have $H_t \ge 0$ for all $t$.\\
We claim that for all $t \ge 0$,
\begin{equation}
\label{eq:induction_1}
s_t \;\le\; H_t s_0
\;+\;
\sum_{k=0}^{t-1} H_{t-1-k}\,\bigl(b + \|W_k\|_2\bigr).
\end{equation}
We prove \eqref{eq:induction_1} by induction as follows. \\
\textbf{Base case $t=0$.} The right-hand side equals $H_0 s_0 = s_0$, so equality holds. \\
\textbf{Inductive step.}
Assume \eqref{eq:induction_1} holds for all indices $\le t$.
Using \eqref{eq:induction_1_proof}, we have
\begin{equation*}
s_{t+1}
\;\le\;
\sum_{k=0}^{t} \beta_k s_{t-k}
\;+\;
b
\;+\;
\|W_t\|_2 .
\end{equation*}
Apply the induction hypothesis \eqref{eq:induction_1} to each $s_{t-k}$
\begin{equation*}
s_{t-k}
\;\le\;
H_{t-k}s_0
\;+\;
\sum_{r=0}^{t-k-1} H_{t-k-1-r}\,\bigl(b + \|W_r\|_2\bigr).
\end{equation*}
Substituting it into \eqref{eq:induction_1_proof}, we obtain
\begin{align}
\label{eq:double_sum}
s_{t+1}
&\le
\Bigl(\sum_{k=0}^{t} \beta_k H_{t-k}\Bigr) s_0
+ \sum_{k=0}^{t} \beta_k
   \sum_{r=0}^{t-k-1} H_{t-k-1-r}\,\bigl(b + \|W_r\|_2\bigr)
+ b + \|W_t\|_2 .
\end{align}
By definition \eqref{eq:define_H}
\(
\sum_{k=0}^{t} \beta_k H_{t-k} = H_{t+1},
\)
we can rewrite the double sum in \eqref{eq:double_sum} as 
\begin{equation*}
\sum_{k=0}^{t} \beta_k
\sum_{r=0}^{t-k-1} H_{t-k-1-r}\,\bigl(b + \|W_r\|_2\bigr)
=
\sum_{r=0}^{t-1} H_{t-r}\,\bigl(b + \|W_r\|_2\bigr).
\end{equation*}
Therefore,
\begin{equation*}
s_{t+1}
\;\le\;
H_{t+1}s_0
\;+\;
\sum_{r=0}^{t-1} H_{t-r}\,\bigl(b + \|W_r\|_2\bigr)
\;+\;
b + \|W_t\|_2
=
H_{t+1}s_0
+
\sum_{r=0}^{t} H_{t-r}\,\bigl(b + \|W_r\|_2\bigr),
\end{equation*}
which is exactly \eqref{eq:induction_1} with $t \mapsto t+1$.

Define
\begin{equation*}
H_T^{\max}
\;:=\;
\max_{0 \le t \le T} H_t,
\qquad
H_T^{\Sigma}
\;:=\;
\sum_{k=0}^{T-1} H_k .
\end{equation*}
From \eqref{eq:induction_1}, for any $ 0 \le t \le T$, we have
\begin{align*}
s_t
&\le
H_t s_0
+
\sum_{k=0}^{t-1} H_{t-1-k}\bigl(b + \|W_k\|_2\bigr) \\
&\le
H_T^{\max} s_0
+
H_T^{\Sigma} b
+
H_T^{\Sigma} \max_{k \le T-1} \|W_k\|_2 .
\end{align*}
Thus,
\begin{equation*}
\max_{t \le T} \|X_t\|_2
\;\le\;
H_T^{\max} \|X_0\|_2
\;+\;
H_T^{\Sigma} b
\;+\;
H_T^{\Sigma} \max_{0 \le k \le T-1} \|W_k\|_2 .
\end{equation*}
Let $n := \dim(W_t)$ and $\sigma_w^2 := \lambda_{\max}(\Sigma_w)$. Using Lemma~\ref{lem:subguassian_bound}, we have for any fixed $\epsilon \in (0,1)$,
\begin{equation*}
\mathbb{P}\!\left(
\|W\|_2
\le
\sigma_w \sqrt{
\varepsilon_1(\epsilon)\, n
+
\varepsilon_2(\epsilon)\, \log(1/\eta)
}
\right)
\;\ge\;
1 - \eta ,
\end{equation*}
where 
\begin{equation*}
\varepsilon_1(\epsilon)
\;=\;
\frac{2 \log(1 + 2/\epsilon)}{(1 - \epsilon)^2},
\qquad
\varepsilon_2(\epsilon)
\;=\;
\frac{2}{(1 - \epsilon)^2}.
\end{equation*}
Apply this bound to each $W_k$ with $\eta = \delta / T$, and use a union bound
over $k = 0, \ldots, T-1$
\begin{equation*}
\mathbb{P}\!\left(
\max_{0 \le k \le T-1} \|W_k\|_2
\le
\sigma_w
\sqrt{
\varepsilon_1(\epsilon)\, n
+
\varepsilon_2(\epsilon)\, \log\!\frac{T}{\delta}
}
\right)
\;\ge\;
1 - \delta.
\end{equation*}
Thus with probability at least $1 - \delta$,
\begin{equation*}
\max_{t \le T} \|X_t\|_2
\;\le\;
\underbrace{H_T^{\max} \|X_0\|_2
+
H_T^\Sigma b
+
H_T^\Sigma \sigma_w
\sqrt{
\varepsilon_1(\epsilon)\, n
+
\varepsilon_2(\epsilon)\, \log\!\frac{T}{\delta}
}}_{R(\delta)}.  
\end{equation*}  
\end{proof}
Now let us generalize the result by fixing time $t_0$ and conditioning on the realized history $x_{0:t_0}$. Define the shifted sequence and noises for the future window as follows
\begin{equation*}
\tilde{s}_\ell := s_{t_0+\ell},
\qquad
\tilde{W}_\ell := W_{t_0+\ell},
\qquad
T- t_0 \ge \ell \ge 0.
\end{equation*}
Now apply \eqref{eq:induction_1_proof} at time $t=t_0+\ell$:
\begin{equation*}
\tilde{s}_{\ell+1}
= s_{t_0+\ell+1}
\le
\sum_{k=0}^{t_0+\ell}\beta_k\, s_{t_0+\ell-k}
\;+\; b \;+\; \lVert \tilde{W}_\ell\rVert .
\end{equation*}
The index inside $s_{t_0+\ell-k}$ is $\ge t_0$ iff $k \le \ell$. So split:
\begin{equation*}
\sum_{k=0}^{t_0+\ell}\beta_k\, s_{t_0+\ell-k}
=
\underbrace{\sum_{k=0}^{\ell}\beta_k\, \tilde{s}_{\ell-k}}_{\text{depends on future states}}
\;+\;
\underbrace{\sum_{k=\ell+1}^{t_0+\ell}\beta_k\, s_{t_0+\ell-k}}_{\text{history}}.
\end{equation*}
Define the history forcing term
\begin{equation}
h_\ell := \sum_{k=\ell+1}^{t_0+\ell}\beta_k\, s_{t_0+\ell-k}.
\end{equation}
So the restarted recursion becomes
\begin{equation*}
\label{eq:restarted_recursion}
\tilde{s}_{\ell+1}
\le
\sum_{k=0}^{\ell}\beta_k\, \tilde{s}_{\ell-k}
\;+\; \underbrace{(b+h_\ell)}_{\tilde{b}_\ell}
\;+\; \lVert \tilde{W}_\ell\rVert.
\end{equation*}
Define the same impulse response $H$ but now on the restarted timeline
\begin{equation*}
\tilde{H}_0 = 1,
\qquad
\tilde{H}_{\ell+1} = \sum_{k=0}^{\ell} \beta_k\, \tilde{H}_{\ell-k},
\end{equation*}
we claim for all $T - t_0 \ge \ell \ge 0$,
\begin{equation*}
\label{eq:induction_1_gener}
\tilde{s}_{\ell}
\le
\tilde{H}_{\ell}\,\tilde{s}_0
+
\sum_{r=0}^{\ell-1}
\tilde{H}_{\ell-1-r}\Bigl(\tilde{b}_{r} + \|\tilde{W}_{r}\|\Bigr),
\end{equation*}
where
\begin{equation*}
\tilde{s}_0 = s_{t_0} = \|x_{t_0}\|,
\qquad
\tilde{b}_r = b + h_r,
\qquad
h_r = \sum_{j=0}^{t_0-1} \beta_{t_0+r-j}\, s_j .
\end{equation*}
We prove \eqref{eq:induction_1_gener} by induction as follows. \\
\textbf{Base $\ell=0$.} RHS is $\tilde{H}_0 \tilde{s}_0=\tilde{s}_0$. Equality holds. \\
\textbf{Inductive step.}
Assume \eqref{eq:induction_1_gener} holds for all indices $\le \ell$. By \eqref{eq:restarted_recursion} and induction hypothesis \eqref{eq:induction_1_gener}, we have
\begin{equation*}
\tilde{s}_{\ell+1}
\le
\Bigl(\sum_{k=0}^{\ell}\beta_k\,\tilde{H}_{\ell-k}\Bigr)\tilde{s}_0
+
\sum_{k=0}^{\ell}\beta_k
\sum_{r=0}^{\ell-k-1}
\tilde{H}_{\ell-k-1-r}\bigl(\tilde{b}_r+\|\tilde{W}_r\|\bigr)
+\tilde{b}_{\ell}+\|\tilde{W}_{\ell}\|.
\end{equation*}
Since
\begin{equation*}
\sum_{k=0}^{\ell}\beta_k \sum_{r=0}^{\ell-k-1}\tilde{H}_{\ell-k-1-r}(\tilde{b}_r+\|\tilde{W}_r\|)
=
\sum_{r=0}^{\ell-1}\tilde{H}_{\ell-r}\bigl(\tilde{b}_r+\|\tilde{W}_r\|\bigr),
\end{equation*}
then 
\begin{equation*}
\tilde{s}_{\ell+1}
\le
\tilde{H}_{\ell+1}\tilde{s}_0
+
\sum_{r=0}^{\ell-1}\tilde{H}_{\ell-r}\bigl(\tilde{b}_r+\|\tilde{W}_r\|\bigr)
+\tilde{b}_{\ell}+\|\tilde{W}_{\ell}\|
=
\tilde{H}_{\ell+1}\tilde{s}_0
+
\sum_{r=0}^{\ell}\tilde{H}_{\ell-r}\bigl(\tilde{b}_r+\|\tilde{W}_r\|\bigr),
\end{equation*}
which is exactly \eqref{eq:induction_1_gener} with $\ell \mapsto \ell+1$.

\begin{lemma}
\label{lem:bound_state_conditional}
Under Assumption~\ref{asp:Lipschitz_continuity}, fix a time $t_0\in\{0,1,\dots,T\}$ and suppose
the past states $x_0,\dots,x_{t_0}$ are given (i.e., we condition on
$X_{0:t_0}=x_{0:t_0}$). Let $L:=T-t_0$ and define the coefficients
\(
\beta_0 := a + \|\psi(\alpha,1)\|_2\),  \(
\beta_k := \|\psi(\alpha,k+1)\|_2,\quad k\ge 1\), \( a := L_f + U_{\max}L_g,
\)
and the sequence $\{\tilde H_\ell\}_{\ell\ge 0}$ by
\(
\tilde H_0=1, \;
\tilde H_{\ell+1}=\sum_{k=0}^{\ell}\beta_k\,\tilde H_{\ell-k}.
\)
Let $\tilde H_L^{\max}:=\max_{0\le \ell\le L}\tilde H_\ell$,
$\tilde H_L^{\Sigma}:=\sum_{k=0}^{L-1}\tilde H_k$,
$b:=b_f+U_{\max}b_g$,
and define
\(
h_r := \sum_{j=0}^{t_0-1}\beta_{t_0+r-j}\,\|x_j\|_2.
\)
Then for any $\delta\in(0,1)$, with conditional probability at least $1-\delta$
given $X_{0:t_0}=x_{0:t_0}$,
\begin{align}\label{eq:state_bound_conditional}
\max_{t_0\le t\le T}\|X_t\|_2
\le
\tilde H_L^{\max}\|x_{t_0}\|_2
+
\max_{0\le \ell \le L}\sum_{r=0}^{\ell-1}\tilde{H}_{\ell-1-r}h_r
+ b\tilde H_L^{\Sigma} +
\tilde H_L^{\Sigma}\sigma_w
\sqrt{\varepsilon_1 n + \varepsilon_2 \log\!\frac{L}{\delta}} ,
\end{align}
where $\sigma_w = \sqrt{\lambda_{max}(\Sigma_w)}$.
\end{lemma}
\begin{proof}
Define
\begin{equation*}
\tilde{H}_L^{\max}
:= \max_{0\le \ell \le L}\tilde{H}_\ell,
\qquad
\tilde{H}_L^{\Sigma}
:= \sum_{k=0}^{L-1}\tilde{H}_k,
\end{equation*}
where $L = T - t_0$. For any $\ell \le L$,
\begin{align*}
\tilde{s}_\ell
&\le
\tilde{H}_\ell \tilde{s}_0
+
\sum_{r=0}^{\ell-1}\tilde{H}_{\ell-1-r}\,\tilde{b}_r
+
\sum_{r=0}^{\ell-1}\tilde{H}_{\ell-1-r}\,\|\tilde{W}_r\|_2 \\
& \le \tilde{H}_L^{\max}\,\|x_{t_0}\|_2 + \sum_{r=0}^{\ell-1}\tilde{H}_{\ell-1-r}\,\tilde{b}_r + \tilde{H}_L^{\Sigma} \max_{0\le r\le L-1}\|\tilde{W}_r\| \\
& \le \tilde{H}_L^{\max}\,\|x_{t_0}\|_2 + b\sum_{k=0}^{\ell-1}\tilde{H}_k + \max_{0\le \ell \le L}\sum_{r=0}^{\ell-1}\tilde{H}_{\ell-1-r}h_r + \tilde{H}_L^{\Sigma} \max_{0\le r\le L-1}\|\tilde{W}_r\|.
\end{align*}
Thus 
\begin{equation*}
\max_{t_0\le \tau \le T}\|X_\tau\|_2
\le
\tilde{H}_L^{\max}\,\|x_{t_0}\|_2
+
b\,\tilde{H}_L^{\Sigma}
+
\max_{0\le \ell \le L}\sum_{r=0}^{\ell-1}\tilde{H}_{\ell-1-r}h_r
+
\tilde{H}_L^{\Sigma}\,
\max_{t_0\le k \le T-1}\|W_k\|_2.
\end{equation*}
Apply Lemma~\ref{lem:subguassian_bound} to each $W_k$ with $\eta=\delta/L$ and union bound over
$k=t_0,\dots,T-1$:
\begin{equation*}
\mathbb{P}\!\left(
\max_{t_0\le k\le T-1}\|W_k\|_2
\le
\sigma_w\sqrt{\epsilon_1(\epsilon)\,n+\epsilon_2(\epsilon)\,\log\!\frac{L}{\delta}}
\right)
\ge 1-\delta.
\end{equation*}
Then with probability at least $1-\delta$ conditioning on $X_{0:t_0}=x_{0:t_0}$
\begin{align*}
\max_{t_0\le \tau \le T}\|X_\tau\|_2
&\le
\tilde{H}_L^{\max}\,\|x_{t_0}\|_2
+
b\,\tilde{H}_L^{\Sigma}\notag\\
&\quad+
\max_{0\le \ell \le L}\sum_{r=0}^{\ell-1}\tilde{H}_{\ell-1-r}
\left(
\sum_{j=0}^{t_0-1}\beta_{t_0+r-j}\,\|x_j\|_2
\right)
+
\tilde{H}_L^{\Sigma}\,\sigma_w
\sqrt{\epsilon_1(\epsilon)\,n+\epsilon_2(\epsilon)\,\log\!\frac{L}{\delta}}
\end{align*}
\end{proof}
\subsection{Proof of Lemma~\ref{lem:trunc_error_2_cond}}
\label{pf:trunc_error_2_cond}
\begin{lemma}
\label{lem:trunc_error_2}
On any event under which the state trajectory is uniformly bounded, i.e., \(\|x_t\|\le X_{\max}\) for all \(0\le t\le T\), the truncation error satisfies, for all \(0\le t\le T\),
\begin{equation*}\label{eq:trunc_error_2}
\|x_t - x_t^{(M)}\|
\;\le\;
\frac{X_{\max} C_{\max}}{\alpha_{\min}}\,
M^{-\alpha_{\min}}
\sum_{s=0}^{t-1} r_s.
\end{equation*}
Here \(X_{\max}:=\max_{0\le t\le T}\|x_t\|\), \(\alpha_{\min}:=\min_{1\le i\le n}\alpha_i\), and
\(
C_{\max}
:= \max_{1\le i\le n}
\frac{
e^{\frac{1}{12(1-\alpha_i)}} \sqrt{2}\,
(1-\alpha_i)^{-(\alpha_i + \tfrac{3}{2})}
}{
|\Gamma(-\alpha_i)|
}.
\)
The sequence \(\{r_t\}_{t\ge 0}\) is defined by
\[
r_0 = 1,
\qquad
r_t = \sum_{j=1}^{M} k_j\, r_{t-j},
\quad t \ge 1,
\]
where \(k_1 := L_f + L_g U_{max} + \max_{1 \le i \le n} |\psi(\alpha_i, 1)|\) and \( k_j := \max_{1 \le i \le n} |\psi(\alpha_i, j)|\) with \( j=2,\ldots,M\).
\end{lemma}
\begin{proof}
We first analyze the following term
\begin{align*}
\sum_{j=1}^{\infty}\psi(\alpha, j) &= \sum_{j=1}^{\infty}\frac{\Gamma(j-\alpha)}{\Gamma(-\alpha)\Gamma(j+1)} 
=  \frac{1}{\Gamma(-\alpha)}\sum_{j=1}^{\infty}\frac{\Gamma(j-\alpha)}{\Gamma(j+1)}
\end{align*}
By Bohr--Mollerup Theorem, there is a positive constant C such that 
\begin{equation*}
    Cx^{x-1/2} e^{-x} \leq \Gamma(x) \leq C x^{x-1/2} e^{-x} e^{1/(12x)}.
\end{equation*}
So we have the following equalities
\begin{align*}
\frac{C(j-\alpha)^{j-\alpha-\frac{1}{2}}e^{\alpha-j}e^{-\frac{1}{12(j+1)}}}{C(j+1)^{j+\frac{1}{2}}e^{-j-1}} &\leq \frac{\Gamma(j-\alpha)}{\Gamma(j+1)} \leq \frac{C(j-\alpha)^{j-\alpha-\frac{1}{2}}e^{\alpha-j}e^{\frac{1}{12(j-\alpha)}}}{C(j+1)^{j+\frac{1}{2}}e^{-j-1}}\\
(\frac{j-\alpha}{j+1})^{j+1}\frac{e^{-\frac{1}{12(j+1)}}e^{\alpha+1}}{(j+1)^{\frac{1}{2}}(j-\alpha)^{\alpha+\frac{1}{2}}}\frac{j+1}{j-\alpha} &\leq \frac{\Gamma(j-\alpha)}{\Gamma(j+1)} \\
&\leq (\frac{j-\alpha}{j+1})^{j+1}\frac{e^{\frac{1}{12(j-\alpha)}}e^{\alpha+1}}{(j+1)^{\frac{1}{2}}(j-\alpha)^{\alpha+\frac{1}{2}}}\frac{j+1}{j-\alpha}\\
(1-\frac{\alpha+1}{j+1})^{j+1}\frac{e^{-\frac{1}{12(j+1)}}e^{\alpha+1}(j+1)^{\frac{1}2{}}}{(j-\alpha)^{\alpha+\frac{3}{2}}}&\leq \frac{\Gamma(j-\alpha)}{\Gamma(j+1)} \\
&\leq (1-\frac{\alpha+1}{j+1})^{j+1}\frac{e^{\frac{1}{12(j-\alpha)}}e^{\alpha+1}(j+1)^{\frac{1}2{}}}{(j-\alpha)^{\alpha+\frac{3}{2}}}
\end{align*}
Taking the limit of both side (\(j \to \infty\)), we have the following
\begin{equation*}
    \frac{\Gamma(j-\alpha)}{\Gamma(j+1)} \sim j^{-\alpha -1}.
\end{equation*}
By the convergence result, we have
\begin{align*}
     \sum_{j=M+1}^{\infty} |\psi(\alpha,j)| &\leq \sum_{j=M+1}^{\infty} C_\alpha j^{-\alpha-1} 
     = C_\alpha\sum_{j=M+1}^{\infty} j^{-(\alpha + 1)} 
     = \frac{C_\alpha}{\alpha} M^{-\alpha},
\end{align*}
where $C_\alpha = \frac{
e^{\frac{1}{12(1-\alpha)}} \sqrt{2}\,
(1-\alpha)^{-(\alpha + \tfrac{3}{2})}
}{
|\Gamma(-\alpha)|
}.$
We now give the derivation of the constant \(C_\alpha\) in the scalar case. We start from the bound 
\begin{equation*}
    \frac{\Gamma(j-\alpha)}{\Gamma(j+1)} \leq (1-\frac{\alpha+1}{j+1})^{j+1}\frac{e^{\frac{1}{12(j-\alpha)}}e^{\alpha+1}(j+1)^{\frac{1}2{}}}{(j-\alpha)^{\alpha+\frac{3}{2}}}.
\end{equation*}
For $0 < \beta < 1$ we have $\ln(1-\beta) \le -\beta$, hence
\begin{equation*}
(1-\beta)^{\,j+1}
= \exp\!\big((j+1)\ln(1-\beta)\big)
\le \exp\!\big(-(j+1)\beta\big).
\end{equation*}
Take $\displaystyle \beta = \frac{\alpha+1}{j+1} \in (0,1)$. Then
\begin{equation*}
\left(1 - \frac{\alpha + 1}{j+1}\right)^{j+1}
\le \exp\!\left( -(j+1)\frac{\alpha+1}{j+1} \right)
= e^{-(\alpha+1)}.
\end{equation*}
Multiplying by $e^{\alpha+1}$ we get
\begin{equation*}
\left(1 - \frac{\alpha + 1}{j+1}\right)^{j+1} e^{\alpha+1} \le 1.
\end{equation*}
So it simplifies to
\begin{equation*}
\frac{\Gamma(j-\alpha)}{\Gamma(j+1)}
\le 
e^{\frac{1}{12(j-\alpha)}} \,
\frac{(j+1)^{1/2}}{(j-\alpha)^{\alpha + 3/2}} .
\end{equation*}
Since $j > \alpha$, we have $j - \alpha \ge 1 - \alpha$, hence
\begin{equation*}
\frac{1}{12(j-\alpha)} \le \frac{1}{12(1-\alpha)}.
\end{equation*}
Thus
\begin{equation*}
e^{\frac{1}{12(j-\alpha)}} \le e^{\frac{1}{12(1-\alpha)}}.
\end{equation*}
Consider
\begin{equation*}
\frac{(j+1)^{1/2}}{(j-\alpha)^{\alpha + \frac{3}{2}}}.
\end{equation*}
Write everything in terms of $j$:
\begin{equation*}
\frac{(j+1)^{1/2}}{(j-\alpha)^{\alpha + \frac{3}{2}}}
= j^{-\alpha - 1}
\left(1 + \frac{1}{j}\right)^{1/2}
\left(1 - \frac{\alpha}{j}\right)^{-(\alpha + \frac{3}{2})}.
\end{equation*}
(Just factor $j^{1/2}$ from $j+1$ and $j^{\alpha + 3/2}$ from $j - \alpha$.)
So it becomes
\begin{equation*}
\frac{\Gamma(j-\alpha)}{\Gamma(j+1)}
\le 
e^{\frac{1}{12(j-\alpha)}} \,
j^{-(1+\alpha)}
\left(1 + \frac{1}{j}\right)^{1/2}
\left(1 - \frac{\alpha}{j}\right)^{-(\alpha + \frac{3}{2})}.
\end{equation*}
For all $j \ge 1$,
\begin{equation*}
1 + \frac{1}{j} \le 2 
\qquad \Longrightarrow \qquad
\left(1 + \frac{1}{j}\right)^{1/2} \le \sqrt{2}.
\end{equation*}
For $j \ge 1$ and $0 < \alpha < 1$,
\begin{equation*}
1 - \frac{\alpha}{j} \ge 1 - \alpha.
\end{equation*}
The function $t \mapsto t^{-(\alpha + \frac{3}{2})}$ is decreasing on $(0,\infty)$,  
so the maximum occurs at the smallest $t$. Hence,
\begin{equation*}
\left(1 - \frac{\alpha}{j}\right)^{-(\alpha + \frac{3}{2})} \leq (1 - \alpha)^{-(\alpha + \frac{3}{2})}.
\end{equation*}
Then we obtain
\begin{equation*}
\frac{\Gamma(j-\alpha)}{\Gamma(j+1)}
\le 
e^{\frac{1}{12(1-\alpha)}}
\sqrt{2}\,
(1-\alpha)^{-(\alpha + \frac{3}{2})}
\, j^{-(1+\alpha)}.
\end{equation*}
Thus we can choose the explicit constant
\begin{equation*}
C_{\mathrm{ratio}}(\alpha)
=
e^{\frac{1}{12(1-\alpha)}}
\sqrt{2}\,
(1-\alpha)^{-(\alpha + \frac{3}{2})}.
\end{equation*}
This depends only on $\alpha$ and works for all $j \ge 1$.
Since
\begin{equation*}
|\psi(\alpha, j)|
\le 
\frac{C_{\mathrm{ratio}}(\alpha)}{|\Gamma(-\alpha)|} \,
j^{-(1+\alpha)},
\end{equation*}
we can take
\begin{equation*}
C_\alpha = 
\frac{
e^{\frac{1}{12(1-\alpha)}} \sqrt{2}\,
(1-\alpha)^{-(\alpha + \tfrac{3}{2})}
}{
|\Gamma(-\alpha)|
}
\end{equation*} 
Let the truncation error be
\begin{equation*}
e^{(M)}_{t+1} := x_{t+1} - x^{(M)}_{t+1}.
\end{equation*}
Note there is no randomness in the truncation error since we use the same noise sequence in \eqref{eq:true_fods} and \eqref{eq:stochas_truncated_FODS}. By Assumption~\ref{asp:Lipschitz_continuity}, we have
\begin{align}
\| e^{(M)}_{t+1} \|
&\le
L_f \| e^{(M)}_{t} \|
+ L_g \|u_t\| \| e^{(M)}_{t} \|
+ \sum_{j=1}^{M} \|\psi(\alpha,j)\|\, \| e^{(M)}_{t+1-j} \|
+ \left\| \sum_{j=M+1}^{t+1} \psi(\alpha,j) x_{t+1-j} \right\| \notag \\
&\leq L_f \| e^{(M)}_{t} \|
+ L_g \|u_t\| \| e^{(M)}_{t} \|
+ \sum_{j=1}^{M} \|\psi(\alpha,j)\|\, \| e^{(M)}_{t+1-j} \| +  \sum_{j=M+1}^{t+1} \|\psi(\alpha,j)\|\ X_{max}.
\label{eq:truncated_error_proof1}
\end{align}
Define
\[
\alpha_{\min} := \min_i \alpha_i, 
\qquad 
C_{\max} := \max_i C_{\alpha_i},
\]
where each scalar constant $C_{\alpha_i}$ is from the scalar bound
\[
|\psi(\alpha_i, j)| \le C_{\alpha_i}\, j^{-(1+\alpha_i)}.
\]
Because $\psi(\alpha, j)$ is diagonal,
\[
\|\psi(\alpha, j)\|
= \max_{1 \le i \le n} |\psi(\alpha_i, j)|
\le \max_i C_{\alpha_i}\, j^{-(1+\alpha_i)}.
\]
Since $\alpha_i \ge \alpha_{\min}$, we have
\[
j^{-(1+\alpha_i)} \le j^{-(1+\alpha_{\min})},
\]
so
\begin{equation*}
\|\psi(\alpha, j)\| \le C_{\max}\, j^{-(1+\alpha_{\min})}.
\end{equation*}
Now, for the tail sum:
\begin{equation*}
\sum_{j=M+1}^{\infty} \|\psi(\alpha, j)\|
\le 
C_{\max} \sum_{j=M+1}^{\infty} j^{-(1+\alpha_{\min})}.
\end{equation*}
Thus we have
\begin{equation*}
C_{\max} \sum_{j=M+1}^{\infty} j^{-(1+\alpha_{\min})}
\le \frac{C_{\max}}{\alpha_{\min}}\, M^{-\alpha_{\min}}.
\end{equation*}
For the last term, we have
\begin{align*}
\left\| \sum_{j=M+1}^{t+1} \psi(\alpha, j) x_{t+1-j} \right\|
&\le \sum_{j=M+1}^{t+1} \|\psi(\alpha, j)\| \, \|x_{t+1-j}\|.
\end{align*}
Since $\|x_k\| \le X_{\max}$:
\begin{align*}
\left\| \sum_{j=M+1}^{t+1} \psi(\alpha, j) x_{t+1-j} \right\|
&\le X_{\max} \sum_{j=M+1}^{\infty} \|\psi(\alpha, j)\|.
\end{align*}
Then
\begin{equation*}
\left\| \sum_{j=M+1}^{t+1} \psi(\alpha, j) x_{t+1-j} \right\|
\le 
X_{\max} \frac{C_{\max}}{\alpha_{\min}} M^{-\alpha_{\min}}.
\end{equation*}
Let us denote
\begin{equation*}
a_t := \|e_t^{(M)}\|,
\qquad
b_j := \|\psi(\alpha,j)\|
= \max_i |\psi(\alpha_i,j)| \ge 0,
\qquad
A_t := L_f + L_g \|u_t\|.
\end{equation*}
Then the inequality \eqref{eq:truncated_error_proof1} becomes
\begin{equation*}
a_{t+1}
\;\le\;
A_t\, a_t
\;+\;
\sum_{j=1}^{M} b_j\, a_{t+1-j}
\;+\;
X_{\max} \sum_{j=M+1}^{t+1} b_j .
\end{equation*}
If we upper-bound $A_t \le A := L_f + L_g U_{\max}$, then
\begin{equation*}
a_{t+1}
\;\le\;
A a_t
+
\sum_{j=1}^{M} b_j\, a_{t+1-j}
+
c_M,
\qquad
c_M := \frac{X_{\max} K_{\max}}{\alpha_{\min}}\, M^{-\alpha_{\min}} .
\end{equation*}

Combine the $a_t$ terms by defining 
\begin{equation*}
k_1 := A + b_1,
\qquad
k_j := b_j \quad (j = 2,\ldots,M).
\end{equation*}
Then
\begin{equation*}
a_{t+1}
\;\le\;
\sum_{j=1}^{M} k_j\, a_{t+1-j}
+
c_M .
\end{equation*}
Define $r_t$ by
\begin{equation*}
r_0 = 1,
\qquad
r_t = \sum_{j=1}^{M} k_j\, r_{t-j},
\quad (t \ge 1).
\end{equation*}
Then 
\begin{equation}
\label{eq:recursion_a_t}
a_t
\;\le\;
r_t\, a_0
+
c_M \sum_{s=0}^{t-1} r_s,
\qquad
t \ge 1 .
\end{equation}
We now proof \eqref{eq:recursion_a_t} by induction. Define
\begin{equation*}
d_0 := a_0,
\qquad
d_t := r_t a_0 + c_M \sum_{s=0}^{t-1} r_s,
\quad (t \ge 1).
\end{equation*}
We first show $d_t$ satisfies the same recursion but with equality
\begin{equation*}
d_t
=
\sum_{j=1}^{M} k_j\, d_{t-j}
+
c_M .
\end{equation*}
Start with the right-hand side:
\begin{align*}
\sum_{j=1}^{M} k_j d_{t-j} + c_M
&=
\sum_{j=1}^{M} k_j
\left(
r_{t-j} a_0
+
c_M \sum_{s=0}^{t-j-1} r_s
\right)
+
c_M \notag\\
&=
a_0 \sum_{j=1}^{M} k_j r_{t-j}
+
c_M \sum_{j=1}^{M} k_j \sum_{s=0}^{t-j-1} r_s
+
c_M .
\end{align*}
By definition of $r_t$,
\begin{equation*}
\sum_{j=1}^{M} k_j r_{t-j} = r_t,
\end{equation*}
so
\begin{equation*}
a_0 \sum_{j=1}^{M} k_j r_{t-j} = r_t a_0.
\end{equation*}
Define
\begin{equation*}
R_t := \sum_{s=0}^{t-1} r_s \quad (t \ge 1),
\qquad
R_0 := 0.
\end{equation*}
Then $\sum_{s=0}^{t-j-1} r_s = R_{t-j}$, so the double sum is
\(
\sum_{j=1}^{M} k_j R_{t-j}.
\)
Now we prove
\begin{equation*}
R_t
=
1
+
\sum_{j=1}^{M} k_j R_{t-j}. 
\end{equation*}
By definition,
\begin{equation*}
R_t
=
\sum_{s=0}^{t-1} r_s
=
r_0 + \sum_{s=1}^{t-1} r_s
=
1 + \sum_{s=1}^{t-1} r_s.
\end{equation*}

For each $s \ge 1$, use the resolvent recursion
\begin{equation*}
r_s
=
\sum_{j=1}^{M} k_j r_{s-j}.
\end{equation*}
Therefore,
\begin{align*}
\sum_{s=1}^{t-1} r_s
=
\sum_{s=1}^{t-1}
\sum_{j=1}^{M} k_j r_{s-j} 
=
\sum_{j=1}^{M} k_j
\sum_{s=j}^{t-1} r_{s-j}.
\end{align*}
Recognizing that $\sum_{s=j}^{t-1} r_{s-j} = R_{t-j}$, we obtain
\begin{equation*}
\sum_{s=1}^{t-1} r_s
=
\sum_{j=1}^{M} k_j R_{t-j}.
\end{equation*}
Substituting back yields
\[
R_t
=
1
+
\sum_{j=1}^{M} k_j R_{t-j},
\]
which completes the proof. \\
Thus
\begin{equation*}
\sum_{j=1}^{M} k_j d_{t-j} + c_M
=
r_t a_0
+
c_M
\left(
\sum_{j=1}^{M} k_j R_{t-j} + 1
\right)
=
r_t a_0 + c_M R_t.
\end{equation*}
But $R_t = \sum_{s=0}^{t-1} r_s$, so this is exactly
\begin{equation*}
r_t a_0 + c_M \sum_{s=0}^{t-1} r_s = d_t.
\end{equation*}
Thus we have shown
\begin{equation*}
d_t
=
\sum_{j=1}^{M} k_j d_{t-j} + c_M.
\end{equation*}
Then we prove \(a_t \le d_t\) by induction. \\
\emph{Base case:} $t = 0$: $a_0 = d_0$. \\
\emph{Inductive step:} Assume $a_s \le d_s$ for all $s \le t-1$. Then
\begin{equation*}
a_t
\le
\sum_{j=1}^{M} k_j a_{t-j} + c_M
\le
\sum_{j=1}^{M} k_j d_{t-j} + c_M
=
d_t.
\end{equation*}
Therefore $a_t \le d_t$ for all $t$. Finally, substituting the definition of $d_t$ gives \eqref{eq:recursion_a_t}. 
Then \eqref{eq:trunc_error_2} follows since $a_0 = 0$. 
\end{proof}

\begin{lemma}
\label{lem:trunc_error_2_cond}
Fix $t_0\in\{0,1,\dots,T\}$ and assume $M\le t_0$. Conditioning on the history $x_{0:t_0}$, consider any event on which the true trajectory is uniformly bounded over $[t_0,T]$, i.e.,
\(
\|x_t\|\le X_{\mathrm{fut}}, \; \forall\, t\in\{t_0,t_0+1,\dots,T\}.
\)
Then, for every $t\in\{t_0,t_0+1,\dots,T\}$, the truncation error satisfies
\begin{equation*}
\|x_t-x_t^{(M)}\|
\;\le\;
\Bigl(X_{\mathrm{fut}}\frac{C_{\max}}{\alpha_{\min}}M^{-\alpha_{\min}} + X_{\mathrm{past}}
\sum_{j=M+1}^{T} \|\psi(\alpha,j)\| \Bigr) \sum_{s=0}^{t-t_0 -1} r_s,
\end{equation*}
where $\alpha_{\min}:=\min_{1\le i\le n}\alpha_i$, $
X_{\mathrm{past}}
:=
\max_{0\le k\le t_0}\|x_k\|
$, and
\(
C_{\max}
:= \max_{1\le i\le n}
\frac{
e^{\frac{1}{12(1-\alpha_i)}} \sqrt{2}\,
(1-\alpha_i)^{-(\alpha_i + \tfrac{3}{2})}
}{
|\Gamma(-\alpha_i)|
}.
\)
The sequence $\{r_t\}_{t\ge 0}$ is defined recursively by
\(
r_0 = 1,
\) and \(
r_t = \sum_{j=1}^{M} k_j\, r_{t-j},
\; t \ge 1,
\)
with
\(
k_1 := L_f + L_g U_{\max} + \max_{1 \le i \le n} |\psi(\alpha_i, 1)|\) and \(
k_j := \max_{1 \le i \le n} |\psi(\alpha_i, j)|,\ \ j=2,\ldots,M.
\)
\end{lemma}
\begin{proof}
Now let us generalize the result by fixing time $t_0$ and conditioning on the realized history $x_{0:t_0}$. Then
\begin{equation*}
\sum_{j=M+1}^{t+1}\|\psi(\alpha,j)\|\,\|x_{t+1-j}\|
=
\sum_{j\in S_{\mathrm{fut}}(t)}\|\psi(\alpha,j)\|\,\|x_{t+1-j}\|
+
\sum_{j\in S_{\mathrm{past}}(t)}\|\psi(\alpha,j)\|\,\|x_{t+1-j}\|,
\end{equation*}
where 
\begin{equation*}
S_{\mathrm{fut}}(t)
=
\{\, M+1,\ldots,\min(t+1,\,t-t_0)\,\},
\qquad
S_{\mathrm{past}}(t)
=
\{\, \max(M+1,\,t-t_0+1),\ldots, t+1\,\}.
\end{equation*}
Since $x_{0:t_0}$ are known, define 
\(
X_{\mathrm{past}}
:=
\max_{0\le k\le t_0}\,\|x_k\|.
\)
Then for all $j\in S_{\mathrm{past}}(t)$, we have $t+1-j\le t_0$, so
$\|x_{t+1-j}\|\le X_{\mathrm{past}}$. Hence
\begin{equation*}
\sum_{j\in S_{\mathrm{past}}(t)} \|\psi(\alpha,j)\|\,\|x_{t+1-j}\|
\le
X_{\mathrm{past}}
\sum_{j=\max(M+1,\,t-t_0+1)}^{t+1}\|\psi(\alpha,j)\|.
\end{equation*}
Assume on the event \(\|x_k\|\le X_{\mathrm{fut}}\) for \(\forall k\in\{t_0,\ldots,T\}\), then for $j\in S_{\mathrm{fut}}(t)$, $\|x_{t+1-j}\|\le X_{\mathrm{fut}}$, giving
\begin{equation*}
\sum_{j\in S_{\mathrm{fut}}(t)} \|\psi(\alpha,j)\|\,\|x_{t+1-j}\|
\le
X_{\mathrm{fut}}
\sum_{j=M+1}^{\min(t+1,\,t-t_0)} \|\psi(\alpha,j)\|.
\end{equation*}
Thus 
\begin{align*}
\left\|
\sum_{j=M+1}^{t+1}\psi(\alpha,j)\,x_{t+1-j}
\right\|
&\le
X_{\mathrm{fut}}
\sum_{j=M+1}^{\min(t+1,\,t-t_0)} \|\psi(\alpha,j)\|
+
X_{\mathrm{past}}
\sum_{j=\max(M+1,\,t-t_0+1)}^{t+1} \|\psi(\alpha,j)\| \\
&\le X_{\mathrm{fut}}\frac{C_{\max}}{\alpha_{\min}}M^{-\alpha_{\min}} + X_{\mathrm{past}}
\sum_{j=\max(M+1,\,t-t_0+1)}^{T} \|\psi(\alpha,j)\| \\
&\le X_{\mathrm{fut}}\frac{C_{\max}}{\alpha_{\min}}M^{-\alpha_{\min}} + X_{\mathrm{past}}
\sum_{j=M+1}^{T} \|\psi(\alpha,j)\|.
\end{align*}
Replace $c_M$ by $c_M^{T,t_0}: = X_{\mathrm{fut}}\frac{C_{\max}}{\alpha_{\min}}M^{-\alpha_{\min}} + X_{\mathrm{past}}
\sum_{j=M+1}^{T} \|\psi(\alpha,j)\| $, then for all $T \ge t\ge t_0$,
\begin{equation*}
a_{t+1}
\le
A a_t
+
\sum_{j=1}^{M} b_j\, a_{t+1-j}
+
c_M^{T, t_0}.
\end{equation*}
So \eqref{eq:recursion_a_t} becomes
\begin{equation*}
a_t
\;\le\;
r_{t - t_0}\, a_{t_0}
+
c_M^{T, t_0} \sum_{s=0}^{t-t_0 -1} r_s,
\qquad
t \ge t_0 .
\end{equation*}
\end{proof}

\subsection{Proof of \texorpdfstring{\Cref{lem:prob_truncation_bound}}{lemma2}}
\label{pf:bound_tail_gap_cond}

We first state the full version of the probabilistic truncation bound in \Cref{lem:prob_truncation_bound} and then provide its proof.

\begin{lemma}[Explicit probabilistic truncation bound]
Consider the stochastic FoD system \eqref{eq:true_fods} and its
$M$-step stochastic truncated counterpart
\eqref{eq:stochas_truncated_FODS} under \Cref{asp:Lipschitz_continuity}.
Fix $t_0\in\{0,\ldots,T\}$ with $M\le t_0$, and condition on
$X_{0:t_0}=x_{0:t_0}$.
Let $\{X_t\}_{t=t_0}^{T}$ and
$\{X_t^{(M)}\}_{t=t_0}^{T}$ be driven by the same future input
sequence and the same noise sequence, with the truncated system
initialized at $t_0$ using the true last $M$ states.

For any $\delta_1\in(0,1)$, with conditional probability at least
$1-\delta_1$,
\begin{equation*}
\max_{t_0\le t\le T}
\|X_t-X_t^{(M)}\|
\le
r_{\mathrm{tail}}
\bigl(T,M,\delta_1\bigr),
\end{equation*}
where
\begin{align*}
r_{\mathrm{tail}}
\bigl(T,M,\delta_1\mid x_{0:t_0}\bigr)
:={}&
\sum_{k=t_0}^{T-1}
\left(
\prod_{i=k+1}^{T-1} a_i
\right)
\nonumber\\
&\times
\left[
R(\delta_1\mid x_{0:t_0})
\frac{C_{\max}}{\alpha_{\min}}
M^{-\alpha_{\min}}
+
X_{\mathrm{past}}
\sum_{j=M+1}^{T}\|\psi(\alpha,j)\|
\right].
\end{align*}
Here $a_i=e^{c_i}$, with $c_i$ defined in \Cref{lem:Lipschitz_FM}, and $R(\delta \mid x_{0:t_0})$ denotes the right-hand side of \eqref{eq:state_bound_conditional}.
\end{lemma}

\begin{proof}
Define the tail term:
\begin{equation*}
\eta^{(M)}_{t+1}
:= \sum_{j=M+1}^{t+1} \psi_j\, X_{t+1-j}.
\end{equation*}
Then we can rewrite the stochastic fractional-order dynamical system \eqref{eq:true_fods} as follows
\begin{equation*}
X_{t+1}
= f(X_t) + g(X_t)u_t
- \sum_{j=1}^{M} \psi_j\, X_{t+1-j}
+ W_t
- \eta^{(M)}_{t+1}.
\end{equation*}
In augmented form (same $F_M$ and $G_M$), this becomes
\begin{equation*}
S_{t+1}
= F_M(S_t,u_t) + G_M W_t + d^{(M)}_{t+1},
\end{equation*}
where
\begin{equation*}
d^{(M)}_{t+1}
:=
\begin{bmatrix}
-\eta^{(M)}_{t+1}\\
0\\
\vdots\\
0
\end{bmatrix}.
\end{equation*}
Define
\[
v^{\mathrm{tail}}_t := S_t - S_t^{(M)}.
\]
Subtract the truncated stochastic dynamics from the true dynamics
\begin{align}
v^{\mathrm{tail}}_{t+1}
&=
\bigl(F_M(S_t,u_t) - F_M(S_t^{(M)},u_t)\bigr)
+ \bigl(G_M W_t - G_M W_t\bigr)
+ d^{(M)}_{t+1}  \notag\\
&=
F_M(S_t,u_t) - F_M(S_t^{(M)},u_t)
+ d^{(M)}_{t+1}.
\label{eq:unroll_diff_dyn}
\end{align}
By Lemma~\ref{lem:Lipschitz_FM}, we have
\begin{equation*}
\|v^{\mathrm{tail}}_{t+1}\|
\le
a_t \|v^{\mathrm{tail}}_t\|
+ \|d^{(M)}_{t+1}\|
=
a_t \|v^{\mathrm{tail}}_t\|
+ \|\eta^{(M)}_{t+1}\|,
\end{equation*}
where \(a_t = e^{c_t}\). Unroll \eqref{eq:unroll_diff_dyn} with $v^{\mathrm{tail}}_0 = 0$
\begin{equation}
\label{eq:v_tail}
\|v^{\mathrm{tail}}_t\|
\le
\sum_{k=0}^{t-1}
\left(
\prod_{i=k+1}^{t-1} a_i
\right)
\,
\|\eta^{(M)}_{k+1}\|.
\end{equation}
On any event where the true states are bounded
\begin{equation*}
\mathcal{G}_t := \bigcap_{s=0}^{t}\left\{\|x_s\|\le R_s\right\},
\end{equation*}
we have
\begin{equation*}
\label{eq:eta_k}
    \|\eta_{k+1}^{(M)}\| \le R_{max} \frac{C_{\max}}{\alpha_{\min}} M^{-\alpha_{\min}},
\end{equation*}
where $R_{\max}:=\max_{0\le s\le t} R_s$. Substitute \eqref{eq:eta_k} into \eqref{eq:v_tail}, we have on $\mathcal{G}_t$,
\begin{equation*}
\|S_t - S_t^{(M)}\|
\le
r_{\mathrm{tail}}(t,M)
:=
\sum_{k=0}^{t-1}
\left(
\prod_{i=k+1}^{t-1} a_i
\right)
R_{max} \frac{C_{\max}}{\alpha_{\min}} M^{-\alpha_{\min}}.
\end{equation*}
Then using $\|X_t - X_t^{(M)}\| \le \|S_t - S_t^{(M)}\|$ and Lemma~\ref{lem:bound_state}, we have
\begin{equation*}
\|X_t - X_t^{(M)}\|
\le
\sum_{k=0}^{t-1}
\left(
\prod_{i=k+1}^{t-1} a_i
\right)
R{(\delta)} \frac{C_{\max}}{\alpha_{\min}} M^{-\alpha_{\min}},
\end{equation*}
holds with probability at least $1-\delta$, where $R{(\delta)} = H_T^{\max} \|x_0\|_2
+
H_T^\Sigma b
+
H_T^\Sigma \sigma_w
\sqrt{
\varepsilon_1\, n
+
\varepsilon_2\, \log\!\frac{T}{\delta}
}$. \\
Now let us generalize the result by fixing time $t_0$ and conditioning on the realized history $x_{0:t_0}$. Then for any $ t_0 \le t \le T$,
\begin{equation*}
\|v^{\mathrm{tail}}_t\|
\le
\sum_{k=t_0}^{t-1}
\left(
\prod_{i=k+1}^{t-1} a_i
\right)
\,
\|\eta^{(M)}_{k+1}\|.
\end{equation*}
On the event $\mathcal{G}_{t_0:T}:= \bigcap_{s=t_0}^{T}\left\{\|x_s\|\le R_s\right\}$, we have
\begin{equation*}
 \|\eta_{k+1}^{(M)}\| \le c_M^{T, t_0} = X_{\mathrm{fut}}\frac{C_{\max}}{\alpha_{\min}}M^{-\alpha_{\min}} + X_{\mathrm{past}}
\sum_{j=M+1}^{T} \|\psi(\alpha,j)\|, \qquad \forall k \in \{ t_0, \cdots, T-1\}.
\end{equation*}
Thus for any $ t_0 \le t \le T$, 
\begin{equation*}
\label{eq:bounded_tail_conditional}
\|X_t - X_t^{(M)}\| 
\le
\sum_{k=t_0}^{t-1}
\left(
\prod_{i=k+1}^{t-1} a_i
\right) \left( R(\delta \mid x_{0:t_0})\frac{C_{\max}}{\alpha_{\min}}M^{-\alpha_{\min}} + X_{\mathrm{past}}\sum_{j=M+1}^{T} \|\psi(\alpha,j)\|  \right)
\end{equation*}
holds with probability at least $1-\delta$, where $R{(\delta \mid x_{0:t_0})} = \tilde H_L^{\max}\,\|x_{t_0}\|_2
+
b\,\tilde H_L^{\Sigma}
+
\max_{0\le \ell \le L}\sum_{r=0}^{\ell-1}\tilde{H}_{\ell-1-r}h_r
+
\tilde H_L^{\Sigma}\,\sigma_w
\sqrt{\varepsilon_1\, n + \varepsilon_2\, \log\!\frac{T - t_0}{\delta}}$. 

Then, on the high-probability event \(\mathcal{G}_{t_0:T}\) under which the state trajectory is bounded, the bound in~\eqref{eq:bounded_tail_conditional} holds uniformly over \(t\in\{t_0,\ldots,T\}\). Taking the maximum over the time horizon yields, on \(\mathcal{G}_{t_0:T}\),
\begin{equation*}
\max_{t_0\le t\le T}\|X_t - X_t^{(M)}\|
\le
r_{\mathrm{tail}}\!\bigl(T,M,\delta_1\bigr),
\end{equation*}
where $r_{\mathrm{tail}}\bigl(T,M,\delta_1\bigr)$ denotes the right-hand side of \eqref{eq:bounded_tail_conditional} evaluated at $t=T$. Consequently,
\begin{align*}
\mathbb{P}\Bigl(
\max_{t_0\le t\le T}\|X_t - X_t^{(M)}\|
\le
r_{\mathrm{tail}}\bigl(T,M,\delta_1\bigr)
\Bigr) 
\ge 1-\delta .
\end{align*}
\end{proof}

\subsection{Proof of \texorpdfstring{\Cref{lem:prob_noise_bound}}{lemma3}}
\label{pf:bound_noise_gap_cond}
The stochastic deviation compares the truncated stochastic system~\eqref{eq:stochas_truncated_FODS} with its truncated deterministic counterpart~\eqref{eq:determin_truncated_FODS} for a fixed memory length \(M\). To prove \Cref{lem:prob_noise_bound}, we first introduce the averaged moment generating function (AMGF) and its concentration property.
\begin{definition}
\label{def:AMGF}
Given $\lambda \in \mathbb{R}$, the Averaged Moment Generating Function
$\Phi_{n,\lambda} : \mathbb{R}^n \to \mathbb{R}$ is defined as
\(
\mathbb{E}_{X}\!\left[\Phi_{n,\lambda}(X)\right]
\;:=\;
\mathbb{E}_{X}\,
\mathbb{E}_{\ell \sim \mathrm{Unif}(\mathbb{S}^{n-1})}
\!\left[
\exp\!\big(\lambda \langle \ell, X \rangle\big)
\right].
\)
\end{definition}
\begin{lemma}[\citet{jafarpour2024probabilisticreachabilityanalysisstochastic}]
\label{lem:V4} 
If a random variable $X \in \mathbb{R}^n$ satisfies
\begin{equation*}
\mathbb{E}_{X}\!\left[\Phi_{n,\lambda}(X)\right]
\le
\exp\!\left(\frac{\lambda^2 \sigma^2}{2}\right),
\qquad
\forall\,\lambda \in \mathbb{R},
\end{equation*}
with some $\sigma \in \mathbb{R}$, then for any $\delta>0$, and any $\epsilon \in (0,1)$,
\begin{equation}
\label{eq:AMGF_bound}
\|X\|
\le
\sigma \sqrt{
\varepsilon_1\, n
+
\varepsilon_2\, \log(1/\delta)
}
\end{equation}
holds with probability at least $1-\delta$, where  $\varepsilon_1 = \frac{2\log\!\left(1 + \frac{2}{\varepsilon}\right)}{(1-\varepsilon)^2}$ and $\varepsilon_2 =  \frac{2}{(1-\varepsilon)^2}$.
\end{lemma}

\begin{lemma}
\label{lem:bound_noise_gap_cond}
Consider the stochastic truncated fractional-order dynamical system
\eqref{eq:stochas_truncated_FODS} and the deterministic truncated fractional-order
dynamical system \eqref{eq:determin_truncated_FODS} under
Assumption~\ref{asp:Lipschitz_continuity}. Fix a time $t_0\in\{0,1,\dots,T\}$ and
condition on the history $X_{0:t_0}=x_{0:t_0}$. Let $X_t^{(M)}$ be a trajectory of
\eqref{eq:stochas_truncated_FODS} and $x_t^{(M)}$ be an associated trajectory of
\eqref{eq:determin_truncated_FODS} driven by the same input sequence
$\{u_t\}_{t=t_0}^{T-1}$, and assume they share the same truncated augmented initial
condition at time $t_0$. Then for any $t\in\{t_0+1,\dots,T\}$, $\delta\in(0,1)$, and $\varepsilon\in(0,1)$, the following holds with probability at least
$1-\delta$ given $X_{0:t_0}=x_{0:t_0}$,
\begin{equation*}
\|X_t^{(M)} - x_t^{(M)}\|
\;\le\;
\sqrt{\Psi_{t_0\to t}\!\left(\varepsilon_1 d + \varepsilon_2 \log(1/\delta)\right)},
\end{equation*}
where
\(
\Psi_{t_0\to t}
:=
\sigma_w^2
\sum_{k=t_0}^{t-1}
\exp\!\left(
2\sum_{i=k+1}^{t-1} c_i
\right).
\)
\end{lemma}
\begin{proof}
We have
\begin{equation*}
S_{t+1}^{(M)} = F_M(S_t^{(M)},u_t) + G_M W_t,
\qquad
s_{t+1}^{(M)} = F_M(s_t^{(M)},u_t),
\end{equation*}
so the deviation
\[
v_t := S_t^{(M)} - s_t^{(M)}
\]
satisfies
\begin{equation*}
v_{t+1}
=
\underbrace{F_M(S_t^{(M)},u_t) - F_M(s_t^{(M)},u_t)}_{:=\,\beta_t}
+ G_M W_t.
\end{equation*}
Here the augmented dimension is $d := Mn$.
Define
\begin{equation}
\label{eq:define_Phi}
\Phi_{d,\lambda}(x)
:= \mathbb{E}_{\ell \sim \mathbb{S}^{d-1}}
\bigl[\exp(\lambda\langle \ell, x\rangle)\bigr].
\end{equation}
Define 
\begin{equation*}
h_t(\lambda) := \mathbb{E}\!\left[\Phi_{d,\lambda}(v_t)\right].
\end{equation*}
Our goal becomes to prove an inequality of the form
\begin{equation}
\label{eq:goal_thm_AMGF}
h_t(\lambda)
\le
\exp\!\left(\frac{\lambda^2 \Sigma_t^2}{2}\right),
\qquad
\forall\,\lambda \in \mathbb{R}.
\end{equation}
Condition on the sigma-field $\mathcal{F}_t$ generated by $\{W_0,\ldots,W_{t-1}\}$. Then $\beta_t$ is $\mathcal{F}_t$-measurable and $W_t$ is independent. From \eqref{eq:define_Phi} we have
\begin{equation*}
\Phi_{d,\lambda}(v_{t+1})
=
\mathbb{E}_{\ell}
\bigl[
\exp\bigl(\lambda\langle \ell,\beta_t + G_M W_t\rangle\bigr)
\bigr].
\end{equation*}
Take conditional expectation over $W_t$
\begin{equation*}
\mathbb{E}_{w_t}\!\left[\Phi_{d,\lambda}(v_{t+1}) \mid \mathcal{F}_t\right]
=
\mathbb{E}_{\ell}
\Bigl[
\exp\bigl(\lambda\langle \ell,\beta_t\rangle\bigr)
\,
\underbrace{\mathbb{E}_{w_t}
[\exp\bigl(\lambda\langle \ell,G_M W_t\rangle\bigr)]}_{\text{Gaussian MGF}}
\Bigr].
\end{equation*}
Since $W_t \sim \mathcal{N}(0,\Sigma_w)$,
\begin{equation*}
\mathbb{E}_{W_t}
[\exp\bigl(\lambda\langle \ell,G_M W_t\rangle\bigr)]
=
\exp\!\left(
\frac{\lambda^2}{2}\,\ell^\top G_M \Sigma_w G_M^\top \ell
\right)
\le
\exp\!\left(\frac{\lambda^2}{2}\sigma^2\right),
\end{equation*}
where
\[
\sigma^2 := \lambda_{\max}\!\left(G_M \Sigma_w G_M^\top\right).
\]
By the definition of \(G_M\)
\[
\sigma^2 = \lambda_{\max}(\Sigma_w).
\]
Therefore,
\begin{equation}
\label{eq:exp_Phi}
\mathbb{E}\!\left[\Phi_{d,\lambda}(v_{t+1}) \mid \mathcal{F}_t\right]
\le
\exp\!\left(\frac{\lambda^2\sigma^2}{2}\right)
\Phi_{d,\lambda}(\beta_t).
\end{equation}
By Lemma~\ref{lem:Lipschitz_FM}, we have
\begin{equation*}
\|\beta_t\| \le e^{c_t}\,\|v_t\|.
\end{equation*}
Then we have
\begin{equation}
\label{eq:Phi_beta}
\Phi_{d,\lambda}(\beta_t)
\le
\Phi_{d,\lambda}(e^{c_t} v_t)
=
\Phi_{d,\lambda e^{c_t}}(v_t).
\end{equation}
Substitute \eqref{eq:Phi_beta} into \eqref{eq:exp_Phi}, then take total expectation over \(\mathcal{F}_t\)
\begin{equation*}
h_{t+1}(\lambda)
\le
\exp\!\left(\frac{\lambda^2 \sigma^2}{2}\right)
\, h_t(\lambda e^{c_t}).
\end{equation*}
We want to use this recursion to prove \eqref{eq:goal_thm_AMGF} with an explicit \(\Sigma_t^2\).
Let
\(
a_t := e^{c_t}.
\)
Then we have
\begin{equation*}
\label{eq:h_ineq}
h_{t+1}(\lambda)
\le
\exp\!\left(\frac{\lambda^2\sigma^2}{2}\right)
\, h_t(\lambda a_t).
\end{equation*}
Since $v_0 = 0$, then
\begin{equation*}
h_0(\lambda) = \Phi_{d,\lambda}(0) = 1.
\end{equation*}
\textbf{For $t = 0$:}
\begin{equation*}
h_1(\lambda)
\le
\exp\!\left(\frac{\lambda^2\sigma^2}{2}\right)
h_0(\lambda a_0)
=
\exp\!\left(\frac{\lambda^2\sigma^2}{2}\right).
\end{equation*}
\textbf{For $t = 1$:}
\begin{align*}
h_2(\lambda)
&\le
\exp\!\left(\frac{\lambda^2\sigma^2}{2}\right)
h_1(\lambda a_1) \\
&\le
\exp\!\left(\frac{\lambda^2\sigma^2}{2}\right)
\exp\!\left(\frac{(\lambda a_1)^2\sigma^2}{2}\right)
h_0(\lambda a_1 a_0) \\
&=
\exp\!\left(\frac{\lambda^2\sigma^2}{2}\bigl(1 + a_1^2\bigr)\right).
\end{align*}
\textbf{For $t = 2$:}
\begin{align*}
h_3(\lambda)
&\le
\exp\!\left(\frac{\lambda^2\sigma^2}{2}\right)
h_2(\lambda a_2) \\
&\le
\exp\!\left(\frac{\lambda^2\sigma^2}{2}\right)
\exp\!\left(\frac{(\lambda a_2)^2\sigma^2}{2}
\bigl(1 + a_1^2\bigr)\right) \\
&=
\exp\!\left(\frac{\lambda^2\sigma^2}{2}
\bigl(1 + a_2^2 + a_2^2 a_1^2\bigr)\right).
\end{align*}
By time $t$, the exponent contains a sum of squares of products
\begin{equation*}
1,\;
a_{t-1}^2,\;
(a_{t-1}a_{t-2})^2,\;
\ldots,\;
(a_{t-1}a_{t-2}\cdots a_0)^2.
\end{equation*}
We claim
\begin{equation}
\label{eq:induct_hyp_noise_gap}
h_t(\lambda)
\le
\exp\!\left(
\frac{\lambda^2\sigma^2}{2}
\sum_{k=0}^{t-1}
\left(
\prod_{i=k+1}^{t-1} a_i
\right)^2
\right)
\,
h_0\!\left(
\lambda \prod_{i=0}^{t-1} a_i
\right).
\end{equation}
Here we assume an empty product equals $1$: when $k=t-1$, $\prod_{i=t}^{t-1} a_i = 1$. \\
\textbf{Base case $t=1$:}
\begin{equation*}
h_1(\lambda)
\le
\exp\!\left(\frac{\lambda^2\sigma^2}{2}\right)
h_0(\lambda a_0),
\end{equation*}
which matches \eqref{eq:induct_hyp_noise_gap} since the sum has only the $k=0$ term and
$\prod_{i=1}^{0} a_i = 1$. \\
\textbf{Inductive step:}
assume \eqref{eq:induct_hyp_noise_gap} holds for $t$. Then for $t+1$,
\begin{equation*}
h_{t+1}(\lambda)
\le
\exp\!\left(\frac{\lambda^2\sigma^2}{2}\right)
h_t(\lambda a_t)
\end{equation*}
by \eqref{eq:h_ineq}. Apply the induction hypothesis \eqref{eq:induct_hyp_noise_gap} to $h_t(\lambda a_t)$
(replace $\lambda$ by $\lambda a_t$):
\begin{equation*}
h_t(\lambda a_t)
\le
\exp\!\left(
\frac{(\lambda a_t)^2\sigma^2}{2}
\sum_{k=0}^{t-1}
\left(
\prod_{i=k+1}^{t-1} a_i
\right)^2
\right)
h_0\!\left(
\lambda a_t \prod_{i=0}^{t-1} a_i
\right).
\end{equation*}
Multiply by the front factor $\exp(\lambda^2\sigma^2/2)$:
\begin{align*}
h_{t+1}(\lambda)
&\le
\exp\!\left(\frac{\lambda^2\sigma^2}{2}\right)
\exp\!\left(
\frac{\lambda^2\sigma^2}{2}
a_t^2
\sum_{k=0}^{t-1}
\left(
\prod_{i=k+1}^{t-1} a_i
\right)^2
\right)
h_0\!\left(
\lambda \prod_{i=0}^{t} a_i
\right) \\
&=
\exp\!\left(
\frac{\lambda^2\sigma^2}{2}
\sum_{k=0}^{t}
\left(
\prod_{i=k+1}^{t} a_i
\right)^2
\right)
h_0\!\left(
\lambda \prod_{i=0}^{t} a_i
\right),
\end{align*}
which is exactly \eqref{eq:induct_hyp_noise_gap} with $t$ replaced by $t+1$. \\
If $S_0 = s_0$, then $v_0 = 0 \Rightarrow h_0(\cdot)=1$.
So \eqref{eq:induct_hyp_noise_gap} simplifies to
\begin{equation*}
h_t(\lambda)
\le
\exp\!\left(
\frac{\lambda^2\sigma^2}{2}
\sum_{k=0}^{t-1}
\left(
\prod_{i=k+1}^{t-1} a_i
\right)^2
\right).
\end{equation*}
Now define
\begin{equation*}
\Sigma_t^2
:=
\sigma^2
\sum_{k=0}^{t-1}
\left(
\prod_{i=k+1}^{t-1} a_i
\right)^2.
\end{equation*}
Then we have
\begin{equation*}
h_t(\lambda)
\le
\exp\!\left(
\frac{\lambda^2 \Sigma_t^2}{2}
\right).
\end{equation*} 
By $a_i = e^{c_i}$,
\begin{equation*}
\prod_{i=k+1}^{t-1} a_i
=
\exp\!\left(\sum_{i=k+1}^{t-1} c_i\right).
\end{equation*}
Thus
\begin{equation*}
\Sigma_t^2
=
\sigma^2
\sum_{k=0}^{t-1}
\exp\!\left(
2\sum_{i=k+1}^{t-1} c_i
\right).
\end{equation*}
Then using $\|X_t - X_t^{(M)}\| \le \|S_t - S_t^{(M)}\|$ and Lemma~\ref{lem:V4}, we have for any $t>0$, $\delta \in (0,1)$, and $\varepsilon \in (0,1)$,
\begin{equation*}
\|X_t^{(M)} - x_t^{(M)}\|
\le
\sqrt{\Psi_t\!\left(\varepsilon_1 d + \varepsilon_2 \log(1/\delta)\right)},
\end{equation*}
holds with probability at least $1-\delta$, where $\Psi_t = \sigma^2
\sum_{k=0}^{t-1}
\exp\!\left(
2\sum_{i=k+1}^{t-1} c_i
\right)$.  \\
Now let us generalize the result by fixing time $t_0$ and conditioning on the realized history $x_{0:t_0}$. We have
\begin{equation*}
S_{t+1}^{(M)} = F_M(S_t^{(M)},u_t) + G_M W_t,
\qquad
s_{t+1}^{(M)} = F_M(s_t^{(M)},u_t),
\qquad t\ge t_0,
\end{equation*}
and define $v_t:=S_t^{(M)}-s_t^{(M)}$. Assume the two truncated systems share the
same augmented initial condition at time $t_0$, so $v_{t_0}=0$. Replace the filtration
$\mathcal{F}_t=\sigma(W_0,\dots,W_{t-1})$ by the shifted filtration
\[
\mathcal{F}^{(t_0)}_t := \sigma(W_{t_0},W_{t_0+1},\dots,W_{t-1}),\qquad t\ge t_0,
\]
so that $\beta_t:=F_M(S_t^{(M)},u_t)-F_M(s_t^{(M)},u_t)$ is
$\mathcal{F}^{(t_0)}_t$-measurable and $W_t$ is independent. All subsequent steps
remain identical, except that the induction is initialized at $t=t_0$ rather
than $t=0$. Thus for any $t\in\{t_0 + 1,\dots,T\}$, $\delta\in(0,1)$, and
$\varepsilon\in(0,1)$, the following holds with conditional probability at least
$1-\delta$ given $X_{0:t_0}=x_{0:t_0}$:
\[
\|X_t^{(M)}-x_t^{(M)}\|
\le
\sqrt{\Psi_{t_0\to t}\!\left(\varepsilon_1 d+\varepsilon_2\log(1/\delta)\right)},
\]
where 
\(
\Psi_{t_0\to t}
=
\sigma^2\sum_{k=t_0}^{t-1}
\exp\!\left(2\sum_{i=k+1}^{t-1}c_i\right), \)
\end{proof}
We have established a high-probability bound for the stochastic deviation at a fixed time \(t\).
To obtain a bound that is uniform over the horizon \(T\), we introduce the auxiliary process
\(
Z_t^{(t_0)}
:=
\exp\!\left(
-\frac{1}{2}
\sum_{k=t_0}^{t-1}
\lambda_{k+1}^2 \sigma_w^2
\right)
\,
\Phi_{d,\lambda_t}(v_t),
\)
where $t\ge t_0$ and the parameters evolve according to \(\lambda_{t+1} = \lambda_t/a_t\) with
\(a_t := e^{c_t}\).

\begin{lemma}
\label{lem:nonnegative_supermartingale_con}
The process \(\{Z_t^{(t_0)}\}_{t\ge t_0}\) is a nonnegative supermartingale (with respect to the filtration generated by \(\{W_{t_0},\ldots,W_{t-1}\}\)).
\end{lemma}
\begin{proof}
Let
\begin{equation*}
\Psi_t^{(\lambda)}
:=
\sum_{k=0}^{t-1}
\lambda_{k+1}^2 \sigma_k^2,
\qquad
\Psi_0^{(\lambda)} = 0.
\end{equation*}
Then
\begin{equation*}
\label{eq:Phi_lambda}
\Psi_{t+1}^{(\lambda)}
=
\Psi_t^{(\lambda)}
+
\lambda_{t+1}^2 \sigma_t^2.
\end{equation*}
Nonnegativity: $\exp(\cdot)\ge 0$ and $\Phi_{d,\lambda_t}(\cdot)\ge 0$, so $Z_t \ge 0$. Also note $v_0 = 0 \Rightarrow \Phi_{d,\lambda_0}(v_0)=1 \Rightarrow Z_0 = 1$.
\begin{align*}
\mathbb{E}[Z_{t+1}\mid\mathcal{F}_t]
&=
\mathbb{E}\!\left[
\exp\!\left(
-\frac{1}{2}\Psi_{t+1}^{(\lambda)}
\right)
\Phi_{d,\lambda_{t+1}}(v_{t+1})
\;\middle|\;
\mathcal{F}_t
\right] \\
&=
\exp\!\left(
-\frac{1}{2}\Psi_{t+1}^{(\lambda)}
\right)
\mathbb{E}\!\left[
\Phi_{d,\lambda_{t+1}}(v_{t+1})
\mid
\mathcal{F}_t
\right] \\
&\le
\exp\!\left(
-\frac{1}{2}\Psi_{t+1}^{(\lambda)}
\right)
\exp\!\left(
\frac{\lambda_{t+1}^2}{2}\sigma_t^2
\right)
\Phi_{d,\lambda_t}(v_t)
\qquad \text{(by $\lambda_{t+1} = \frac{\lambda_t}{a_t}$)} \\
&=
\exp\!\left(
-\frac{1}{2}
\bigl(\Psi_t^{(\lambda)} + \lambda_{t+1}^2\sigma_t^2\bigr)
\right)
\exp\!\left(
\frac{\lambda_{t+1}^2}{2}\sigma_t^2
\right)
\Phi_{d,\lambda_t}(v_t)
\qquad \text{(by \eqref{eq:Phi_lambda}) }\\
&=
\exp\!\left(
-\frac{1}{2}\Psi_t^{(\lambda)}
\right)
\Phi_{d,\lambda_t}(v_t)
= Z_t.
\end{align*}
So
\begin{equation*}
\mathbb{E}[Z_{t+1}\mid\mathcal{F}_t] \le Z_t,
\end{equation*}
$Z_t$ is a supermartingale. \\
Fix $t_0$ and define the shifted filtration
\(
\mathcal{F}_t^{(t_0)} := \sigma(W_{t_0},W_{t_0+1},\ldots,W_{t-1}), \) where $t\ge t_0$ .
Let
\begin{equation*}
\Psi_{t}^{(\lambda,t_0)}
:=
\sum_{k=t_0}^{t-1}
\lambda_{k+1}^2 \sigma_k^2,
\qquad
\Psi_{t_0}^{(\lambda,t_0)} = 0 .
\end{equation*}
Then for all $t\ge t_0$,
\begin{equation}
\label{eq:Phi_lambda_shifted}
\Psi_{t+1}^{(\lambda,t_0)}
=
\Psi_{t}^{(\lambda,t_0)}
+
\lambda_{t+1}^2 \sigma_t^2.
\end{equation}

\textbf{Nonnegativity.}
Since $\exp(\cdot)\ge 0$ and $\Phi_{d,\lambda_t}(\cdot)\ge 0$, we have
$Z_t^{(t_0)}\ge 0$ for all $t\ge t_0$.
Moreover, if the truncated stochastic and deterministic systems share the same
augmented initial condition at time $t_0$, then $v_{t_0}=0$, hence
$\Phi_{d,\lambda_{t_0}}(v_{t_0})=1$ and therefore $Z_{t_0}^{(t_0)}=1$.

Now for any $t\ge t_0$,
\begin{align*}
\mathbb{E}\!\left[Z_{t+1}^{(t_0)}\mid\mathcal{F}_t^{(t_0)}\right]
&=
\mathbb{E}\!\left[
\exp\!\left(
-\frac{1}{2}\Psi_{t+1}^{(\lambda,t_0)}
\right)
\Phi_{d,\lambda_{t+1}}(v_{t+1})
\;\middle|\;
\mathcal{F}_t^{(t_0)}
\right] \\
&=
\exp\!\left(
-\frac{1}{2}\Psi_{t+1}^{(\lambda,t_0)}
\right)
\mathbb{E}\!\left[
\Phi_{d,\lambda_{t+1}}(v_{t+1})
\mid
\mathcal{F}_t^{(t_0)}
\right] \\
&\le
\exp\!\left(
-\frac{1}{2}\Psi_{t+1}^{(\lambda,t_0)}
\right)
\exp\!\left(
\frac{\lambda_{t+1}^2}{2}\sigma_t^2
\right)
\Phi_{d,\lambda_t}(v_t)
\qquad \text{(by $\lambda_{t+1}=\lambda_t/a_t$)} \\
&=
\exp\!\left(
-\frac{1}{2}\bigl(\Psi_{t}^{(\lambda,t_0)}+\lambda_{t+1}^2\sigma_t^2\bigr)
\right)
\exp\!\left(
\frac{\lambda_{t+1}^2}{2}\sigma_t^2
\right)
\Phi_{d,\lambda_t}(v_t)
\qquad \text{(by \eqref{eq:Phi_lambda_shifted})} \\
&=
\exp\!\left(
-\frac{1}{2}\Psi_{t}^{(\lambda,t_0)}
\right)\Phi_{d,\lambda_t}(v_t)
= Z_t^{(t_0)}.
\end{align*}
Therefore,
\[
\mathbb{E}\!\left[Z_{t+1}^{(t_0)}\mid\mathcal{F}_t^{(t_0)}\right]\le Z_t^{(t_0)},
\qquad t\ge t_0,
\]
so $\{Z_t^{(t_0)}\}_{t\ge t_0}$ is a supermartingale. Since it is also nonnegative,
it is a nonnegative supermartingale.
\end{proof}

Consequently, for any $\delta\in(0,1)$, Doob's maximal inequality for nonnegative
supermartingales yields
\begin{equation}
\label{eq:doob_conditional}
\mathbb{P}\!\left(
\max_{t_0 \le t \le T} Z_t^{(t_0)} \ge \frac{1}{\delta}
\middle|
X_{0:t_0}=x_{0:t_0}
\right)
\le
\delta.
\end{equation}
Combining \eqref{eq:doob_conditional} with the AMGF bound~\eqref{eq:AMGF_bound} yields the following uniform bound over the horizon $[t_0,T]$. With conditional probability at least $1-\delta$,
\begin{align*}
\max_{t_0 \le t \le T} \|X_t^{(M)} - x_t^{(M)}\| 
\le
\underbrace{\frac{1}{1-\varepsilon}
\max_{t_0 \le t \le T}
\left(
\frac{\Psi_{t_0\to t}}{2}\, a_t \lambda_T
+
\frac{C(\delta)}{a_t \lambda_T}
\right)}_{r_{\mathrm{noise}}(T,\delta)},
\end{align*}
where
$C(\delta) := d \log\!\left(1+\frac{2}{\varepsilon}\right) + \log\!\left(\frac{1}{\delta}\right).$
To tighten the bound, we choose $\lambda_T$ by solving
\(
\lambda_T^\star
\in
\arg\min_{\lambda_T>0}
\;
\max_{t_0 \le t \le T}
\left(
\frac{\Psi_{t_0\to t}}{2}\, a_t \lambda_T
+
\frac{C(\delta)}{a_t \lambda_T}
\right).
\)
We next state the explicit stochastic deviation bound and then provide its proof.
\begin{lemma}[Explicit probabilistic stochastic deviation bound]
\label{lem:explicit_prob_noise_bound}
Consider the stochastic truncated FoD system
\eqref{eq:stochas_truncated_FODS} and its deterministic counterpart
\eqref{eq:determin_truncated_FODS} under
Assumption~\ref{asp:Lipschitz_continuity}.
Fix $t_0\in\{0,\ldots,T\}$ and condition on
$X_{0:t_0}=x_{0:t_0}$.
Let $\{X_t^{(M)}\}_{t=t_0}^{T}$ and
$\{x_t^{(M)}\}_{t=t_0}^{T}$ be driven by the same future input
sequence and initialized with the same augmented state at time $t_0$.
Fix $\varepsilon\in(0,1)$. Then, for any $\delta_2\in(0,1)$,
with conditional probability at least $1-\delta_2$,
\begin{equation*}
\max_{t_0\le t\le T}
\|X_t^{(M)}-x_t^{(M)}\|
\le
r_{\mathrm{noise}}(T,\delta_2),
\end{equation*}
where
\begin{equation*}
r_{\mathrm{noise}}(T,\delta_2)
:=
\frac{1}{1-\varepsilon}
\inf_{\lambda_T>0}
\max_{t_0\le t\le T}
\left[
\frac{\Psi_{t_0\to t}}{2}
A_t\lambda_T
+
\frac{C(\delta_2)}{A_t\lambda_T}
\right],
\end{equation*}
with 
\(
\Psi_{t_0\to t}
:=
\sigma_w^2
\sum_{k=t_0}^{t-1}
\exp\!\left(
2\sum_{i=k+1}^{t-1}c_i
\right),
A_t
:=
\prod_{i=t}^{T-1}e^{c_i}
=
\exp\!\left(
\sum_{i=t}^{T-1}c_i
\right),
\) and 
\(
C(\delta_2)
:=
Mn\log\!\left(1+\frac{2}{\varepsilon}\right)
+
\log\!\left(\frac{1}{\delta_2}\right).
\)
Here $c_i$ is the propagation coefficient from \Cref{lem:Lipschitz_FM}.
\end{lemma}

\begin{proof}
If we pick a terminal time $t$ and set $\lambda_t = \lambda$, then for $k < t$
\begin{equation*}
\lambda_{k+1}
=
\lambda
\prod_{i=k+1}^{t-1} a_i .
\end{equation*}
Substituting it into $\Psi_t^{(\lambda)}$ gives
\begin{equation*}
\Psi_t^{(\lambda)}
=
\lambda^2
\sum_{k=0}^{t-1}
\sigma_k^2
\left(
\prod_{i=k+1}^{t-1} a_i
\right)^2
=
\lambda^2 \Psi_t,
\end{equation*}
where $\Psi_t$ is exactly in \Cref{lem:bound_noise_gap_cond} with $t_0 = 0$. \\
For any $\delta \in (0,1)$, Doob's maximal inequality for nonnegative
supermartingales gives
\begin{equation*}
\mathbb{P}\!\left(
\max_{0 \le t \le T} Z_t \ge \frac{1}{\delta}
\right)
\le
\delta \, \mathbb{E}[Z_0]
=
\delta.
\end{equation*}
Equivalently, define the good event
\begin{equation*}
\Omega
:=
\left\{
\max_{t \le T} Z_t \le \frac{1}{\delta}
\right\},
\end{equation*}
then
\begin{equation*}
\mathbb{P}(\Omega) \ge 1 - \delta.
\end{equation*}
On $\Omega$, for every $0 \le t \le T$,
\begin{equation*}
Z_t \le \frac{1}{\delta}
\quad \Longrightarrow \quad
\Phi_{d,\lambda_t}(v_t)
\le
\frac{1}{\delta}
\exp\!\left(
\frac{1}{2}\Psi_t^{(\lambda)}
\right).
\end{equation*}
Then on $\Omega$, for every $0 \le t \le T$,
\begin{equation}
\label{eq:Phi_v}
\Phi_{d,\lambda_t}(v_t)
\le
\frac{1}{\delta}
\exp\!\left(
\frac{\lambda_t^2}{2}\Psi_t
\right).
\end{equation}
For a given $\lambda_T$, on the Doob good event we have
\begin{equation}
\label{eq:doob_good}
\|v_t\|
\le
\frac{1}{1-\varepsilon}
\left(
\frac{\Psi_t}{2}\lambda_t + \frac{C(\delta)}{\lambda_t}
\right),
\qquad
C(\delta) := d\log\!\left(1+\frac{2}{\varepsilon}\right) + \log(1/\delta).
\end{equation}
We now prove \eqref{eq:doob_good}. Set $u := x/\|x\| \in \mathbb{S}^{d-1}$. Consider the Euclidean cap
\begin{equation*}
\mathcal{C}_{\varepsilon}(u)
:= \bigl\{\ell \in \mathbb{S}^{d-1} : \|\ell-u\| \le \varepsilon \bigr\}.
\end{equation*}
For any $\ell \in \mathcal{C}_{\varepsilon}(u)$,
\begin{equation*}
\langle \ell, u\rangle
= 1 - \frac{\|\ell-u\|^{2}}{2}
\ge 1 - \frac{\varepsilon^{2}}{2}
\ge 1-\varepsilon
\qquad
\bigl(\text{since }\varepsilon\in(0,1)\Rightarrow \varepsilon^{2}/2 \le \varepsilon\bigr).
\end{equation*}
Therefore
\begin{equation*}
\langle \ell, x\rangle
= \|x\|\,\langle \ell, u\rangle
\ge (1-\varepsilon)\,\|x\|.
\end{equation*}
So on the cap,
\begin{equation*}
\exp\!\bigl(\lambda\langle \ell, x\rangle\bigr)
\ge
\exp\!\bigl(\lambda(1-\varepsilon)\|x\|\bigr).
\end{equation*}
By definition of $\Phi$,
\begin{equation*}
\Phi_{d,\lambda}(x)
= \mathbb{E}_{\ell}\!\left[\exp\!\bigl(\lambda\langle \ell, x\rangle\bigr)\right]
\ge
\mathbb{E}_{\ell}\!\left[\exp\!\bigl(\lambda\langle \ell, x\rangle\bigr)\,\mathbf{1}_{\{\ell\in \mathcal{C}_{\varepsilon}(u)\}}\right]
\ge
\mathbb{P}\!\left(\ell\in \mathcal{C}_{\varepsilon}(u)\right)\,
\exp\!\bigl(\lambda(1-\varepsilon)\|x\|\bigr).
\end{equation*}
Let
\begin{equation*}
p_{\varepsilon} := \mathbb{P}\!\left(\ell\in \mathcal{C}_{\varepsilon}(u)\right).
\end{equation*}
So we have the deterministic lower bound
\begin{equation*}
\Phi_{d,\lambda}(x)
\ge
p_{\varepsilon}\,\exp\!\bigl(\lambda(1-\varepsilon)\|x\|\bigr).
\end{equation*}
Using the fact that $\mathbb{S}^{d-1}$ admits an $\varepsilon$-net in Euclidean distance of size at most
\begin{equation*}
N_{\varepsilon} \le (1+2/\varepsilon)^d,
\end{equation*}
we have that $\mathbb{S}^{d-1}$ can be covered by $N_{\varepsilon}$ Euclidean caps of radius $\varepsilon$. All such caps have the same measure $p_{\varepsilon}$. Since the union of the $N_{\varepsilon}$ caps covers the whole sphere,
\begin{equation*}
1=\mathbb{P}(\ell\in \mathbb{S}^{d-1})
\le
\sum_{i=1}^{N_{\varepsilon}} \mathbb{P}\!\left(\ell\in \mathcal{C}_{\varepsilon}(u_i)\right)
=
N_{\varepsilon} p_{\varepsilon}.
\end{equation*}
Hence
\begin{equation*}
p_{\varepsilon} \ge \frac{1}{N_{\varepsilon}} \ge (1+2/\varepsilon)^{-d}.
\end{equation*}
We have
\begin{equation*}
\Phi_{d,\lambda}(x)
\ge
(1+2/\varepsilon)^{-d}\,\exp\!\bigl(\lambda(1-\varepsilon)\|x\|\bigr).
\end{equation*}
Combining \eqref{eq:Phi_v}, we have
\begin{equation*}
\frac{1}{\delta}
\exp\!\left(
\frac{\lambda_t^2}{2}\Psi_t
\right)
\ge
(1+2/\varepsilon)^{-d}\,\exp\!\bigl(\lambda_t(1-\varepsilon)\|v_t\|\bigr).
\end{equation*}
Taking logs
\begin{equation*}
(1-\varepsilon)\,\|v_t\|
\le
\frac{\lambda_t}{2}\,\Psi_t
+
\frac{d\log(1+2/\varepsilon)+\log(1/\delta)}{\lambda_t}.    
\end{equation*}
So
\begin{equation*}
\|v_t\|
\le
\frac{1}{1-\varepsilon}
\left(
\frac{\Psi_t}{2}\lambda_t + \frac{C(\delta)}{\lambda_t}
\right),
\qquad
C(\delta) := d\log\!\left(1+\frac{2}{\varepsilon}\right) + \log(1/\delta).
\end{equation*}
Substitute \(\lambda_t = A_t \lambda_T\), where \(A_t = \prod_{i=t}^{T-1}a_i\),
\begin{equation*}
\|v_t\|
\le
\frac{1}{1-\varepsilon}
\left(
\frac{\Psi_t}{2}\, A_t \lambda_T
+
\frac{C(\delta)}{A_t \lambda_T}
\right).
\end{equation*}
Then the max-over-time bound is
\begin{equation*}
\max_{t \le T} \|v_t\|
\le
\frac{1}{1-\varepsilon}
\max_{t \le T}
\left(
\frac{\Psi_t}{2}\, A_t \lambda_T
+
\frac{C(\delta)}{A_t \lambda_T}
\right).
\end{equation*}
So if we want the best bound, we choose 
\begin{equation*}
\lambda_T^\star
\in
\arg\min_{\lambda_T > 0}
\;
\max_{t \le T}
\left(
\frac{\Psi_t}{2}\, A_t \lambda_T
+
\frac{C(\delta)}{A_t \lambda_T}
\right).
\end{equation*}
Now let us generalize the result by fixing time $t_0$ and conditioning on the realized history $x_{0:t_0}$. The proof is identical to the $t_0=0$ case after a change of time origin. In
particular, we (i) replace the filtration
\(
\mathcal{F}_t=\sigma(W_0,\ldots,W_{t-1})
\) by \(
\mathcal{F}^{(t_0)}_t=\sigma(W_{t_0},\ldots,W_{t-1}),\) where $t\ge t_0$,
(ii) replace the auxiliary process by the shifted version $\{Z_t^{(t_0)}\}_{t\ge t_0}$,
and (iii) shift all time-indexed sums/maxima from $[0,T]$ to $[t_0,T]$. \\
Applying Doob's maximal inequality to the nonnegative supermartingale
$\{Z_t^{(t_0)}\}$ over the horizon $[t_0,T]$ and combining with the same geometric
cap argument as in the $t_0=0$ proof yields that, with probability at
least $1-\delta$ given $X_{0:t_0}=x_{0:t_0}$,
\begin{equation*}
\max_{t_0\le t\le T}\|v_t\|
\le
\frac{1}{1-\varepsilon}
\max_{t_0\le t\le T}
\left(
\frac{\Psi_{t_0\to t}}{2}\,A_t\lambda_T
+
\frac{C(\delta)}{A_t\lambda_T}
\right).
\end{equation*}
Finally, an optimal choice of $\lambda_T$ is
\begin{equation*}
\lambda_T^\star\in\arg\min_{\lambda_T>0}\;
\max_{t_0\le t\le T}
\left(
\frac{\Psi_{t_0\to t}}{2}\,A_t\lambda_T
+
\frac{C(\delta)}{A_t\lambda_T}
\right).
\end{equation*}
\end{proof}

\section{Experiment Details}
\label[appendix]{app:simulation}

For the experiments in~\Cref{sec:exp}, we simulate both fractional-order systems using the full state history. All controllers use the same finite memory window.
Within each system, all methods share the same initial state, nominal input, and disturbance realizations. Our filter and MCLS also share the same reference policy.
At each time \(t\), we estimate the safety probability as the fraction of trajectories that remain in \(\mathcal{C}\) at every step from \(0\) through \(t\), and report \(95\%\) confidence intervals.

\textbf{Linear fractional-order dynamics.}
The linear system evolves according to
\begin{equation}
\label{eq:linear_fods}
X_{t+1} = AX_t + BU_t
- \sum_{j=1}^{t+1} \psi(\alpha,j)X_{t+1-j} + W_t,
\end{equation}
where \(U_t\) is a scalar control input in the finite set \(\mathcal{U}\) and \(W_t\) is i.i.d. Gaussian noise.

\textbf{Nonlinear fractional-order dynamics.}
The nonlinear system evolves according to
\begin{equation}
\label{eq:nonlinear_fods}
X_{t+1} = AX_t + c\tanh(X_t) + BU_t
- \sum_{j=1}^{t+1} \psi(\alpha,j)X_{t+1-j} + W_t,
\end{equation}
where \(\tanh\) acts componentwise and the disturbances \(W_t\) are independent draws from a Gaussian mixture.

\begin{figure}[htbp]
 \centering
 \includegraphics[width=\textwidth]{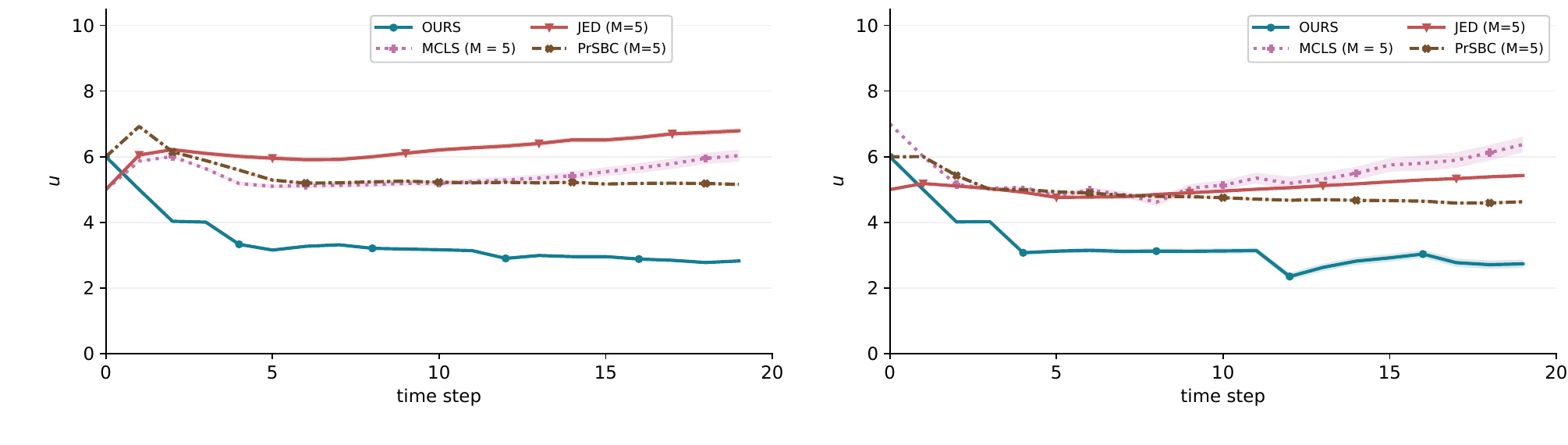}
\caption{Control inputs for linear (left) and nonlinear (right) fractional-order systems. Curves show the control inputs averaged over all $500$ trajectories at each time step with a horizon of $T=20$. Shaded regions indicate $95\%$ confidence intervals.}
 \label{fig:fods_u_result}
\end{figure}

\textbf{Control inputs.}
\Cref{fig:fods_u_result} illustrates how the proposed filter balances safety and control intervention over the horizon. In both systems, our filter progressively reduces the mean control input during the initial stages and maintains a relatively stable input thereafter. In comparison, the mean input under MCLS gradually increases toward the nominal input in the latter half of the horizon, while JED and PrSBC consistently apply larger inputs than our filter after the initial step. Our filter explicitly accounts for the contribution of discarded history to future safety when determining admissible control inputs. Although this leads to greater intervention, our filter achieves the highest empirical trajectory safety probability in both systems, as shown in~\Cref{fig:fods_result_alpha_0_5}.

\textbf{One-step implementation of \Cref{lem:prob_truncation_bound,lem:prob_noise_bound}.} \Cref{thm:joint_bound} combines the truncation error and stochastic deviation bounds for a restart over a general horizon. In experiments, we use the one-step special case, restarting at each decision time $t$ over $[t,t+1]$. At each restart, we initialize both truncated models with the last $M$ observed states. All three updates use the same candidate action, and the true and truncated stochastic systems share the same disturbance $W_t$. Over one step, the two deviations therefore take the exact forms
\[
X_{t+1}-X_{t+1}^{(M)}
=-\sum_{j=M+1}^{t+1}\psi(\alpha,j)X_{t+1-j},
\qquad
X_{t+1}^{(M)}-x_{t+1}^{(M)}=W_t.
\]
\textit{Truncation error.} When $C_t=1$, every discarded state lies in \([-3,3]^5\). The one-step truncation error therefore satisfies the deterministic bound
\[
\bigl\|X_{t+1}-X_{t+1}^{(M)}\bigr\|_\infty
\le r_{\rm tail}(t)
=3\sum_{j=6}^{t+1}|\psi(\alpha,j)|
\]
for every compatible history.

\textit{Stochastic deviation.} Tables~\ref{tab:tail_deviation_bounds} and~\ref{tab:noise_deviation_bounds} report the truncation error and stochastic deviation bounds for the linear system. The one-step stochastic deviation is the additive Gaussian disturbance itself. Since $W_t$ is independent of the history and the candidate action, the exact conditional radius at coverage \(1-\delta_2\) is
\[
r_{\rm noise}(\delta_2)
=0.36\Phi^{-1}\left(\frac{1+(1-\delta_2)^{1/5}}{2}\right),
\]
where $\Phi$ is the standard normal cumulative distribution function.

We enlarge each cell’s truncated successor enclosure by \(r_{\rm tail}(t)+r_{\rm noise}(\delta_2)\) to obtain a successor set satisfying \eqref{eq:dynamic_successor_containment}. In \eqref{eq:dynamic_v_recursion}, \(\delta_1=10^{-4}\) enters only the coverage factor, and the backup maximizes over the eight \(\delta_2\) values reported below. 

\begin{table}[!htbp]
\centering
\caption{Truncation error bounds at selected time steps.}
\label{tab:tail_deviation_bounds}
\small
\renewcommand{\arraystretch}{1}
\setlength{\tabcolsep}{4pt}

\begin{tabular}{lrrrrrrrrr}
\toprule
$t$ & 0--4 & 5 & 7 & 9 & 11 & 13 & 15 & 17 & 19 \\
\midrule
$r_{\mathrm{tail}}$
& 0 & 0.0615 & 0.1491 & 0.2097 & 0.2547
& 0.2899 & 0.3184 & 0.3421 & 0.3622 \\
\bottomrule
\end{tabular}
\end{table}

\begin{table}[!htbp]
\centering
\caption{Stochastic deviation bounds at selected noise levels.}
\label{tab:noise_deviation_bounds}
\small
\renewcommand{\arraystretch}{1}
\setlength{\tabcolsep}{4pt}

\begin{tabular}{lrrrrrrrr}
\toprule
$\delta_2$ & $10^{-4}$ & $10^{-3}$ & 0.005 & 0.01 & 0.03 & 0.07 & 0.15 & 0.30 \\
\midrule
$r_{\mathrm{noise}}$
& 1.5466 & 1.3486 & 1.1931 & 1.1202
& 0.9950 & 0.8873 & 0.7777 & 0.6598 \\
\bottomrule
\end{tabular}
\end{table}

\textbf{Validity of the discretized certificate.} In \Cref{sec:exp}, $\underline V_0^\pi$ is computed on a finite, discretized certificate state, not on the full history. To apply \Cref{thm:general_backward_certificate} to this construction, two conditions must hold: the discretized state must be a certificate state in the sense of \Cref{sec:general_safety_problem}, and its lower operator must satisfy \Cref{asp:general_lower_operator}. We verify both below in three steps. We first define the discretized state, then show that the enclosed successor sets remain valid for every compatible full history, and finally derive a lower bound shared by all these histories.

\textit{Discretized certificate state.} For each retained state $X_{t-k}$, $k=0,\dots,M-1$, we record the bins (three uniform bins on $[-x_{\max}, x_{\max}]$) containing $\min_i X_{t-k,i}$  and $\max_i X_{t-k,i}$, together with the safety flag $C_t$. All coordinates of $X_{t-k}$ therefore lie in a recorded interval $[\ell_k,u_k]$, where $\ell_k$ is the lower edge of the min-bin and $u_k$ is the upper edge of the max-bin. This state can be updated recursively by prepending the bins of $X_{t+1}$ and dropping the oldest pair, and $G=C_T$, so it is a certificate state in the sense of \Cref{sec:general_safety_problem}. \Cref{thm:general_backward_certificate} does not require it to be Markov or sufficient. It only requires \Cref{asp:general_lower_operator} to hold for every full history mapped to the same state. Each discretized state thus represents a set of full histories: the retained states vary within the recorded intervals, and when $C_t = 1$, every compatible discarded state lies in the safe set.

\textit{Successor sets remain valid for every compatible history.} Fix such a state with $C_t = 1$ and an action $u$. (i) We bound the deterministic prediction $\hat{x}^{(M)}(t,s,u)$ over all retained states in the recorded intervals by interval arithmetic. The linear part is bounded by splitting $A+ \alpha I$ into positive and negative parts; the older lags enter with nonnegative weights $-\psi(\alpha, j)$, and $tanh$ is monotone in the nonlinear model. (ii) When $C_t = 1$, every discarded state coordinate lies in $[-x_{\max}, x_{\max}]$, so the discarded contribution to each next state coordinate is bounded in absolute value by $d_t=x_{\max}\sum_{j=M+1}^{t+1}|\psi(\alpha,j)|.$ (iii) Since $W_t$ is independent of the history, a Gaussian radius $r(\delta_2)$ satisfies $P(\|W_t\|_\infty\le r(\delta_2))\ge 1-\delta_2$. After expanding the intervals from (i) by $d_t + r(\delta_2)$, the next state lies in them with conditional probability at least $1-\delta_2$, for every compatible full history. The coordinate intervals give bounds on the minimum and maximum of the next state. We include every discretized successor consistent with those bounds, shift the retained interval indices, and update the safety flag. For every compatible full history, this successor set has conditional coverage at least $1-\delta_2$, which implies \eqref{eq:dynamic_successor_containment} with $\delta_1 = 0$. 

\textit{Common lower bound.} Let $\zeta_t$ denote the discretized certificate state. For any function $v$ taking values in $[0,1]$ on the discretized successor states, let $m_v$ be its minimum over the enclosed successors $R_t(\zeta, u; \delta_1, \delta_2)$ for a fixed confidence pair. We use $m_v = 0$ if the enclosure can include an unsafe state. By \eqref{eq:dynamic_successor_containment} and nonnegativity,
\[ \mathbb E[v(\zeta_{t+1})\mid Y_t=h,U_t=u] \ge (1-\delta_1-\delta_2)m_v \]
for every full history $h$ represented by the current discretized state. The expectation is over the next disturbance $W_t$, with $h$ and $u$ fixed. The successor set and $m_v$ are shared by all such histories, so maximizing over the confidence pairs gives a lower operator satisfying \Cref{asp:general_lower_operator}. Applying this operator to $v = \underline{V}_{t+1}^\pi$ gives the action-value update in \eqref{eq:dynamic_v_recursion}. For $C_t = 0$, the lower operator is zero.

\input{src/8_Additional_Experiment}

\input{src/Memory_Limit}

%% file: src/8_Additional_Experiment.tex
\section{Certificate Tightness and Computational Cost}
\label[appendix]{sec:tightness and cost}

In this section, we further examine how the fractional order, time horizon, and memory length affect certificate tightness, and measure the offline construction cost and online decision time. To evaluate the tightness, we compare the initial certificate lower bound \(\underline{V}_0^\pi\) with a MC estimate of the trajectory safety probability under the same reference policy. 

\textbf{Effect of fractional order $\alpha$.} We vary the fractional order \(\alpha\in{0.1,0.3,0.5,0.7,0.9}\) in five-dimensional systems. Both experiments use a horizon of \(T=20\), a memory window of \(M=5\), and the safe set \([-3,3]^5\). Within each system, all settings other than \(\alpha\) are held fixed. At each step, the reference policy independently selects action \(u =10\) with probability \(0.02\) in both the linear system and in the nonlinear system, and selects action \(u = 1\) otherwise.

\Cref{tab:fractional-order-sweep} shows that the MC estimates span 0.48 percentage points in the linear system and 1.29 percentage points in the nonlinear system. The certificate lower bounds vary nonmonotonically. A monotone response is not expected in general because changing \(\alpha\) alters both the effective current state matrix \(A+\alpha I\) and the weights on earlier states, which depend differently on \(\alpha\). The gap between the estimate and the bound ranges from 10.55 to 14.67 percentage points in the linear system and from 10.38 to 13.24 percentage points in the nonlinear system.

\begin{figure}[htbp]
 \centering
 \includegraphics[width=\textwidth]{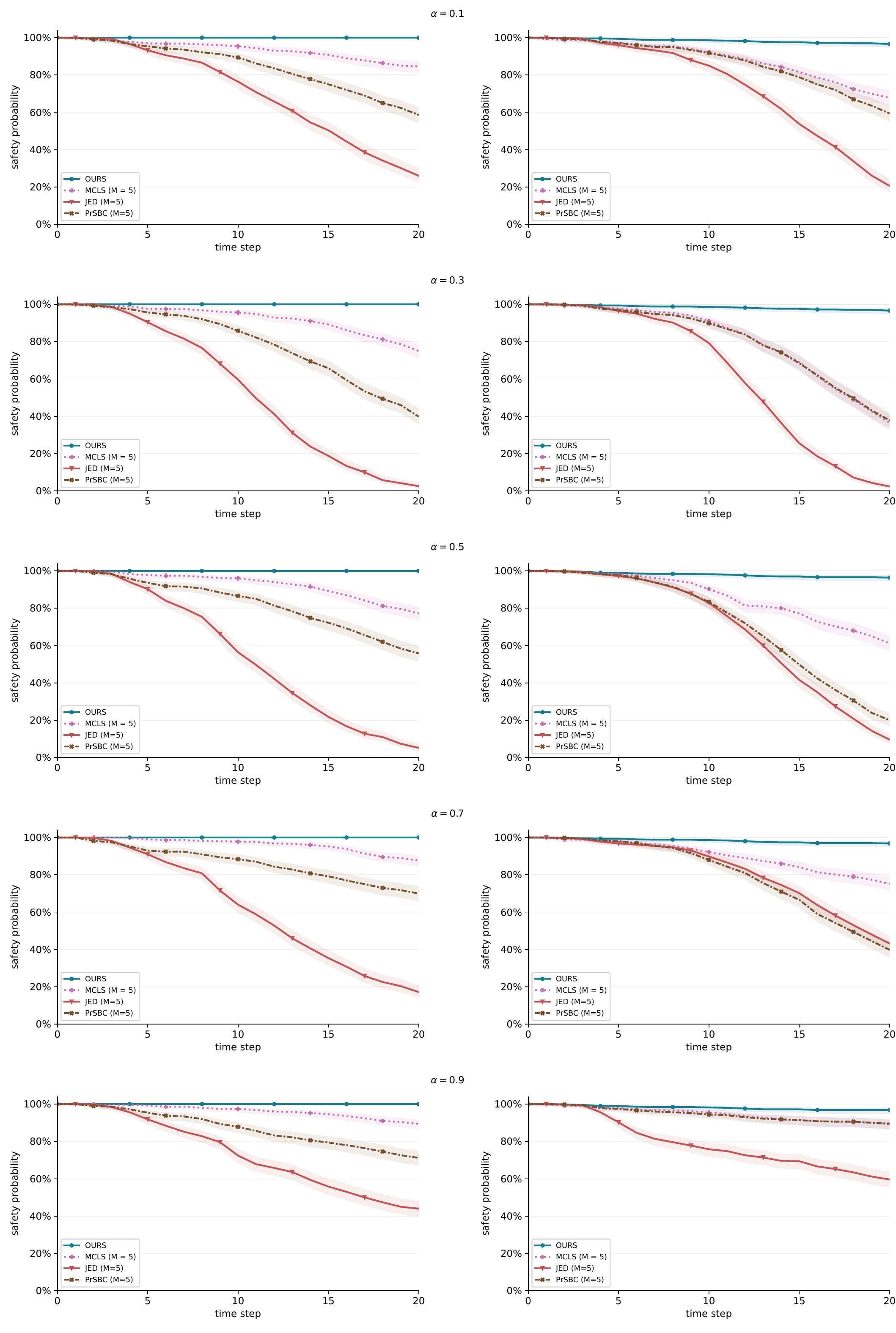}
 \vspace{-1.5em}
\caption{Empirical safety for linear (left) and nonlinear (right) fractional-order systems over fractional orders $\alpha$. Each row corresponds to one fractional order. All methods use a memory window of $M=5$ and a horizon of $T=20$. Each curve shows the fraction of the $500$ trajectories that remain within the safe set through each time step. }
 \label{fig:vary_alpha}
\end{figure}

We compare our method with JED, MCLS, and PrSBC across five fractional orders, using the same memory window for all methods.
\Cref{fig:vary_alpha} shows that all $500$ trajectories under our method remain safe at every tested order in the linear system.
In the nonlinear system, the corresponding safety rates range from $96.4\%$ to $96.8\%$.
Our method achieves higher empirical safety probabilities than all three baselines at every tested order in both systems.
The smallest gains are $37.2$ percentage points over JED, $7.6$ percentage points over MCLS, and $7.2$ percentage points over PrSBC.
These results are consistent with the benefit of bounding the contribution of discarded states, which all three baselines omit from their predictions.

\textbf{Effect of the Time Horizon $T$.} We vary the time horizon \(T\in\{10,15,20,25,30\}\) in two-dimensional systems. Both systems use \(\alpha=0.05\), a memory window of \(M=5\), and the same reference policy. At each step, the reference policy independently selects action \(u =10\) with probability \(0.05\) in both the linear system and in the nonlinear system, and selects action \(u = 1\) otherwise.

\Cref{tab:horizon_sweep} shows that both the initial lower bound and the MC estimate decrease as \(T\) increases. Safety over a longer horizon requires the trajectory to remain in the safe set at every additional step. From \(T=10\) to \(T=30\), the gap between the MC estimate and the lower bound grows from 12.9 to 18.6 percentage points in the linear system and from 13.2 to 18.8 percentage points in the nonlinear system. This widening is consistent with the accumulation of conservatism over more steps of the backward recursion.

\begin{figure}[htbp]
 \centering
 \includegraphics[width=\textwidth]{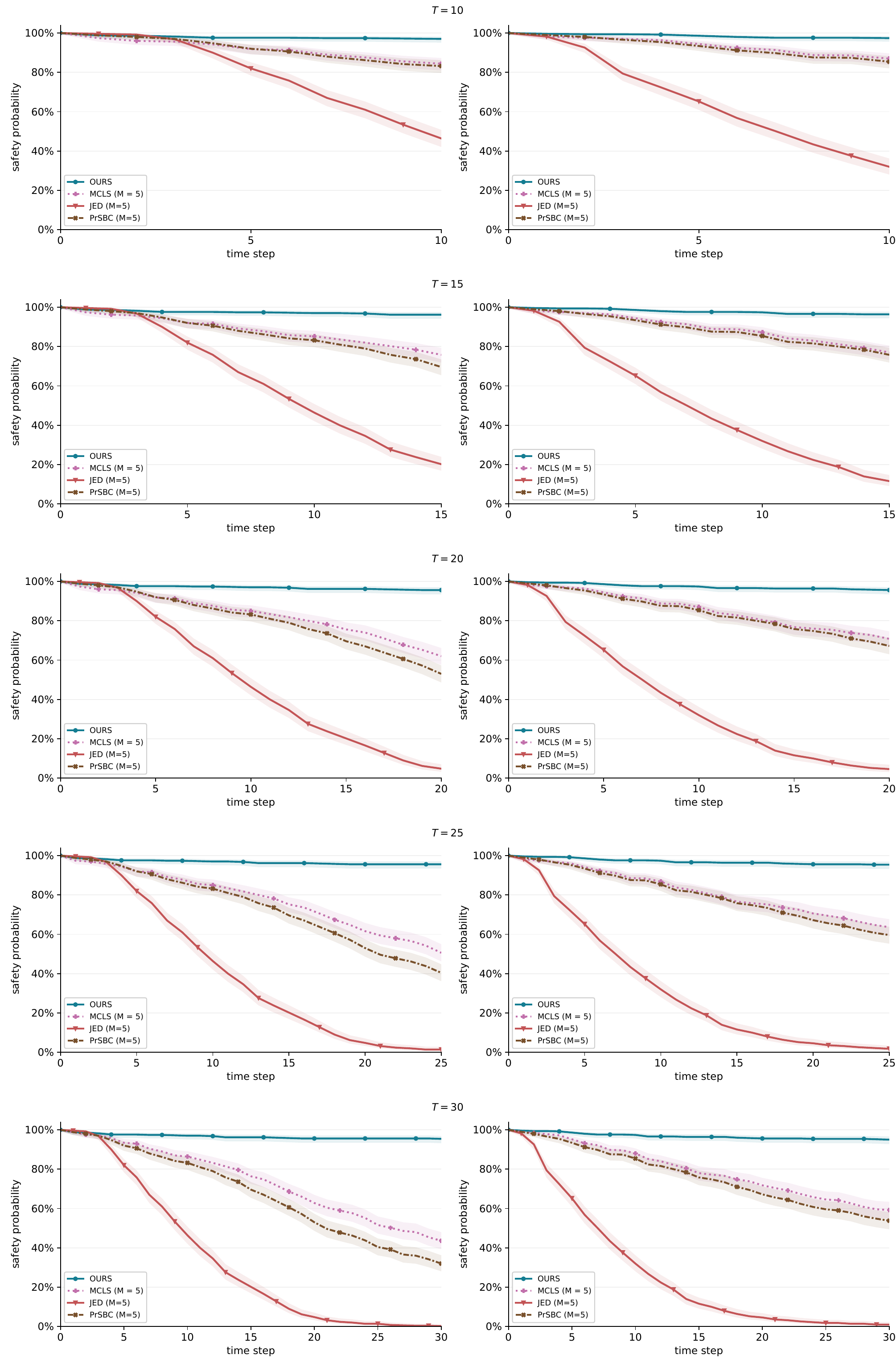}
 \vspace{-1.5em}
\caption{Empirical safety for linear (left) and nonlinear (right) fractional-order systems over horizons $T$. Each row corresponds to one horizon, and all methods use a memory window of $M=5$. Each curve shows the fraction of the $500$ trajectories that remain within the safe set through each time step.}
 \label{fig:vary_t}
\end{figure}

At each horizon, we compare our method with MCLS, JED, and PrSBC using the same memory window of $M=5$. \Cref{fig:vary_t} shows that our method achieves higher empirical safety probabilities than all three baselines at every tested horizon, with the performance gap widening as $T$ increases in both systems. At $T=30$, our method keeps $95.4\%$ of trajectories safe in the linear system, compared with $43.6\%$ for MCLS, $0.2\%$ for JED, and $32.0\%$ for PrSBC. In the nonlinear system, the corresponding safety probabilities are $95.0\%$, $59.2\%$, $1.0\%$, and $53.8\%$, respectively. All three baselines omit the contribution of states outside the retained memory window. Our certificate explicitly bounds this contribution, which may explain the increasing safety advantage over longer horizons.

\textbf{Effect of the memory length $M$.} We test memory lengths \(M=1,2,5\) in systems with state dimensions \(n=1,2,3,5\). For each system, we use the same reference policy \(\pi\) at all three memory lengths. The safety probability under \(\pi\) is independent of \(M\) because the simulator uses the full history and \(M\) enters only the certificate evaluation. 

\Cref{tab:memory_window} shows that the lower bound increases with \(M\) in all four systems. Increasing \(M\) from 1 to 5 raises the bound by 2.8 to 5.2 percentage points. A longer window leaves fewer terms from the discarded history to bound using the limits of the safe set. We also compare our filter with MCLS and PrSBC at the same \(M\). Our filter keeps every trajectory safe in the reported comparisons. At \(M=1\) and \(M=2\), both baselines have safety violations in at least 89\% of the rollouts. PrSBC has a violation in every rollout even at \(M=5\). MCLS and PrSBC omit states outside the memory window from their predictions. Our certificate uses the safety flag and the bounds of the safe set to account for the contribution of those states. In settings where a baseline also maintains safety, our filter uses about 20\% less intervention.

\textbf{Computational cost and scaling.} The offline construction grows exponentially in dimensions, but this cost is shared by methods that certify a multi-step safety probability offline, whether by dynamic programming on a finite abstraction, which yields value or Q-functions as in our method, or by synthesizing a barrier certificate. \citet{11122345} note that IMDP abstractions solve a number of linear programs proportional to the horizon and to the number of partition states, which is exponential in the state dimension, and that sum-of-squares and neural network barrier certificates also scale exponentially with it. 

The baselines in \Cref{sec:exp} avoid this offline cost because none of them computes such a bound offline. Each enforces a condition online, step by step, and gives up the multi-step guarantee, its tightness, or its certification:
(i) PrSBC~\citep{NEURIPS2020_03793ef7} solves one quadratic program per step under a one-step chance constraint. A trajectory level guarantee follows only under an independence assumption. (ii) JED~\citep{cosner2023robust}  solves one optimization per step to enforce a discrete-time barrier condition for a given barrier function. Its finite horizon bound follows from a martingale inequality and needs no offline computation, but it loosens as the horizon grows, and martingale-based barrier bounds have no guarantee of converging to the true safety probability~\citep{11122345}. (iii) MCLS~\citep{11418707} computes the long-term safety probability offline over the state space. Since the state of a fractional-order system is its growing history, we estimate this probability online by Monte Carlo at the current history. This avoids the offline cost but yields a statistical estimate, not a certified bound.

In contrast, our method certifies safety over a finite horizon for dynamics with infinite memory using a finite certificate state comprising a memory length $M$ and a safety flag. Crucially, our bounds hold uniformly over all full histories consistent with this certificate state, without requiring the state to be Markov. The safety flag enables a uniform bound on the contribution of the discarded history, preserving the validity of the certificate under truncation. The $Q$ bounds are computed once offline, and online certificate evaluation requires only table lookups. Any policy selecting actions from the certified sets preserves the initial safety guarantee. We also prove persistent feasibility: the certified action sets remain nonempty at every step (\Cref{thm:general_backward_certificate}).

A grid over all \(nM=25\) coordinates of the retained history would contain \(3^{25}\) cells with three bins per coordinate. For \(T=20\) and ten actions, the \(Q\) array alone would require about \(1.20\) PiB in double precision. We store the minimum and maximum coordinates of each retained state. With \(b\) bins per extremum, this gives \(N=b^{2M}\) allocated cells. For \(b=3\) and \(M=5\), the grid has \(59{,}049\) cells, of which \(7{,}776\) satisfy the ordering of the minimum and maximum bins at every lag. The implementation masks the other cells and handles \(C_t=0\) separately.

In the backward recursion, shifting the window fixes the older indices of each successor cell. Only the bins for the new minimum and maximum can vary. We precompute minima over rectangles in these two indices, so a successor minimum takes four table lookups once the index ranges are known. At fixed grid resolution, the main recursion costs \(O\!\left(T[n^2+N(M+|\mathcal U|(n+K))]\right)\), where \(K\) is the number of confidence pairs. The extrema and safety flag admit a recursive update, and the successor enclosures satisfy \eqref{eq:uniform_noise_gap_conditional} for every compatible full history. The range queries return the exact minimum over the enclosed cells. \Cref{asp:general_lower_operator} therefore holds, and \Cref{thm:general_backward_certificate} gives persistent feasibility and the trajectory safety lower bound \(\underline V_0^\pi\).

We measure the cost of building the certificate with \(M=5\) on both systems in \Cref{fig:fods_result_alpha_0_5} and on two synthetic systems with \(n=10\). For the synthetic systems, we sample the entries of \(A\) and \(B\) uniformly, and the nonlinear model adds the componentwise term \(0.1\tanh(X_t)\). Table storage remains unchanged as \(n\) increases because the number of grid cells is independent of \(n\). Peak memory increases with \(n\) due to larger temporary arrays in the interval calculations.

We also vary \(M\) from 1 to 5 on the linear system in \Cref{fig:fods_result_alpha_0_5}. At fixed \(b\), horizon, and action set, each additional retained state multiplies table storage by \(b^2\), increasing offline construction time and peak memory. The median online decision time remains below \(0.05\) ms across all tested memory lengths, as each decision only updates the summary, locates its grid cell, and compares the \(|\mathcal U|\) stored action values.

\textbf{Comparison with IMDP~\citep{11122345}.} Following the one-dimensional numerical setting in this work, we compare our method with IMDP on one-dimensional linear and nonlinear fractional-order systems. Both methods use a memory window of $M=5$ and the discrete control set $\mathcal{U}=\{-1,-0.8,\ldots,0.8,1\}$. Our method uses the reference policy $u_\pi = 0$, nominal control $u_\star=-0.6$, and confidence pairs $(\delta_1,\delta_2)\in\{(10^{-4},0.01),(10^{-4},0.3)\}$. The IMDP baseline is constructed on the truncated model, and both controllers are evaluated on the full history dynamics using identical initial histories and disturbance realizations. We compare empirical safety probability, mean squared intervention cost relative to the nominal control, and median offline computation time.

\begin{figure}[htbp]
 \centering
 \includegraphics[width=\textwidth]{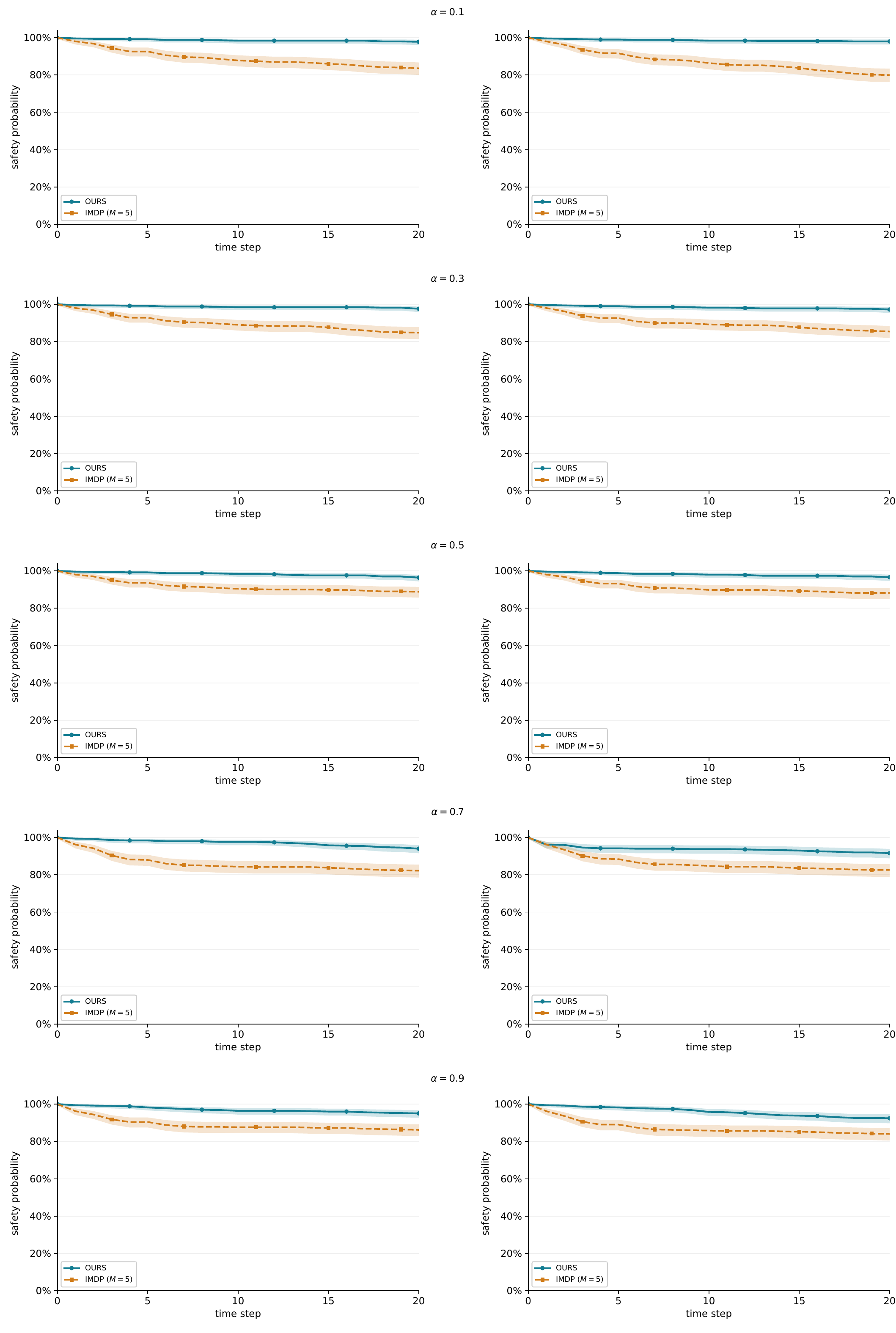}
 \vspace{-1.5em}
\caption{Empirical safety of our method and IMDP for linear (left) and nonlinear (right) fractional-order systems across fractional orders $\alpha$. Each row corresponds to one fractional order. All methods use a memory window of $M=5$ and a horizon of $T=20$. Each curve shows the fraction of the $500$ trajectories that remain within the safe set through each time step.}
 \label{fig:vary_alpha_IMDP}
\end{figure}

\begin{figure}[htbp]
 \centering
 \includegraphics[width=\textwidth]{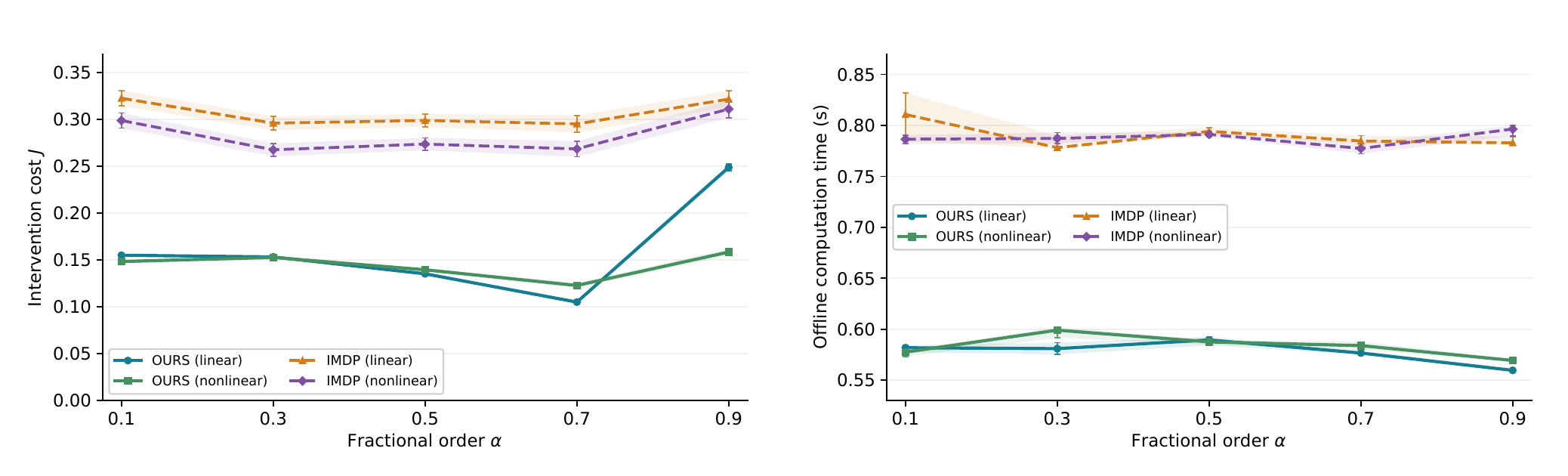}
 \vspace{-1.5em}
\caption{Mean intervention cost (left) and median offline computation time (right) versus $\alpha$ for our method and IMDP on linear and nonlinear fractional-order systems with $M=5$, and $T=20$.}
 \label{fig:vary_alpha_cost}
\end{figure}

\textit{Varying fractional order.} We fix $T=20$ and consider $\alpha\in\{0.1,0.3,0.5,0.7,0.9\}$. Across the linear and nonlinear systems, \Cref{fig:vary_alpha_IMDP} shows that our method improves the empirical safety probability by $7.6$--$18.0$ percentage points over IMDP, with an average improvement of $11.1$ percentage points. As shown in \Cref{fig:vary_alpha_cost}, our method also reduces mean intervention cost by $22.6\%$--$64.4\%$ and median offline computation time by $23.9\%$--$28.5\%$, with average reductions of $48.7\%$ and $26.4\%$, respectively.

\begin{figure}[htbp]
 \centering
 \includegraphics[width=\textwidth]{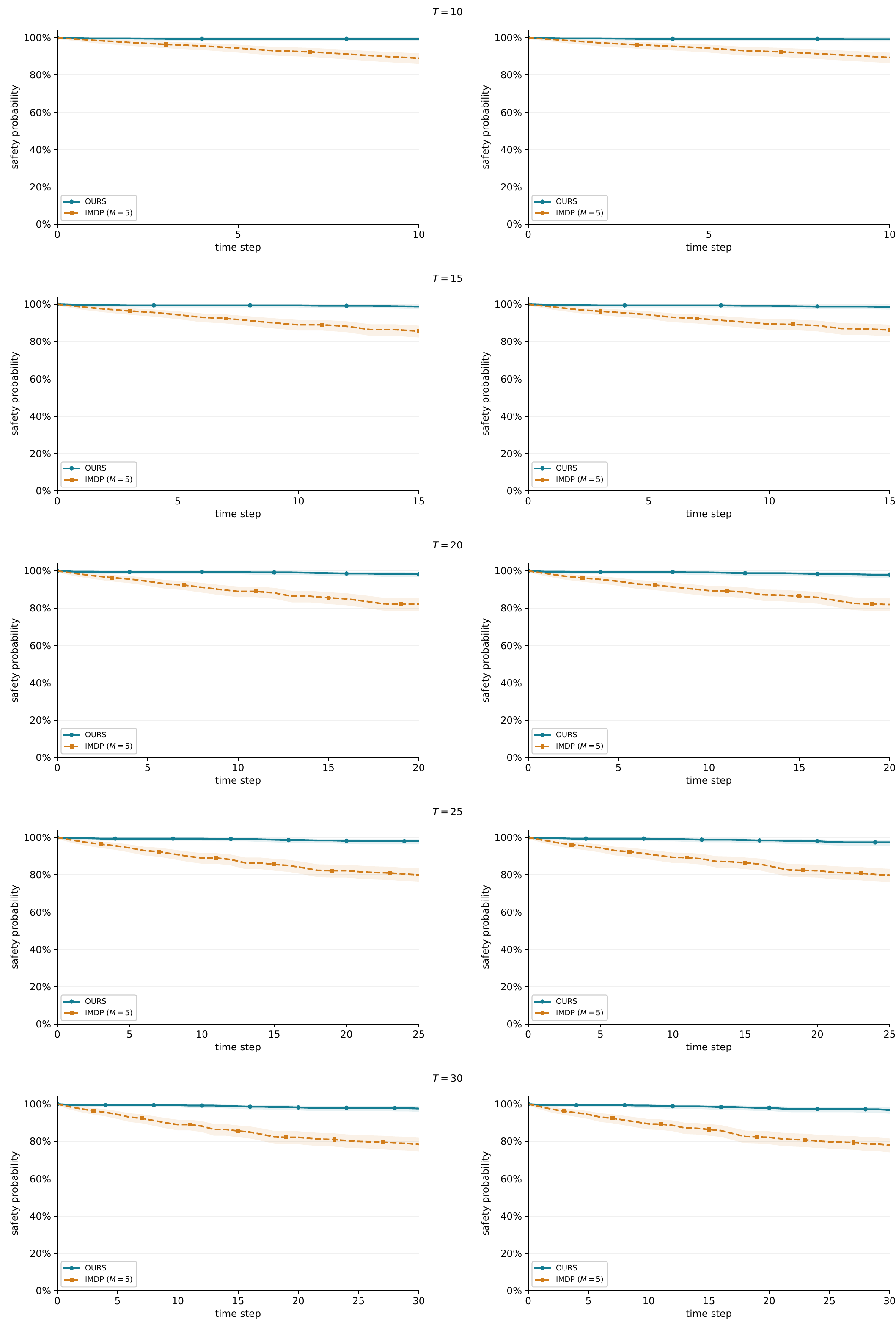}
 \vspace{-1.5em}
\caption{Empirical safety of our method and IMDP for linear (left) and nonlinear (right) fractional-order systems with $\alpha=0.1$ and $M=5$. Each row corresponds to a horizon $T\in\{10,15,20,25,30\}$. Curves show the fraction of $500$ trajectories remaining safe through each time step.}
 \label{fig:vary_horizon_IMDP}
\end{figure}

\begin{figure}[htbp]
 \centering
 \includegraphics[width=\textwidth]{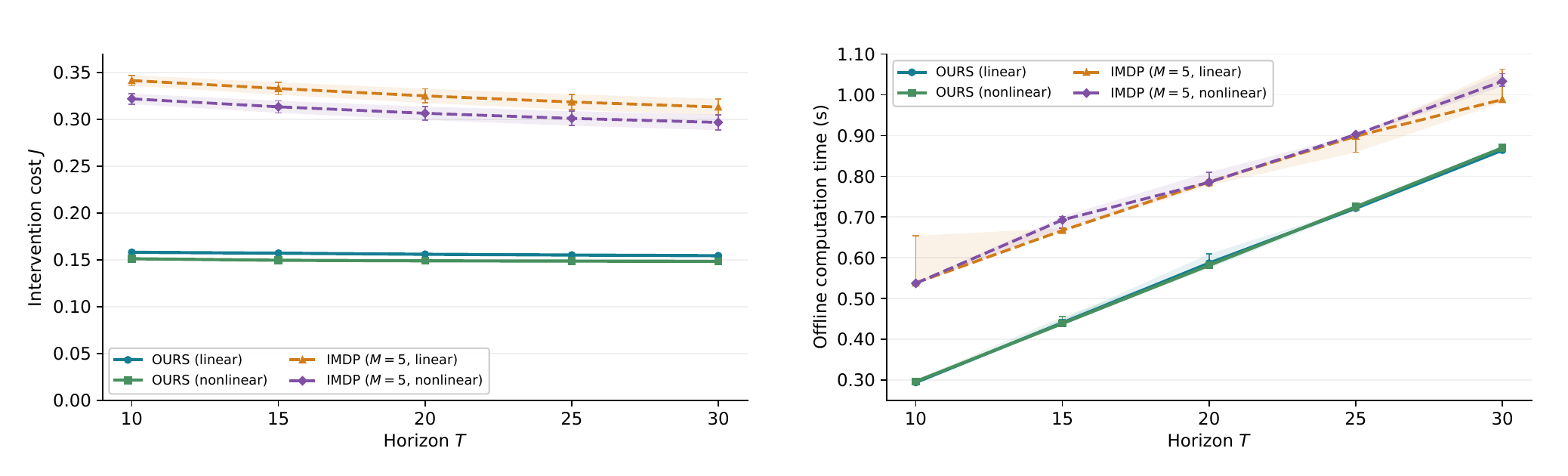}
 \vspace{-1.5em}
\caption{Mean intervention cost (left) and median offline computation time (right) versus horizon $T$ for our method and IMDP on linear and nonlinear fractional-order systems with $\alpha=0.1$ and $M=5$.}
 \label{fig:vary_horizon_cost}
\end{figure}

\textit{Varying horizon.} We fix $\alpha=0.1$ and consider $T\in\{10,15,20,25,30\}$. Across the linear and nonlinear systems, \Cref{fig:vary_horizon_IMDP} shows that our method improves the empirical safety probability by $9.8$--$19.2$ percentage points over IMDP, with an average improvement of $15.1$ percentage points. As shown in \Cref{fig:vary_horizon_cost}, our method also reduces mean intervention cost by $49.9\%$--$53.7\%$ and median offline computation time by $12.6\%$--$45.3\%$, with average reductions of $51.7\%$ and $28.0\%$, respectively.

\begin{table}[t]
\centering
\caption{Initial certificate lower bounds and MC estimates of reference policy trajectory safety across fractional orders.
Values are percentages and are shown in linear / nonlinear order. Superscripts and subscripts give the upper and lower offsets of the 95\% confidence intervals.}
\label{tab:fractional-order-sweep}
\begin{tabular}{ccc}
\toprule
$\alpha$ & $\underline{V}_0$ & MC safety of $\pi$ (95\% CI) \\
\midrule
$0.1$ & $63.28\,/\,57.05$ & $77.43^{+0.36}_{-0.37}\,/\,68.32^{+0.40}_{-0.41}$ \\
$0.3$ & $64.73\,/\,57.76$ & $77.14^{+0.36}_{-0.37}\,/\,68.30^{+0.40}_{-0.41}$ \\
$0.5$ & $66.49\,/\,58.12$ & $77.04^{+0.37}_{-0.37}\,/\,68.50^{+0.41}_{-0.41}$ \\
$0.7$ & $65.72\,/\,56.70$ & $77.14^{+0.37}_{-0.37}\,/\,69.00^{+0.40}_{-0.41}$ \\
$0.9$ & $62.85\,/\,56.34$ & $77.52^{+0.36}_{-0.37}\,/\,69.58^{+0.41}_{-0.40}$ \\
\bottomrule
\end{tabular}
\end{table}

\begin{table}[t]
\centering
\caption{Initial certificate lower bounds and MC estimates of trajectory safety under the reference policy across time horizons. Values are percentages and are shown in linear / nonlinear order. Superscripts and subscripts give the upper and lower offsets of the 95\% confidence intervals.}
\label{tab:horizon_sweep}
\begin{tabular}{ccc}
\toprule
$T$ & $\underline{V}_0$ & MC safety of $\pi$ (95\% CI) \\
\midrule
$10$ & $64.31\,/\,61.96$ & $77.21^{+0.37}_{-0.37}\,/\,75.18^{+0.38}_{-0.38}$ \\
$15$ & $51.57\,/\,48.48$ & $67.47^{+0.41}_{-0.41}\,/\,65.09^{+0.42}_{-0.42}$ \\
$20$ & $41.35\,/\,37.94$ & $58.95^{+0.43}_{-0.43}\,/\,56.28^{+0.43}_{-0.44}$ \\
$25$ & $33.16\,/\,29.68$ & $51.70^{+0.44}_{-0.43}\,/\,48.73^{+0.44}_{-0.43}$ \\
$30$ & $26.59\,/\,23.23$ & $45.16^{+0.44}_{-0.43}\,/\,42.03^{+0.44}_{-0.43}$ \\
\bottomrule
\end{tabular}
\end{table}

\begin{table}[t]
\centering
\caption{Initial certificate lower bounds and MC estimates of trajectory safety under the reference policy. All values are percentages. The certificate column lists the bounds for $M=1,2,5$ in that order. Superscripts and subscripts give the upper and lower offsets of the 95\% confidence intervals.}
\label{tab:memory_window}
\begin{tabular}{ccc}
\toprule
$n$ & $\underline{V}_0^\pi$ ($M=1,2,5$) & MC safety of $\pi$ (95\% CI) \\
\midrule
$1$ & $45.9\,/\,49.0\,/\,51.1$ & $76.0^{+0.6}_{-0.6}$ \\
$2$ & $67.9\,/\,69.2\,/\,71.2$ & $87.0^{+0.5}_{-0.5}$ \\
$3$ & $37.6\,/\,39.5\,/\,41.5$ & $58.2^{+0.7}_{-0.7}$ \\
$5$ & $55.8\,/\,57.5\,/\,58.6$ & $71.5^{+0.6}_{-0.7}$ \\
\bottomrule
\end{tabular}
\end{table}

\begin{table}[t]
\centering
\small
\setlength{\tabcolsep}{4pt}
\caption{Certificate construction cost at $M=5$.
Build times are medians of three runs on Windows
with an AMD Ryzen 7 9800X3D, using Python 3.10.18
and NumPy 2.1.2. Table storage is the combined size of the
$Q$ and $V$ arrays in double precision. Peak memory is the peak
resident set size, including the runtime and temporary arrays.}
\label{tab:cost_by_dimension}
\begin{tabular}{lrrrrrr}
\toprule
Model & $n$ & $M$ & Allocated cells & Storage (MiB) & Build (s) & Peak (MiB) \\
\midrule
Linear (\Cref{fig:fods_result_alpha_0_5})
& 5 & 5 & 59,049 & 99.56 & 16.42 & 334.66 \\
Nonlinear (\Cref{fig:fods_result_alpha_0_5})
& 5 & 5 & 59,049 & 99.56 & 17.57 & 354.44 \\
Linear (synthetic)
& 10 & 5 & 59,049 & 99.56 & 17.84 & 451.96 \\
Nonlinear (synthetic)
& 10 & 5 & 59,049 & 99.56 & 19.74 & 489.35 \\
\bottomrule
\end{tabular}
\end{table}

\begin{table}[t]
\centering
\small
\caption{Offline construction cost and online decision time as the
memory window varies on the linear system from \Cref{fig:fods_result_alpha_0_5}.
Parentheses give the number of admissible cells. Online time is the
median over approximately 6,000 individual decisions.}
\label{tab:cost_by_memory}
\begin{tabular}{crrrr}
\toprule
$M$ & Cells (admissible) & Offline (s) & Peak (MiB) & Online (ms) \\
\midrule
1 & 9 (6)           & 0.014 & 64.35  & 0.032 \\
2 & 81 (36)         & 0.031 & 64.96  & 0.038 \\
3 & 729 (216)       & 0.153 & 68.22  & 0.042 \\
4 & 6,561 (1,296)   & 1.67  & 94.99  & 0.046 \\
5 & 59,049 (7,776)  & 16.42 & 334.66 & 0.049 \\
\bottomrule
\end{tabular}
\end{table}

%% file: src/Memory_Limit.tex
\section{An information limit under a fixed memory restriction}
\label{app:memory_limit}
The following one-dimensional example shows that missing history can limit attainable safety even with an exactly known model and exact computation. Starting from the same fixed initial state, a full-history controller achieves safety probability at least $0.992$, whereas every controller restricted to the current state ($M=1$) has safety probability at most $0.548$.

\textbf{Model and parameter specification.}
Consider
\[
\Delta^{1/2}X_{t+1}=f(X_t)+g(X_t)U_t+W_t,\qquad
W_t\overset{\mathrm{iid}}{\sim}\mathcal N(0,1),
\]
with
\[
X_0=0,\quad T=4,\quad M=1,\quad
\mathcal U=\{-100,100\},\quad
\mathcal C=[-100,100],\quad \eta=0.99.
\]
Thus the disturbance standard deviation is one, the control bound is $U_{\max}=100$, and the safety function is $\phi(x)=100-|x|$. Define the clipping functions
\[
c(z)=\min\{1,\max\{0,z\}\},\qquad
s(z)=\min\{1,\max\{-1,z\}\},
\]
and set
\begin{align*}
F(x)&=80s(100x)c\!\left(\frac{10-|x|}{5}\right)
       +40c\!\left(\frac{|x|-50}{10}\right),\\
f(x)&=F(x)-\tfrac12x,\qquad
g(x)=c\!\left(\frac{20-|x-40|}{10}\right).
\end{align*}
Here, $f(0)=g(0)=0$. Valid global Lipschitz constants are $L_f=8020.5$, $L_g=0.1$, and $L_\phi=1$.

\textbf{Trajectories generated from the fixed initial state.}
Since $f(x)=F(x)-x/2$ cancels the first fractional-memory coefficient,
\[
X_{t+1}=F(X_t)+g(X_t)U_t+
\frac18X_{t-1}+\frac1{16}X_{t-2}+\cdots+W_t,
\]
where only terms with nonnegative state indices are included. Define
\[
E=\{0.01\le |W_0|\le5,\quad |W_1|,|W_2|,|W_3|\le5\},
\qquad S=\operatorname{sign}(W_0).
\]
Direct substitution from $X_0=0$ gives, on $E$ and for every choice of the first three actions,
\[
X_1=W_0,\qquad
X_2=80S+W_1,\qquad
X_3=40+\frac18W_0+W_2.
\]
Consequently, $75\le |X_2|\le85$ and $34.375\le X_3\le45.625$. At the last step,
\[
X_4=U_3+10S+R,\qquad
R=\frac18W_1+\frac1{16}W_0+W_3,\qquad |R|\le5.9375.
\]
All states through time three are safe on $E$. If $U_3=-100S$, then $|X_4|\le95.9375<100$; if $U_3=100S$, then $|X_4|\ge104.0625>100$. Hence
\[
\{\text{safe throughout}\}\cap E=\{U_3=-100S\}\cap E.
\]

\textbf{Full-history safety probability.}
Choose any admissible actions at times zero through two, for example $U_0=U_1=U_2=100$, and then choose
\[
U_3=-100\,\operatorname{sign}(X_2),
\]
with an arbitrary sign convention at zero. On $E$, $\operatorname{sign}(X_2)=S$, so this policy is safe throughout. Independence of the disturbances gives the exact event probability
\[
p_E:=\mathbb P(E)
=2[\Phi(5)-\Phi(0.01)]\,[2\Phi(5)-1]^3
=0.992.
\]
Therefore the unconditional, full-horizon safety probability satisfies
\[
P_{\mathrm{full}}\ge p_E>0.99.
\]

On $E$, the dynamics force $g(X_0)=g(X_1)=g(X_2)=0$. Thus no choice of $U_0,U_1,U_2$, including choices depending arbitrarily on earlier observations, can change the displayed states or encode the discarded sign into $X_3$. The upper bound adds $\mathbb P(E^c)$ to account for all remaining trajectories.

\textbf{Upper bound for every current-state policy.}
At the final decision, a current-state policy observes, on $E$,
\[
X_3-40=Y:=\frac18W_0+W_2.
\]
It must infer $S=\operatorname{sign}(W_0)$ from this noisy observation. Under the original, unconditioned Gaussian law,
\[
W_0\mid Y=y\sim\mathcal N\!\left(\frac8{65}y,\frac{64}{65}\right).
\]
The optimal sign predictor is therefore $\operatorname{sign}(Y)$. Rotational symmetry of $(W_0,W_2)$ gives its exact accuracy:
\[
p_{\mathrm{guess}}
=\mathbb P\!\left(W_0\left(\frac18W_0+W_2\right)\ge0\right)
=\frac12+\frac1\pi\arctan\!\left(\frac18\right)
=0.540.
\]
This bounds every measurable sign predictor, including randomized ones. More precisely, each final action rule induces the predictor $-U_3/100$ evaluated at $40+Y$. On $E$, safety requires that predictor to equal $S$. Removing the event restriction only enlarges the probability, so
\begin{align*}
P_{\mathrm{current}}
&\le\mathbb P(E^c)+\mathbb P(E\cap\{\text{correct sign prediction}\})\\
&\le 1-p_E+p_{\mathrm{guess}}\\
&=0.548.
\end{align*}
The classifier bound uses the unconditional Gaussian law after removing $E$. Averaging over independent policy randomization gives the same bound.

Thus the same scalar system and fixed initial state satisfy
\[
P_{\mathrm{full}}\ge0.992,\qquad
\sup_{\mu:\,U_t\sim\mu_t(\cdot\mid X_t)}
P_\mu(\mathrm{safe})\le0.548.
\]
with a gap exceeding $0.444$.